\documentclass{article}

\usepackage[main, final]{neurips_2026}

\usepackage[utf8]{inputenc} 
\usepackage[T1]{fontenc}    
\usepackage[table]{xcolor}

\definecolor{MyGreen}{HTML}{42B033}
\usepackage[
    colorlinks=true,
    linkcolor=red,
    citecolor=MyGreen,
    urlcolor=blue
]{hyperref}
\usepackage{xurl}            
\usepackage{booktabs}       
\usepackage{amsfonts}       
\usepackage{nicefrac}       
\usepackage{microtype}      
\usepackage{xcolor}         
\usepackage{thmtools}
\usepackage{thm-restate}
\usepackage{soul}
\usepackage{comment}
\usepackage[normalem]{ulem}
\usepackage{siunitx}
\newcommand{\pecost}[1]{{\scriptsize (#1)}}

\usepackage{wrapfig}
\usepackage{caption}
\usepackage{subcaption}

\newcommand{\targetplot}[2]{%
    \begin{subfigure}[t]{0.32\textwidth}
        \centering
        \includegraphics[
            width=\linewidth,
            height=0.145\textheight,
            keepaspectratio
        ]{#1}
        \caption{#2}
    \end{subfigure}%
}

\usepackage{graphicx}
\usepackage{pifont} 
\usepackage{mathrsfs}
\usepackage{makecell}
\usepackage{multirow}
\usepackage{mathtools}
\usepackage{xspace}
\newcommand{\termone}{\raisebox{-1pt}{\text{\large\ding{192}}}\xspace}
\newcommand{\termtwo}{\raisebox{-1pt}{\text{\large\ding{193}}}\xspace}

\usepackage{enumitem}
\usepackage{amsthm}
\usepackage{amsmath}
\newtheorem{theorem}{Theorem}[section]
\newtheorem{lemma}[theorem]{Lemma}

\newcommand{\Eqref}[1]{Eq.~\eqref{#1}}
\usepackage{cleveref}
\title{Contour Monte Carlo: Sampling via Energy Level Sets}

\author{%
  Varun Jain \\
  Department of Engineering \\
  University of Cambridge \\
  \texttt{vj268@cam.ac.uk} \\
  \And
  Hong Ge \\
  Department of Engineering \\
  University of Cambridge \\
  \texttt{hg344@cam.ac.uk} \\
}

\begin{document}

\maketitle

\begin{abstract}
Efficient sampling from complex probability distributions is a fundamental task in statistics and machine learning. Markov chain Monte Carlo (MCMC) remains one of the most widely used  tools for this. However, even 
state-of-the-art samplers, such as the NUTS implementations in Stan and Turing.jl, can converge slowly on ill-conditioned, heavy-tailed, or near-degenerate targets. We identify that sampling error can be decomposed into two terms: mismatch in the potential energy (PE) marginal, and average conditional mismatch across PE level sets. We propose \textit{Contour Monte Carlo (CMC)}, which corrects each of these in turn: first by drawing energies $u_i$ from 
the PE marginal, and then by sampling states on the corresponding level sets. For a broad family of radial targets, including the Gaussian and Student's $t$ distributions, both stages admit closed-form draws, so CMC is exact and requires no Markov chain. Beyond this, for general targets, we estimate the PE marginal using umbrella sampling with MBAR, then run constrained MCMC on the sampled level sets, initialised from energy-matched umbrella samples (which tend to lie in regions of high conditional mass). These level-set chains are embarrassingly parallel, and therefore well-suited to modern accelerator hardware. Across a broad suite of benchmarks spanning synthetic targets and real-world inference problems (several of which are drawn from \texttt{posteriordb}), we demonstrate that CMC achieves substantially faster convergence than HMC and NUTS baselines on geometrically challenging targets. A reference implementation of CMC is available at {\small\url{https://github.com/VarunJain268/ContourMonteCarlo_release}}.
\end{abstract}

\section{Introduction}
A fundamental task across Bayesian inference, statistical physics, and machine learning is to draw samples from a target distribution with density
\(\pi(\mathbf{q}) \propto \exp(-U(\mathbf{q}))\),
where $\mathbf{q} \in \mathbb{R}^d$ and $U:\mathbb{R}^d \to \mathbb{R}$ is the potential energy. The usual approach is to employ Markov chain Monte Carlo (MCMC). However, when the geometry of $\pi$ is challenging, for instance when $\pi$ is ill-conditioned, heavy-tailed, or concentrated on lower-dimensional sets, sampling is difficult. Most MCMC methods evolve directly in state space and rely on local information to navigate this geometry, often leading to slow convergence. In this work, we argue that the marginal distribution of the potential energy (PE) is an underutilised but powerful object that encodes global information about how probability mass is allocated across energy levels and can be exploited to substantially accelerate sampling. 

Our contributions are as follows: (1) a decomposition of sampler approximation error into two terms:
one measuring mismatch in the PE marginal, and one measuring
the expected conditional mismatch given the energy level; (2) \textit{Contour Monte Carlo} (CMC), a two-stage sampling framework that draws energies from the PE marginal (or an approximation thereof) and uses them to initialise a large ensemble of
chains exploring the target; (3) an exact
CMC sampler for generalised radial targets, together with a practical
approach for targets beyond this tractable class; and (4) strong empirical evidence that CMC consistently outperforms modern MCMC baselines on challenging benchmarks.

\section{Related Work} 

\textbf{MCMC methods.} A substantial number of approaches have been developed. The simplest example is random-walk Metropolis–Hastings \cite{hastings1970, metropolis1953}, in which proposals are constructed as small random perturbations of the current position in state space. Hamiltonian Monte Carlo (HMC) \cite{duane1987, neal1996} is a more sophisticated dynamical extension. It augments the position variable $\mathbf q$ with an auxiliary momentum $\mathbf p$ and defines a Hamiltonian
\(
 H(\mathbf q,\mathbf p)=U(\mathbf q)+K(\mathbf p),
\)
typically with a quadratic kinetic energy $K$. A symplectic integrator (usually leapfrog \cite{verlet1967}) is then used to approximately simulate the associated Hamiltonian dynamics, producing long-range, coherent proposals that traverse the typical set of the target efficiently. Many variants of HMC exist, e.g., the No-U-Turn Sampler (NUTS) \cite{hoffman2014}. 

There is also a body of work (e.g., \cite{brubaker2012, xu2024}) studying MCMC on manifolds specified by one or more constraints, typically of the form 
\(\mathcal{M} = \{ \mathbf{q} \in \mathbb{R}^d: \mathbf{c}(\mathbf q) = \mathbf{0}\}\,,\)
where $\mathbf{c}: \mathbb{R}^d \to \mathbb{R}^m$ is a vector of constraint functions. Closely related to this is microcanonical Hamiltonian Monte Carlo (MCHMC) \cite{robnik2023}, where the Hamiltonian is chosen so that the microcanonical measure on a fixed-energy surface $\{(\mathbf{q}, \mathbf{p}): H(\mathbf{q}, \mathbf{p}) = E\}$ has position marginal equal to the desired target distribution. Sampling then reduces to exploring this level set via Hamiltonian dynamics. The Metropolis-adjusted microcanonical sampler (MAMS) \cite{robnik2025mams} builds on this framework, introducing a Metropolis--Hastings correction to eliminate asymptotic sampling bias.

\textbf{Umbrella sampling and reweighting.} In umbrella sampling \cite{torrie1977}, one introduces a family of biased distributions, each designed to concentrate sampling effort within a different region, or \textit{window}, of a chosen scalar function of the state. Samples from these windows are then pooled, collectively providing much better coverage of the state space than unbiased chains alone could achieve. Expectations under the original target are then recovered by reweighting the pooled samples, classically via the Weighted Histogram Analysis Method (WHAM) \cite{kumar1992} and more recently via the asymptotically optimal Multistate Bennett Acceptance Ratio (MBAR) estimator \cite{shirts2008}. This direction is particularly important because it forms the basis of how we approximate the PE marginal.

\textbf{Nested sampling} \cite{skilling2006} is a conceptual relative of CMC: it estimates the marginal likelihood (evidence) by exploring nested likelihood super-level sets $\{\mathbf q:\mathscr L(\mathbf q)>\lambda\}$, using the prior mass they enclose to reduce the calculation to a one-dimensional integral. CMC departs from nested sampling in three respects. First, it uses the potential energy $U(\mathbf q)=-\log\pi(\mathbf q)$, which encodes the full target density, rather than the likelihood alone. Second, it samples on codimension-one PE level sets where gradient-based dynamics can be applied, rather than super-level sets, which are often explored using gradient-free schemes (e.g., slice sampling or ellipsoidal rejection). Third, its aim is  sampling rather than evidence estimation. The shared intuition is that a one-dimensional representation can make otherwise difficult high-dimensional inference problems more tractable.

\textbf{Continuous Contour Monte Carlo (CCMC)}  \cite{liang2007continuous} estimates the
density of a low-dimensional transformation of the state, $\xi(\mathbf q)$. If $\xi(\mathbf q)=U(\mathbf q)$, this is the density of the PE marginal, drawing a parallel with the first stage of CMC. However, the estimation procedures differ: CCMC employs a single adaptive Markov chain with recursive kernel density estimation (KDE), whereas CMC uses a fixed collection of umbrella-biased distributions and combines their samples globally through MBAR. Moreover, CMC's second stage, which constructs full-dimensional samples by sampling conditionally on PE level sets, has no analogue in CCMC. 

\textbf{Equi-energy sampler (EES).} CMC and EES \cite{kou2006equi} share the idea that potential energy provides a useful organisation of the state space, but differ in how they use it. EES runs a hierarchy of tempered chains and stores their visited states in rings defined by finite-width PE intervals. A colder chain uses a mixture of ordinary local transitions and equi-energy moves, which propose a previously visited state of a hotter chain from the same ring as the current state. Such moves can facilitate transitions between distant modes separated by low-probability barriers. In contrast, CMC explicitly estimates the target PE marginal and draws energies from this approximation to initialise independent chains.

\textbf{Micro--macro MCMC} \cite{vandecasteele2023} uses a low-dimensional reaction coordinate to represent the state at a coarse (macroscopic) level, with conditional distributions on the corresponding level sets describing the remaining microscopic degrees of freedom. Choosing PE as this coordinate yields the same underlying factorisation as CMC, but the two methods use it differently. Micro--macro MCMC operates sequentially, proposing a new macrostate from the current one and, if accepted, reconstructing a full state conditioned on it. CMC instead estimates the PE marginal upfront, allowing its downstream population of chains to start with an approximately correct energy distribution.
 
\clearpage

\section{Theory}

\subsection{Notation} 
Let $\mathbf Q$ be a random vector in $\mathbb{R}^d$. We write $\Pi$ for the target probability measure and $\pi$ for its density with respect to Lebesgue measure, so that $\Pi(\mathrm d\mathbf q)=\pi(\mathbf q)\,\mathrm d\mathbf q$. The PE function is denoted by $U:\mathbb R^d\to\mathbb R$, where $\pi(\mathbf q)\propto e^{-U(\mathbf q)}$. The corresponding random variable is $\mathcal U := U(\mathbf Q)$, and we denote with $\Pi_\mathcal{U}$ the distribution of $U(\mathbf{Q})$ when $\mathbf{Q} \sim \Pi$ -- that is, the pushforward of $\Pi$ under $U$. We also define $\nu$ as the distribution of an arbitrary sampler on $\mathbb{R}^d$, and $\nu_{\mathcal{U}}$ for its pushforward under $U$.

\subsection{A decomposition of sampling error} \label{decomp_error}
\begin{restatable}[KL chain rule applied to potential energy]{theorem}{klenergydecomp}
\label{thm:kl}
Assume $\nu \ll \Pi$. Then, from the chain rule for KL divergence (see, e.g., \textup{\cite{cover2006}}), it follows that
\begin{equation}
\mathrm{KL}(\nu\|\Pi)
=
\underbrace{\mathrm{KL}(\nu_{\mathcal U}\|\Pi_{\mathcal U})}_{\termone}
+
\underbrace{\int_{\mathbb R}
\mathrm{KL}\!\left(\nu_{\,\mathbf Q \mid \mathcal U=u}\,\|\,\Pi_{\,\mathbf Q \mid \mathcal U=u}\right)
\,\nu_{\mathcal U}(\mathrm du)}_{\termtwo}\,,
\label{eq:kl}
\end{equation}
where the integral can be immediately identified as an expectation with respect to $\nu_{\mathcal U}$.
\end{restatable}

The proof for Theorem \ref{thm:kl} can be found in Appendix \ref{kl_thm_proof}.

\termone{} measures mismatch in the PE marginal 
(`Are we visiting the right energies?'), whereas \termtwo{} measures 
the average conditional mismatch given the energy level 
(`At the energies we visit, are the conditionals correct?'). Since standard MCMC must address both sources of error
through the same sampling dynamics, complex target geometry that hinders one
can stall progress on the other. This motivates a natural
division of labour for sampler design: one mechanism to correct the PE
marginal, and another to mix efficiently within each PE level set.

\subsection{From decomposition to sampling}
While \Eqref{eq:kl} identifies the PE marginal
$\Pi_{\mathcal U}$ and the conditional distribution on each PE level set,
$\Pi_{\mathbf Q\mid \mathcal U=u}$ as objects of interest, it is not yet clear what they look like or how to make use of them. To fill in these gaps, we draw on two complementary results. The first of these is a standard identity, stated without proof.

\begin{theorem}[Disintegration theorem]
For every bounded measurable $\phi:\mathbb{R}^d \to \mathbb{R}$,
\[
\mathbb{E}_{\Pi}[\phi(\mathbf{Q})]
= \int_{\mathbb{R}}
  \left(\int_{\mathcal{L}_u}
        \phi(\mathbf{q})\,\Pi_{\mathbf Q\mid \mathcal U=u}(\mathrm{d}\mathbf{q})
  \right)
  \Pi_{\mathcal{U}}(\mathrm{d}u)\,,
\]
where $\mathcal{L}_u := \{\mathbf{q} \in \mathbb{R}^d : U(\mathbf{q}) = u\}$
is the level set associated with a PE of $u$. 
\label{distintegration}
\end{theorem}
Operationally, drawing $u \sim \Pi_{\mathcal{U}}$ and then
$\mathbf{q} \sim \Pi_{\mathbf{Q}\mid\mathcal{U}=u}$
produces an exact sample from~$\Pi$.

Next, we invoke the coarea formula~\cite{federer1969, evans2015},
a standard tool from geometric measure theory. With it, we are able to characterise both
$\Pi_{\mathcal U}$ and $\Pi_{\mathbf Q\mid\mathcal U=u}$ explicitly.

\begin{restatable}[Coarea formula applied to potential energy]{theorem}{coareathm}
\label{coarea} Assume that $U$ is locally Lipschitz and that the set of critical points $\{\mathbf q\in\mathbb R^d:\nabla U(\mathbf q)=\mathbf 0\}$
has Lebesgue measure zero.
Let $\sigma_u$ denote the $(d{-}1)$-dimensional Hausdorff measure
on $\mathcal{L}_u$. Then, from the coarea formula,
\begin{align*}
\pi_{\mathcal{U}}(u)
&= \int_{\mathcal{L}_u}
   \frac{\pi(\mathbf{q})}{\|\nabla U(\mathbf{q})\|_2}\,
   \sigma_u(\mathrm{d}\mathbf{q}),
\qquad
\Pi_{\mathcal{U}}(\mathrm{d}u) = \pi_{\mathcal{U}}(u)\,\mathrm{d}u\,,
\end{align*}
{and}
\begin{align*}
\Pi_{\mathbf Q\mid \mathcal U=u}(\mathrm{d}\mathbf{q})
&= \frac{\|\nabla U(\mathbf{q})\|_2^{-1}\,
         \sigma_u(\mathrm{d}\mathbf{q})}
        {\int_{\mathcal{L}_u}
         \|\nabla U(\mathbf{q})\|_2^{-1}\,
         \sigma_u(\mathrm{d}\mathbf{q})} \propto \frac{1}{\|\nabla U(\mathbf{q})\|_2}\,\sigma_u(\mathrm{d}\mathbf{q})
\end{align*}
{ for every \(u\) satisfying \(0<\pi_{\mathcal U}(u)<\infty\).}
\end{restatable}
The proof for Theorem \ref{coarea} is given in Appendix \ref{coarea_thm_proof}. 

Together, these results allow us to refine the abstract two-mechanism view from 
Section~\ref{decomp_error} into a concrete two-stage sampling 
paradigm:
\begin{enumerate}[label=(\roman*)]
    \item draw potential energies $u_1, \ldots, u_M$ from 
          $\Pi_{\mathcal{U}}$ (the PE marginal);
    \item for each $u_i$, draw from $\Pi_{\mathbf{Q}\mid\mathcal{U}=u_i}$ (the conditional measure supported on $\mathcal{L}_{u_i}$).
\end{enumerate}
By design, the PE marginal of the resulting samples 
matches $\Pi_{\mathcal{U}}$, eliminating \termone; the subsequent draw from the conditional measure on each level set makes \termtwo zero (assuming exact sampling).

\subsection{A special case: one-shot sampling for radial targets}
\label{subsec:radial}
For a broad family  of radially structured targets, 
both aforementioned stages can be performed exactly. 
\begin{restatable}[PE marginal for generalised radial targets]{theorem}{radialpemarginal}
\label{thm:radial}
Let $\pi(\mathbf{q}) \propto \exp(-\psi(S(\mathbf{q})))$, where
\[
S(\mathbf{q}) := \sum_{i=1}^{d} c_i\,
|(\mathbf{A}(\mathbf{q} - \boldsymbol{\mu}))_i|^p\,,
\]
with $\mathbf{A} \in \mathbb{R}^{d \times d}$ invertible, $c_i > 0$, 
$p \geq 1$,  
$\int_0^\infty e^{-\psi(r)}\,r^{d/p - 1}\,\mathrm{d}r < \infty$.
Then $R := S(\mathbf{Q})$ has density
\[
\pi_R(r) \propto e^{-\psi(r)}\,r^{d/p - 1}\,,
\qquad r \geq 0\,.
\]
If moreover $\psi$ is $C^1$ and strictly increasing with 
$\psi'(r) > 0$, then 
$\mathcal{U} = \psi(R)$ has density
\[
\pi_{\mathcal{U}}(u) \propto 
\frac{e^{-u}\,(\psi^{-1}(u))^{d/p - 1}}{\psi'(\psi^{-1}(u))}\,,
\qquad u \in \psi([0,\infty))\,.
\]
\end{restatable}
\textbf{Note.} This theorem yields an exact sampling scheme for the
energy marginal: drawing $r \sim \pi_R$ and setting $u = \psi(r)$
produces an exact sample from~$\Pi_{\mathcal{U}}$. Since $\pi_R$ is univariate and available up to a normalising constant, exact sampling is feasible for most regular choices of $\psi$ -- via inverse CDF, rejection sampling, or similar methods. In favourable cases, $\pi_R$ may actually belong to a standard family (e.g., Gamma). 

\begin{restatable}[Exact conditional sampling for generalised radial targets]{theorem}{radialmicrocanonical}
\label{thm:microcanonical_radial}
Under the assumptions of Theorem~\ref{thm:radial}, with $\psi$ strictly
increasing, for a fixed 
energy $u$ with $T := \psi^{-1}(u)$ the following procedure 
produces an exact draw from $\Pi_{\mathbf Q\mid \mathcal U=u}$ on 
$\mathcal{L}_u$:
\begin{enumerate}
    \item Draw $\mathbf{w} \sim \mathrm{Dir}(1/p, \ldots, 1/p)$.
    \item Draw independent signs 
          $\varepsilon_i \in \{+1, -1\}$ with 
          $\mathbb{P}(\varepsilon_i = +1) = 
           \mathbb{P}(\varepsilon_i = -1) = \tfrac{1}{2}$.
    \item Set $y_i = \varepsilon_i \bigl(\tfrac{T w_i}{c_i}\bigr)^{1/p}$.
    \item Return 
          $\mathbf{q} = \boldsymbol{\mu} + \mathbf{A}^{-1}\mathbf{y}$.
\end{enumerate}
\end{restatable}
Proofs for Theorems \ref{thm:radial} and \ref{thm:microcanonical_radial} are presented in Appendices \ref{radial_proof_1} and \ref{radial_proof_2}, respectively. Combining these results, both terms in \Eqref{eq:kl} vanish simultaneously: the PE marginal admits exact sampling, \textit{and} the conditional measure on each level set can also be sampled directly. The two-stage scheme therefore recovers $\Pi$ in a single pass -- a one-shot sampler requiring no Markov chain.

Appendix \ref{radial_examples} discusses notable members of this radial class, such as the Gaussian and Student's $t$-distributions, together with joint plots of samples produced via the sampler described above. 

\subsection{General targets}
Beyond this special case, however, neither $\Pi_{\mathcal{U}}$ nor $\Pi_{\mathbf Q\mid \mathcal U=u}$ is usually available in a form that permits exact draws. We now develop practical approximations to each stage.

\subsubsection{Stage (i): Estimating the PE marginal}
\label{PE APPROX}
{\color{black}
\textbf{A note on tractability.} The target distribution $\Pi$ is defined on $\mathbb{R}^d$, where $d$ may be large, whereas its PE marginal $\Pi_{\mathcal U}$ is one-dimensional. The PE function $U(\mathbf q)$ collapses the entire state $\mathbf q$ to a single scalar, so that many distinct states are mapped to the same energy. 

Why is this beneficial? $\Pi$ may exhibit anisotropy, strong curvature, or other problematic features. However, the many-to-one aggregation suppresses much of the detailed geometric structure of the original target, so the PE marginal can be comparatively simple. Indeed, across the targets considered in our experiments, we observe that the density of $\Pi_{\mathcal U}$ typically takes a smooth, regular, Gamma- or chi-squared-like form (see Appendix \ref{ref_pes} for illustrations).

Consequently, for challenging targets, we anticipate that accurately estimating the PE marginal will often be easier than exploring the full distribution directly.
 
\textbf{Constructing the estimator.} The PE marginal can be expressed as an expectation of a random Dirac measure:}
\begin{equation}
\label{eq:dirac}
\Pi_{\mathcal{U}}(\mathrm{d}u) 
= \mathbb{E}_{\Pi}\!\left[
  \delta_{\mathcal{U}}(\mathrm{d}u)\right].
\end{equation}
Estimating $\Pi_{\mathcal{U}}$ requires samples from $\Pi$ 
that cover the full range of PEs. However, 
standard samplers typically fail to provide this, especially 
for challenging targets: certain energy regions, such as the 
tails, are rarely visited. So, we turn to umbrella sampling \citep{torrie1977}, which addresses this by 
introducing a family of biased distributions, each designed 
to steer sampling towards a different 
\emph{window} of the energy range\footnote{This range can be estimated cheaply from short pilot runs, with conservative overestimation preferred to truncating the
relevant energy mass.}. A standard choice is a 
harmonic bias: for $k = 1, \ldots, K$, define
\[
b_k(u) = \frac{\alpha}{2}(u - c_k)^2\,,
\]
where $c_k$ is the centre of the $k$-th window and 
$\alpha > 0$ is a shared stiffness parameter controlling 
the window width. It is important to space the windows so that adjacent windows overlap sufficiently.

The $k$-th biased distribution then has 
density
\[
\pi_k(\mathbf{q}) 
= \frac{\exp(-U_k(\mathbf{q}))}{Z_k}\,,
\qquad
U_k(\mathbf{q}) = U(\mathbf{q}) + b_k(U(\mathbf{q}))\,.
\]
The unbiased target is included as $k = 0$, with 
$\pi_0(\mathbf{q}) = \pi(\mathbf{q})$. 
For each $k$, we draw $N_k$ samples 
from $\pi_k$ using an MCMC method (HMC is a good choice) and pool them into a single 
collection $\textstyle \mathcal{D} = \{\mathbf{q}_n\}_{n=1}^N$, where 
$N = \smash{\Sigma_{k=1}^K} N_k$. No samples from the unbiased 
target are required ($N_0 = 0$). 

The expectation in \Eqref{eq:dirac} can then be estimated 
from $\mathcal{D}$ using MBAR \citep{shirts2008}, yielding the following:
\begin{equation}
\label{eq:mbar_approx}
\Pi_{\mathcal{U}}(\mathrm{d}u) 
\approx \widehat{\Pi}_{\mathcal{U}, N}(\mathrm{d}u)
:= \sum_{n=1}^{N} \widehat{W}_{0,n}\,
   \delta_{U(\mathbf{q}_n)}(\mathrm{d}u)\,,
\end{equation}
where the weights $\smash{\widehat{W}_{0,n}}$ are determined by the 
MBAR self-consistency equations (see 
Appendices~\ref{mbar0} and \ref{mbar1}). This defines a discrete probability 
measure placing mass $\smash{\widehat{W}_{0,n}}$ at $U(\mathbf{q}_n)$ for each $n$.

Sampling from $\widehat{\Pi}_{\mathcal{U},N}$ is trivial: draw some
$n \in \smash{\{1, \ldots, N\}}$ with probability $\smash{\widehat{W}_{0,n}}$ 
and return $U(\mathbf{q}_n)$. Moreover, under standard regularity
conditions, it is a consistent estimator of the true PE marginal.
\begin{restatable}[Consistency of the MBAR PE marginal estimator]{theorem}{mbarconsistency}
\label{thm:mbar_consistency}
Under the conditions stated in Appendix~\ref{consistencyproof}, as
\(N\to\infty\),
\[
\widehat\Pi_{\mathcal U,N}
\Rightarrow
\Pi_{\mathcal U}
\qquad \text{in probability}.
\]
Equivalently, for every bounded continuous function
\(g:\mathbb R\to\mathbb R\),
\[
\int g(u)\,\widehat{\Pi}_{\mathcal U,N}(\mathrm du)
\;\xrightarrow{\;p\;}\;
\int g(u)\,\Pi_{\mathcal U}(\mathrm du).
\]
\end{restatable}
{\color{black}\textbf{Conditions for efficient estimation.}  Theorem~\ref{thm:mbar_consistency} establishes that our estimator $\widehat{\Pi}_{\mathcal U,N}$ converges weakly to the true PE marginal under fairly mild assumptions (detailed in Appendix~\ref{consistencyproof}). This asymptotic guarantee does not, however, imply finite-sample efficiency.

In practice, efficient estimation additionally requires that: (i) the energy region containing essentially all relevant probability mass can be identified; and (ii) the within-window chains can adequately explore their respective PE ranges within a reasonable computational budget.

Condition (i) is usually straightforward to satisfy: the approximate energy range given by our short pilot runs can be padded before constructing the umbrella windows (a wider-than-necessary range is well-tolerated). If the range is nevertheless truncated, additional windows can be introduced and MBAR refitted using both the existing and new samples, without discarding previous work.

With regard to (ii), replica exchange can improve coverage within a PE window by periodically proposing swaps between neighbouring windows while preserving each window's target distribution. If necessary, problematic windows can also be excluded from the MBAR calculation, provided the remaining windows continue to cover the relevant energy range with sufficient overlap.}
\subsubsection{Stage (ii): Sampling on PE level sets}

Given a sampled energy $\hat{u}_i$ from Stage~(i), we must draw 
from the conditional measure $\Pi_{\mathbf Q\mid \mathcal U=\hat u_i}$ on the level set 
$\mathcal{L}_{\hat u_i} = \{\mathbf{q} : U(\mathbf{q}) = \hat u_i\}$. 
We appeal to the constrained HMC (CHMC) framework of 
\cite{brubaker2012}. CHMC extends HMC to sample from a 
distribution supported on a manifold 
$\mathcal{M} = \{\mathbf{q} : \mathbf c(\mathbf{q}) = \mathbf{0}\}$. 
In our setting, the constraint is scalar:
\(
c(\mathbf{q}) = U(\mathbf{q}) - \hat u_i\,.
\)  {\color{black} We emphasise that CHMC is not essential to the CMC framework: it provides one established and conceptually direct approach to sampling from $\Pi_{\mathbf Q\mid \mathcal U=\hat u_i}$, but other suitable constrained sampling methods could equally be employed.}

Appendix \ref{app:chmc} details the CHMC procedure, {\color{black} which admits convergence guarantees under suitable conditions. } However, in practice we care about 
finite-time performance, and the choice of starting point on 
$\mathcal{L}_{\hat u_i}$ turns out to be important. A natural approach is to treat finding a point on 
$\mathcal{L}_{\hat u_i}$ as an optimisation problem: given a 
target energy $\hat u_i$, solve 
$\min_{\mathbf{q}} (U(\mathbf{q}) - \hat u_i)^2$ with a suitable numerical solver. 
This yields a point ${\mathbf{q}}^*_i$ satisfying the 
energy constraint, but its location on the level set is 
determined by the optimisation landscape and the 
initialisation of the solver, not by where the target's 
conditional mass actually concentrates. The CHMC chain must 
then migrate from ${\mathbf{q}}^*_i$ to the typical set 
of $\Pi_{\mathbf Q\mid \mathcal U=\hat u_i}$, which can be slow.

Our energy marginal approximation from Section \ref{PE APPROX} offers a better 
alternative. By design, for each sampled energy $\hat u_i$, 
the pooled dataset $\mathcal{D}$ contains a sample 
$\mathbf{q}_n$ with $U(\mathbf{q}_n) =\hat  u_i$ exactly (since the energy samples are returned as $U(\mathbf{q}_n)$ 
for some $\mathbf{q}_n \in \mathcal{D}$). Crucially, this is not just an arbitrary point on
\(\mathcal L_{\hat u_i}\). Umbrella biasing depends only on \(U(\mathbf q)\),
and hence preserves the target conditional on each level set. The
associated \(\mathbf q_n\) is therefore a natural warm start for the CHMC chain
targeting \(\Pi_{\mathbf Q\mid \mathcal U=\hat u_i}\).

\subsubsection{Algorithm}
\label{algo}

We now combine the two stages into a concrete algorithm, which we refer to as CMC-CHMC.
\begin{enumerate}
    \item \textbf{Estimate the PE marginal.} Run umbrella 
          sampling with MBAR as described in 
          Section \ref{PE APPROX} to obtain 
          $\widehat{\Pi}_{\mathcal{U},N}$ and the pooled dataset 
          $\mathcal{D}$.
    \item \textbf{Sample energies.} Draw 
          $\hat u_1, \ldots, \hat u_M$ from 
          $\smash{\widehat{\Pi}_{\mathcal{U},N}}$. 
    \item \textbf{Initialise.} For each $\hat u_i$, 
          retrieve the corresponding 
          $\mathbf{q}_n \in \mathcal{D}$ with 
          $U(\mathbf{q}_n) = \hat u_i$.
    \item \textbf{Run CHMC on level sets.} For each $\hat u_i$, 
          run a CHMC chain on $\mathcal{L}_{\hat u_i}$ 
          initialised at $\mathbf{q}_n$.
    \item \textbf{(Optional)} Run an unconstrained MCMC chain (e.g., standard HMC) from each CHMC endpoint to {\color{black} reduce} any
          remaining error. 
\end{enumerate}
The effect of this procedure can be understood precisely through
\Eqref{eq:kl}. After Steps~1--2,
$\nu_{\mathcal{U}} = \widehat{\Pi}_{\mathcal{U},N}$, so \termone starts
small (how small depends on the quality of the approximation).\footnote{{\color{black}
Strictly, \(\mathrm{KL}(\widehat{\Pi}_{\mathcal U,N}\|\Pi_{\mathcal U})=\infty\)
when \(\Pi_{\mathcal U}\) is continuous, since
\(\widehat{\Pi}_{\mathcal U,N}\) is discrete for finite \(N\). Here
\termone should therefore be interpreted via a proxy for the PE-marginal KL, such as \Eqref{binnedkl}.}} Step~4 then attacks \termtwo  while leaving \termone untouched (the two error terms are decoupled). Given that we run CHMC for long enough on each level set, $\termtwo \to 0$. Finally, Step~5 provides a final polish. Because unconstrained MCMC targets $\Pi$ directly, it acts on the overall discrepancy 
$\mathrm{KL}(\nu\|\Pi)$, thereby reducing any residual error across 
\termone{} and \termtwo{}.

\subsubsection{Warm-starting MCMC}
\label{variant}
{\color{black} Note that the PE levels sampled above can also provide an energy-calibrated initialisation strategy for unconstrained MCMC methods.}
\begin{enumerate}
    \item \textbf{Estimate the PE marginal.} Run umbrella 
          sampling with MBAR to obtain 
          $\widehat{\Pi}_{\mathcal{U},N}$ and $\mathcal{D}$.
    \item \textbf{Sample energies.} Draw 
          $\hat u_1, \ldots, \hat u_M$ from 
          $\smash{\widehat{\Pi}_{\mathcal{U},N}}$.
    \item \textbf{Initialise.} For each $\hat u_i$, 
          retrieve the corresponding 
          $\mathbf{q}_n \in \mathcal{D}$ with 
          $U(\mathbf{q}_n) = \hat u_i$.
    \item \textbf{Run MCMC.} Run an unconstrained MCMC chain directly from each 
          $\mathbf{q}_n$. 
\end{enumerate}
Steps~1--2 make \termone small (as in Section \ref{algo}). In Step~4, we
target $\Pi$ itself, reducing the total
$\termone + \termtwo$ without distinguishing between the two
components. This is computationally cheaper than running constrained
dynamics, but the trade-off is clear: by forgoing a focused correction of \termtwo with CHMC, we place the burden on
unconstrained MCMC to recover the correct conditionals on each level set through its
ordinary exploration of~$\Pi$, which could be slower on geometrically
difficult targets.

{\color{black}In our experiments, Step~4 uses HMC, and we refer to this procedure as CMC-HMC.}

\section{Experiments}
\subsection{Methodology}
\label{methodology}
\textbf{Targets.}
We evaluate CMC on synthetic benchmarks, e.g., Neal's funnel \cite{neal2003} and the Rosenbrock function \cite{rosenbrock1960}, as well as real-world inference problems, including logistic regression on the German credit dataset \cite{hofmann1994}, a log-Gaussian Cox process on the Finnish pines dataset \cite{moller1998} and a selection from \texttt{posteriordb} \cite{magnusson2025}. Mathematical descriptions of these targets are deferred to Appendix \ref{target_descriptions}.

\textbf{Reference samples.}
Where possible, we use exact independent draws (e.g., Neal's funnel admits direct sampling from its generative construction) or reference samples provided by \texttt{posteriordb}. Otherwise, we generate reference draws using long, well-adapted NUTS chains, subject to the same quality criteria used by \texttt{posteriordb}.

\textbf{Baselines.}
We compare the CMC implementations in Sections~\ref{algo} and~\ref{variant} against static HMC and NUTS, each with two initialisation schemes: $\smash{\mathrm{Unif}([-2,2]^d)}$ and Pathfinder~\cite{zhang2022}.\footnote{{\color{black}Pathfinder is a well-established optimisation-based initialisation method for MCMC, using quasi-Newton optimisation trajectories and local curvature information to construct approximate posterior draws. As it is substantially more sophisticated than simple MAP initialisation, which returns only an optimiser endpoint, we do not include the latter as a separate baseline.}}

\textbf{Tuning.} For our primary experiments, we use an identity mass matrix and no adaptation during the sampling phase for all methods, to isolate the effect of CMC. For the unconstrained methods (static HMC, NUTS, and CMC-HMC), we set $\varepsilon$ to the median of adapted step sizes from short NUTS pilot chains (using a target acceptance probability of $\delta=0.9$), and $L$ (where applicable) to the median number of leapfrog steps recorded in further pilots at that fixed $\varepsilon$. For the RATTLE integrator in CMC-CHMC, the constrained dynamics typically require a smaller step size; we therefore reduce $\varepsilon$ accordingly.
 
\textbf{Metrics.} To measure overall distributional accuracy in $\mathbb R^d$, 
we draw $R$ unit vectors 
$\mathbf{v}_1, \ldots, \mathbf{v}_R$ and, at each checkpoint, project both the sampler output (the pooled ensemble of current states across all $M$
chains, treated as samples from $\nu$) and reference 
samples (samples from $\Pi$) onto each direction. For every 
projection, we compute two one-dimensional discrepancies: 
the Kolmogorov--Smirnov (KS) distance, which captures the 
maximum pointwise gap between the empirical CDFs, 
and the CDF integrated squared error (CDF-ISE),
\(
\int_{\mathbb R}
\left(
F_\nu(t)-F_\Pi(t)
\right)^2\,\mathrm dt\,,
\)
which measures CDF mismatch across the 
support. For both, we report the median 
over projections.\footnote{We utilise random projections rather than coordinate-wise comparisons since the latter only test individual parameter marginals, while projections also probe joint structure, including correlations and other low-dimensional dependencies.
}

While the random-projection distances above serve as our primary diagnostics, we can also track \termone directly via a binned approximation to $\mathrm{KL}(\nu_{\mathcal U}\|\Pi_{\mathcal U})$, as in Figure \ref{fig:funnel100-pe-kl}. Specifically, we can discretise the PE axis using common bins 
$B_1,\ldots,B_J$ for all methods, form empirical bin probabilities 
$p_j$ for the sampler and $r_j$ for the reference, and report
\begin{equation}
\widehat{\mathrm{KL}}
(\nu_{\mathcal U}\|\Pi_{\mathcal U})
=
\sum_{j=1}^J
\tilde p_j
\log
\frac{\tilde p_j}{\tilde r_j},
\label{binnedkl}
\end{equation}
where $\tilde p_j$ and $\tilde r_j$ denote pseudocount-smoothed and 
renormalised versions of $p_j$ and $r_j$.

We note that standard diagnostics (e.g., $\hat{R}$, ESS) are not applicable to CMC-CHMC, since each chain targets a distinct conditional distribution. For the CMC-HMC variant, these diagnostics are in principle valid (as all chains target \(\Pi\)), but are of limited use in our short-chain, warm-started regime.

\textbf{Reference floor.} Because the reference sample is finite, even a perfect sampler 
would not achieve zero in the metrics above. To account for this, we compute a 
\emph{reference floor} by repeatedly comparing reference 
subsamples, matched in size to the sampler output, 
against a held-out reference set using the same metrics. 
The median over these comparisons is plotted as the 
floor, together with their 95th percentile. A method reaching this threshold means that its samples are statistically indistinguishable from the reference.

\textbf{Averaging.}
All experiments are repeated over 10 independent seeds. 
After computing the per-seed metrics, we report the median across 
seeds, with shaded bands indicating the interquartile range.

\textit{Appendix \ref{impl_details} contains further experimental details. }

\subsection{Results}
\label{RESULTS}

\begin{wrapfigure}[15]{r}{0.52\linewidth}
    \vspace{-2.5em} 
    \centering
    \includegraphics[width=\linewidth]{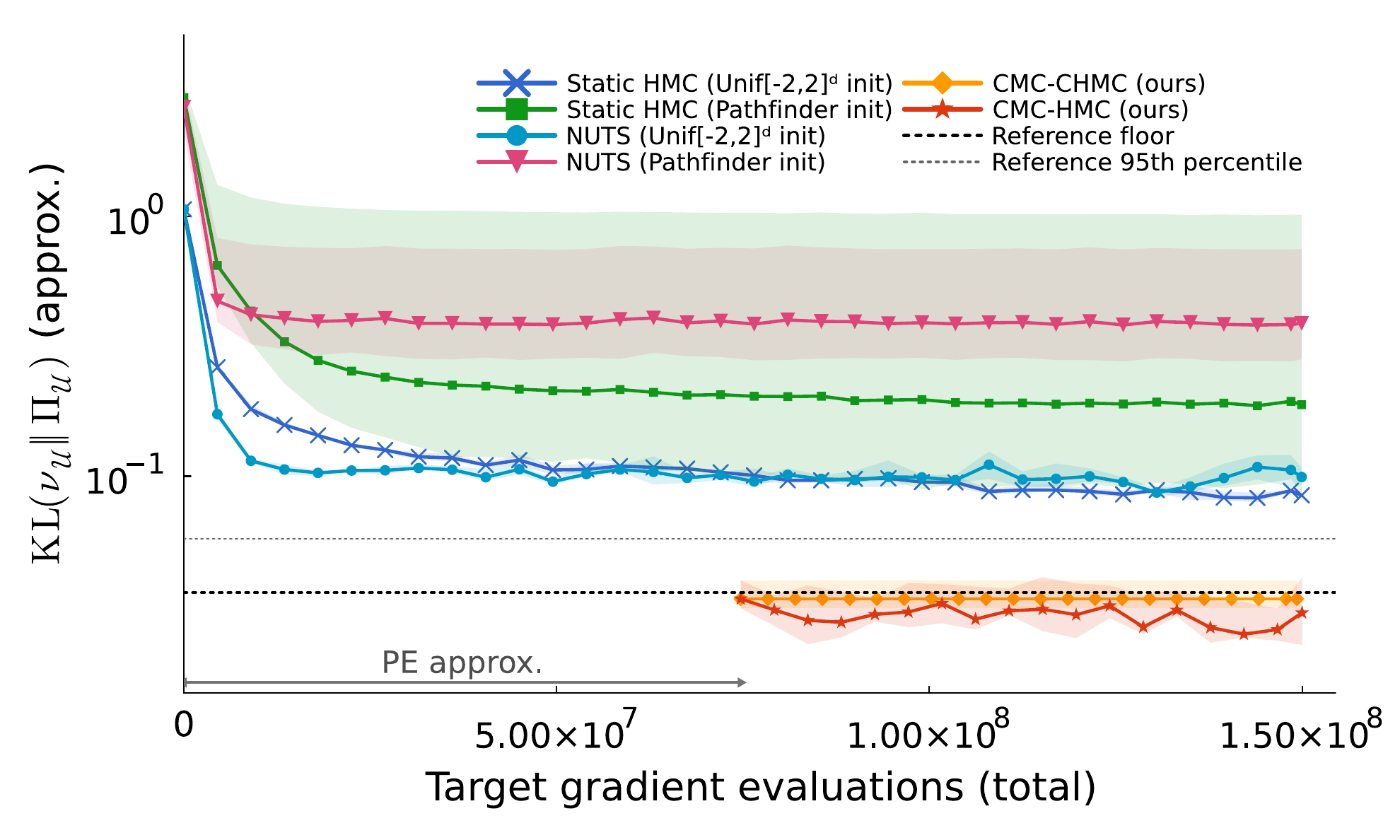}
    \caption{Convergence of the PE marginal on the 100-dimensional funnel. For each method, we track the proxy for \termone introduced in \Eqref{binnedkl}, as a function of cumulative target-gradient evaluations. Lower is better.}
    \label{fig:funnel100-pe-kl}
    \vspace{1em}
\end{wrapfigure}
We present convergence plots for two representative targets below, and report the remaining results in {Table}~\ref{tab:proj}.

\textbf{Neal's funnel (100D).} 

Neal's funnel \cite{neal2003} is a popular stress test for MCMC.
Its density has a narrow neck attached to a wide mouth, producing severe
scale variation and curvature across the state space. In 100D, this pathology is especially severe.

\begin{figure}[!ht]
    \centering
    \includegraphics[width=0.9\linewidth]{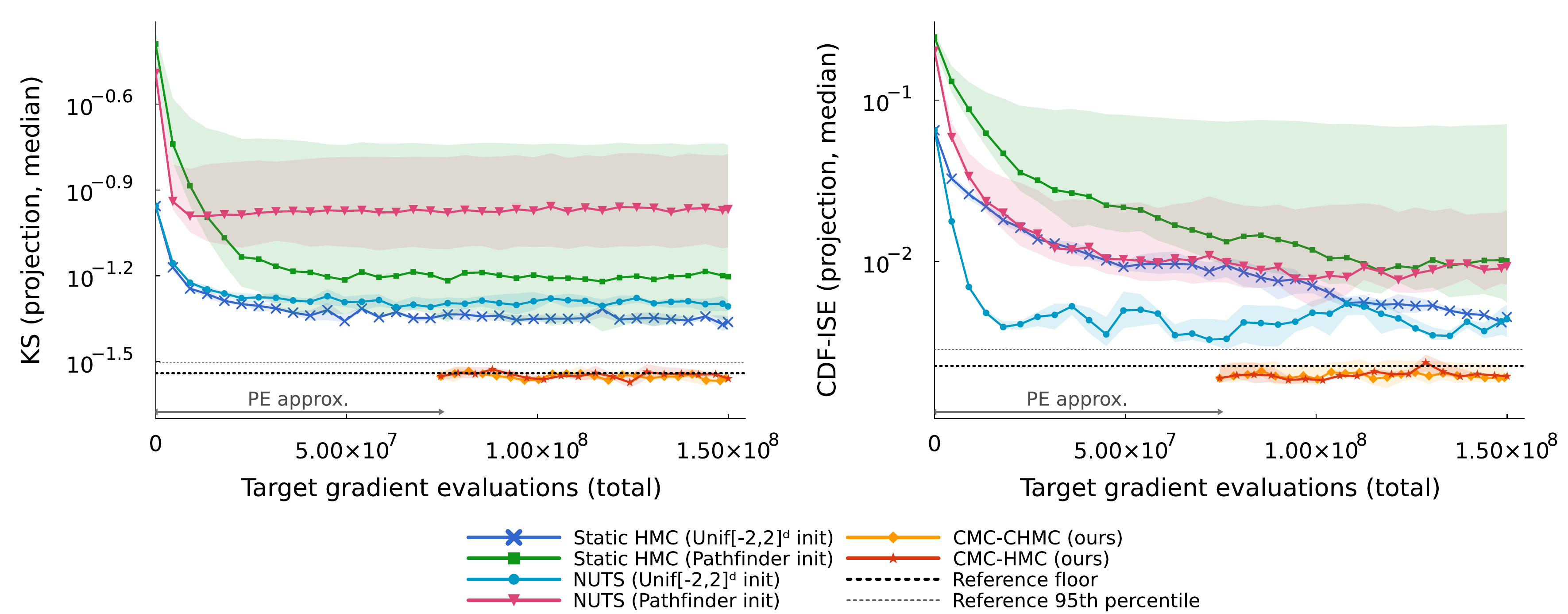}
    \caption{The evolution of random-projection distance metrics on the 100-dimensional funnel. For each method, we plot the median KS distance and CDF-ISE across random 1D projections against cumulative target-gradient evaluations. Lower is better.}
    \label{fig:funnel100-projection}
    \vspace{-0.2cm}
\end{figure}

Figures~\ref{fig:funnel100-pe-kl} and \ref{fig:funnel100-projection} illustrate, for each method, the evolution of the metrics in Section \ref{methodology} against total gradient evaluations. After the PE-approximation phase, CMC-CHMC and CMC-HMC start \textit{and} remain below the 95th-percentile reference threshold for each metric, while the baselines plateau above it.  \vspace{-0.25cm}

As a complementary diagnostic, Appendix \ref{cornerplot} shows a corner plot comparing the univariate marginals (diagonal) and pairwise joint structure (off-diagonal) of CMC's samples against exact draws. 

\begin{figure}[!ht]
\centering
\includegraphics[width=0.9\linewidth]{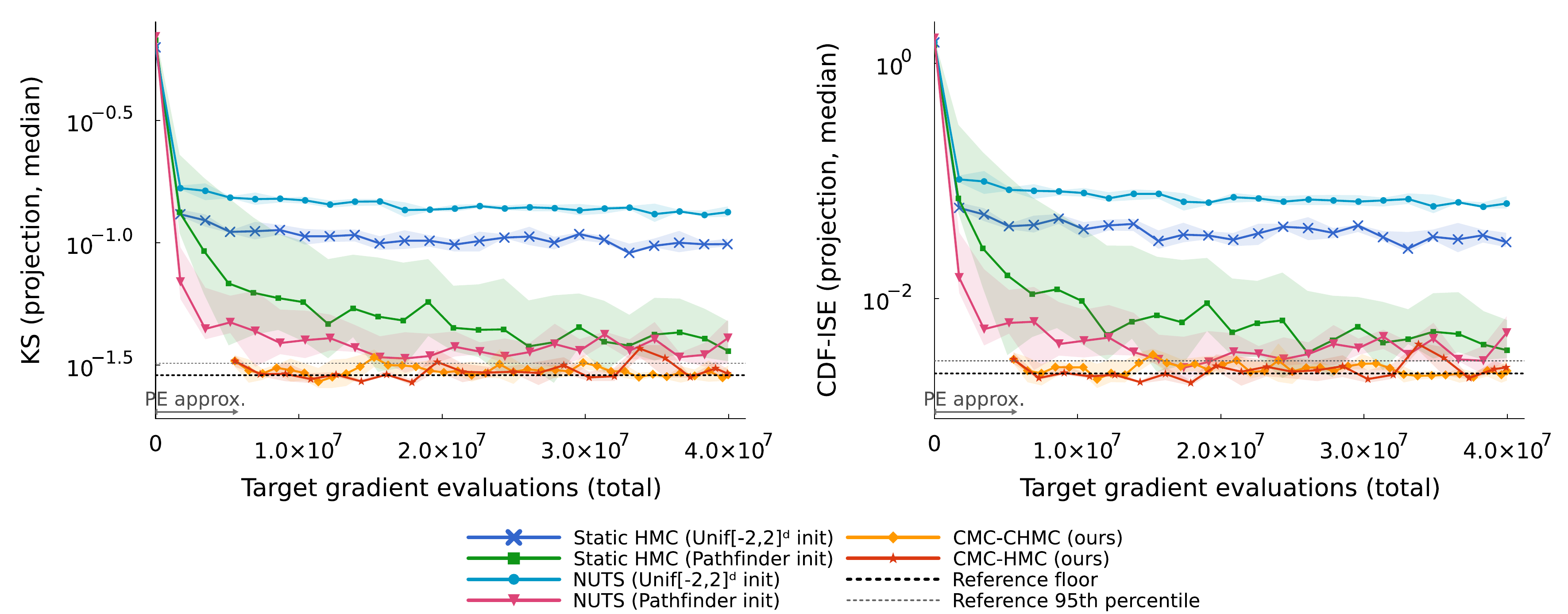}
    \caption{The evolution of random-projection distance metrics on the centred eight schools posterior. For each method, we plot the median KS distance and CDF-ISE across random 1D projections against cumulative target-gradient evaluations. Lower is better.}
    \label{eight_schools_proj} 
\end{figure}

\textbf{Eight Schools.} This is a classic hierarchical Bayesian model \cite{rubin1981}. In its centred
parameterisation, the posterior develops a funnel-like geometry, making it a demanding test case. We observe in Figure \ref{eight_schools_proj} that Pathfinder initialisation improves static HMC and NUTS, but CMC retains a clear advantage. \vspace{-0.4cm}

\textbf{Other results.} 
For brevity, we summarise the results for the remaining targets in Table~\ref{tab:proj}.  \vspace{-0.5cm}

\begin{table}[!ht]
\centering
\caption{First hitting time (millions of target-gradient evaluations) for random-projection diagnostics. Each entry is the earliest cumulative gradient-evaluation count at which both the median projected KS distance and median projected CDF-ISE fall below their respective 95th-percentile reference thresholds. Dashes indicate that these thresholds were not jointly reached over the range considered. `PF' = Pathfinder initialisation; `unif.' $= \mathrm{Unif}([-2,2]^d)$.} \vspace{0.1cm}
\label{tab:proj}
\small
\renewcommand{\arraystretch}{1.0}
\setlength{\tabcolsep}{4pt}

\begin{tabular}{
  l
  S[table-format=4.0]
  S[table-format=2.2]
  S[table-format=2.2]
  S[table-format=2.2]
  S[table-format=2.2]
  S[table-format=2.2]
  @{\hspace{2pt}}l
  S[table-format=2.2]
  @{\hspace{2pt}}l
}
\toprule
Target & {$d$}
  & {\makecell{HMC\\(unif.)}}
  & {\makecell{HMC\\(PF)}}
  & {\makecell{NUTS\\(unif.)}}
  & {\makecell{NUTS\\(PF)}}
  & \multicolumn{2}{c}{\makecell{CMC-CHMC\\total {\scriptsize (PE cost / post-PE)}}}
  & \multicolumn{2}{c}{\makecell{CMC-HMC\\total {\scriptsize (PE cost / post-PE)}}} \\
\midrule

\multirow{2}{*}{Neal's funnel}
  & 10 & {--} & {--} & {--} & {--}
  & \bfseries 4.62 & \pecost{4.62 / 0.00}
  & \bfseries 4.62 & \pecost{4.62 / 0.00} \\
  & 100 & {--} & {--} & {--} & {--}
  & \bfseries 74.69 & \pecost{74.69 / 0.00}
  & \bfseries 74.69 & \pecost{74.69 / 0.00} \\

Rosenbrock
  & 36 & {--} & {--} & 9.03 & 7.83
  & \bfseries 4.26 & \pecost{1.53 / 2.73}
  & 4.38 & \pecost{1.53 / 2.85} \\

Eight schools 
  & 10 & {--} & 15.51 & {--} & 15.21
  & 5.66 & \pecost{5.53 / 0.13}
  & \bfseries 5.65 & \pecost{5.53 / 0.12} \\

LSAT
  & 1006 & {--} & {--} & {--} & {--}
  & 10.37 & \pecost{10.07 / 0.31}
  & \bfseries 10.32 & \pecost{10.07 / 0.25} \\

Butterfly occupancy
  & 106 & {--} & 5.28 & 95.31 & 5.20
  & 4.53 & \pecost{1.87 / 2.65}
  & \bfseries 2.12 & \pecost{1.87 / 0.24} \\

2PL IRT
  & 144 & {--} & 5.29 & 52.43 & 3.85
  & \bfseries 1.58 & \pecost{1.58 / 0.00}
  & \bfseries 1.58 & \pecost{1.58 / 0.00} \\

\multirow{2}{*}{German credit }
  & 302 & 38.40 & {--} & 37.32 & {--}
  & \bfseries 21.34 & \pecost{21.34 / 0.00}
  & \bfseries 21.34 & \pecost{21.34 / 0.00} \\
  & 26 & 0.36 & 0.21 & 0.24 & \bfseries 0.09
  & 1.50 & \pecost{1.50 / 0.00}
  & 1.50 & \pecost{1.50 / 0.00} \\

Lotka--Volterra 
  & 8 & {--} & 0.12 & {--} & \bfseries 0.07
  & 0.61 & \pecost{0.61 / 0.00}
  & 0.61 & \pecost{0.61 / 0.00} \\

One-compartment PK 
  & 4 & {--} & 0.16 & {--} & \bfseries 0.06
  & 0.38 & \pecost{0.38 / 0.00}
  & 0.38 & \pecost{0.38 / 0.00} \\

SBLR (correlated)
  & 6 & {--} & 3.00 & {--} & \bfseries 0.39
  & 14.43 & \pecost{1.50 / 12.93}
  & 18.39 & \pecost{1.50 / 16.89} \\

AR(5)
  & 7 & {--} & 0.12 & {--} & \bfseries 0.06
  & 0.33 & \pecost{0.33 / 0.00}
  & 0.33 & \pecost{0.33 / 0.00} \\

ARMA(1,1)
  & 4 & {--} & \bfseries 0.02 & {--} & 0.03
  & 0.57 & \pecost{0.24 / 0.33}
  & 0.26 & \pecost{0.24 / 0.02} \\

Finnish pines
  & 64 & 0.12 & 0.09 & 0.12 & \bfseries 0.06
  & 1.21 & \pecost{1.21 / 0.00}
  & 1.21 & \pecost{1.21 / 0.00} \\

\bottomrule
\end{tabular}

\vspace*{-0.1cm}
\end{table}

Table~\ref{tab:proj_worst} in Appendix~\ref{app:diagnostics} reports the corresponding first hitting times using the \textit{maximum} of the KS and CDF-ISE values across random projections, with reference thresholds computed analogously. This captures discrepancies that may be obscured by the median.

To ensure that the performance of our baselines is not unduly limited by fixed step sizes and identity mass matrices, we revisit the targets they struggle with most using adapted NUTS and tuned MAMS.\footnote{For NUTS, we adapt the step size and diagonal mass matrix for each chain using 1,000 warmup iterations, targeting an acceptance probability of $0.9$. For MAMS, we use its BlackJAX implementation.  
} However, this does little to change the picture. They either still fail to converge or, even if they do, the cost of tuning substantially exceeds that of CMC's PE marginal approximation.
This suggests that CMC's first stage can be viewed as playing a role analogous to tuning, but considerably more cheaply and often more effectively. In particular, the cost of estimating ${{\Pi}_{\mathcal{U}}}$ is amortised across downstream chains: a relatively small number of umbrella chains is needed to construct the approximation, which is then shared by the entire ensemble. Moreover, since umbrella chains need only explore limited PE ranges, they can often use shorter trajectories than would be required for sampling the full target.

\newpage

\section{Discussion} 
\label{discussion}

The results above highlight two key questions that determine when CMC offers a practical advantage.

\textbf{How challenging is the target?}
On simpler targets, the baselines may already be strong, particularly when initialised with Pathfinder. For unimodal targets whose dominant mass is well approximated by a Gaussian, Pathfinder can provide representative initial states. In contrast, when the target has more complex geometry that is poorly captured by Pathfinder's local approximations, the baselines may converge slowly or fail to converge altogether.

\textbf{How close is CMC's initial ensemble to the target?}
Recall that umbrella sampling serves a dual purpose. First and foremost, it enables us to estimate the PE marginal. An accurate approximation depends primarily on the umbrella chains mixing sufficiently in energy. In addition, it provides energy-matched initial states for CMC's downstream chains. The quality of these depends on whether the umbrella chains also mix adequately in state space within their respective PE windows (this is likely an easier task than mixing over the full target). If so, the initial states will approximately follow the correct conditional distributions given PE,\footnote{Because the umbrella biases depend only on $U(\mathbf q)$, they preserve the target conditional distribution on each PE level set.} yielding an ensemble that is already representative of the target and requires little or no downstream repair. It then makes sense that CMC-HMC performs comparably to CMC-CHMC.\footnote{In fact, CMC-HMC often performs slightly better. There are two potential reasons for this. Firstly, the RATTLE integrator in CHMC typically requires smaller step sizes than leapfrog, increasing the number of gradient evaluations needed for a fixed trajectory length. In addition, although RATTLE is theoretically reversible, its numerical constraint solves may compromise this. Hence, we employ an explicit reverse-trajectory check at the expense of additional computational cost.} Otherwise, CMC's second stage is important for bringing the initial ensemble closer to the target.

Together, these two considerations give rise to four regimes:
\begin{enumerate}
    \item \textit{Challenging target; representative initial ensemble} (e.g., Neal's funnel, 2PL IRT). CMC requires virtually no downstream sampling and converges decisively faster than the baselines.

    \item \textit{Challenging target; imperfect initial ensemble} (e.g., Rosenbrock). CMC requires appreciable downstream sampling. Nevertheless, matching the PE marginal still provides a valuable head start, allowing CMC to outperform baselines that struggle with the target's geometry.

    \item \textit{Simple target; representative initial ensemble} (e.g., Finnish pines). CMC again requires essentially no downstream sampling but the upfront cost of estimating the PE marginal is difficult to justify.

    \item \textit{Simple target; imperfect initial ensemble} (e.g., SBLR). 
    CMC requires appreciable downstream sampling. The cost of this {and} estimating the PE marginal is difficult to justify.
\end{enumerate}

Beyond these regimes, a broader consideration for CMC is the choice of conditioning variable itself. Although conditioning on PE is not the only option and need not be optimal for every target, we believe it is well motivated: PE is a universally available scalar variable, its marginal $\Pi_{\mathcal U}$ can be tractably estimated, and the conditionals $\Pi_{\,\mathbf Q \mid \mathcal U=u}$ take a simple form. CMC's strong empirical performance on difficult targets further supports this choice.

Lastly, we acknowledge that multimodality remains outside the current scope of CMC. When well-separated modes occupy similar energy levels, estimating the PE marginal is not enough -- one must also allocate mass to each mode in the correct proportions. Extending CMC to such targets, e.g., by combining it with parallel tempering \cite{earl2005, hukushima1996, geyer1991}, is a promising future direction.

\section{Conclusion}
We have introduced Contour Monte Carlo (CMC), a framework that decouples sampling into estimating a one-dimensional potential-energy marginal and sampling conditionals on the corresponding level sets. CMC admits both an exact form for radial targets and a practical form for general targets. The latter is obtained by first approximating the PE marginal and then applying either constrained or unconstrained dynamics for the downstream sampling. Evaluating across a range of benchmark distributions, we observe that CMC delivers substantially faster convergence than HMC and NUTS on geometrically challenging targets. We hope that the energy-decomposition perspective underlying CMC proves useful beyond the specific algorithms presented here.

\newpage

\section*{NeurIPS Paper Checklist}

\begin{enumerate}

\item {\bf Claims}
    \item[] Question: Do the main claims made in the abstract and introduction accurately reflect the paper's contributions and scope?
    \item[] Answer: \answerYes 
    \item[] Justification: The main claims made in the abstract and introduction are consistent with and supported by the theoretical and empirical results presented in the paper.

\item {\bf Limitations}
    \item[] Question: Does the paper discuss the limitations of the work performed by the authors?
    \item[] Answer: \answerYes{} 
    \item[] Justification: Limitations are discussed in Section \ref{discussion}, and any assumptions made in the paper are explicitly stated. 
\newpage
\item {\bf Theory assumptions and proofs}
    \item[] Question: For each theoretical result, does the paper provide the full set of assumptions and a complete (and correct) proof?
    \item[] Answer: \answerYes{} 
    \item[] Justification: All theorems are stated with their corresponding assumptions, and full proofs are provided in Appendix~\ref{mathsupp}.

    \item {\bf Experimental result reproducibility}
    \item[] Question: Does the paper fully disclose all the information needed to reproduce the main experimental results of the paper to the extent that it affects the main claims and/or conclusions of the paper (regardless of whether the code and data are provided or not)?
    \item[] Answer: \answerYes{} 
    \item[] Justification: This is done in detail, e.g., Section \ref{methodology}, Appendices \ref{target_descriptions} and \ref{impl_details}, etc.

\item {\bf Open access to data and code}
    \item[] Question: Does the paper provide open access to the data and code, with sufficient instructions to faithfully reproduce the main experimental results, as described in supplemental material?
    \item[] Answer: \answerYes{} 
    \item[] Justification:  The paper provides a public code release. In addition, the experimental setup, target distributions, baselines and metrics are described in sufficient detail in the paper to support independent reimplementation. 

\item {\bf Experimental setting/details}
    \item[] Question: Does the paper specify all the training and test details (e.g., data splits, hyperparameters, how they were chosen, type of optimizer) necessary to understand the results?
    \item[] Answer: \answerYes{} 
    \item[] Justification: This is covered in detail in Section \ref{methodology} and Appendix \ref{impl_details}.

\item {\bf Experiment statistical significance}
    \item[] Question: Does the paper report error bars suitably and correctly defined or other appropriate information about the statistical significance of the experiments?
    \item[] Answer: \answerYes{} 
    \item[] Justification: Experimental results are aggregated over independent seeds. We report the median together with the 25th--75th percentile range, providing a robust summary of seed-to-seed variability.

\item {\bf Experiments compute resources}
    \item[] Question: For each experiment, does the paper provide sufficient information on the computer resources (type of compute workers, memory, time of execution) needed to reproduce the experiments?
    \item[] Answer: \answerYes{} 
    \item[] Justification: The experiments do not require specialised hardware and run on CPU workers. We therefore report computational cost primarily through cumulative target-gradient evaluations, which provide a hardware-independent measure of cost, rather than detailed memory or GPU-resource requirements. 
    
\item {\bf Code of ethics}
    \item[] Question: Does the research conducted in the paper conform, in every respect, with the NeurIPS Code of Ethics \url{https://neurips.cc/public/EthicsGuidelines}?
    \item[] Answer: \answerYes{} 
    \item[] Justification: We have checked and followed the NeurIPS Code of Ethics.

\item {\bf Broader impacts}
    \item[] Question: Does the paper discuss both potential positive societal impacts and negative societal impacts of the work performed?
    \item[] Answer: \answerNo{} 
    \item[] Justification: This paper presents work that aims to advance the fields of machine learning and Bayesian inference. There are many potential societal consequences of our work, none which we feel must be specifically highlighted here. 
    
\item {\bf Safeguards}
    \item[] Question: Does the paper describe safeguards that have been put in place for responsible release of data or models that have a high risk for misuse (e.g., pre-trained language models, image generators, or scraped datasets)?
    \item[] Answer: \answerNA{} 
    \item[] Justification: The work in this paper poses no risk of misuse.

\item {\bf Licenses for existing assets}
    \item[] Question: Are the creators or original owners of assets (e.g., code, data, models), used in the paper, properly credited and are the license and terms of use explicitly mentioned and properly respected?
    \item[] Answer: \answerYes{} 
    \item[] Justification: We cite the original papers for all code, data and models used in this paper.

\item {\bf New assets}
    \item[] Question: Are new assets introduced in the paper well documented and is the documentation provided alongside the assets?
    \item[] Answer: \answerNA{} 
    \item[] Justification: This paper does not release new assets.

\item {\bf Crowdsourcing and research with human subjects}
    \item[] Question: For crowdsourcing experiments and research with human subjects, does the paper include the full text of instructions given to participants and screenshots, if applicable, as well as details about compensation (if any)? 
    \item[] Answer: \answerNA{} 
    \item[] Justification: This paper does not involve crowdsourcing nor research with human subjects.

\item {\bf Institutional review board (IRB) approvals or equivalent for research with human subjects}
    \item[] Question: Does the paper describe potential risks incurred by study participants, whether such risks were disclosed to the subjects, and whether Institutional Review Board (IRB) approvals (or an equivalent approval/review based on the requirements of your country or institution) were obtained?
    \item[] Answer: \answerNA{} 
    \item[] Justification: This paper does not involve crowdsourcing nor research with human subjects. \newpage

\item {\bf Declaration of LLM usage}
    \item[] Question: Does the paper describe the usage of LLMs if it is an important, original, or non-standard component of the core methods in this research? Note that if the LLM is used only for writing, editing, or formatting purposes and does \emph{not} impact the core methodology, scientific rigor, or originality of the research, declaration is not required.
    \item[] Answer: \answerNA{} 
    \item[] Justification: Our work does not involve LLMs as any important, original, or non-standard components.

\end{enumerate}

\newpage


\appendix

\section{Mathematical Supplement}
\label{mathsupp}
\subsection{Auxiliary Lemmata}
\begin{lemma}[Invariance of KL divergence under 
deterministic augmentation]
\label{lem:augment}
Let $\nu$ and $\Pi$ be probability measures on 
$\mathbb{R}^d$ with $\nu \ll \Pi$, and let 
$U:\mathbb{R}^d \to \mathbb{R}$ be measurable. Define 
$\nu_{\mathbf{Q},\mathcal{U}}$ and 
$\Pi_{\mathbf{Q},\mathcal{U}}$ as the laws of 
$(\mathbf{Q}, U(\mathbf{Q}))$ under 
$\mathbf{Q} \sim \nu$ and $\mathbf{Q} \sim \Pi$ 
respectively. Then 
$\nu_{\mathbf{Q},\mathcal{U}} \ll 
\Pi_{\mathbf{Q},\mathcal{U}}$ and
\[
\mathrm{KL}(\nu_{\mathbf{Q},\mathcal{U}} \| 
\Pi_{\mathbf{Q},\mathcal{U}}) 
= \mathrm{KL}(\nu \| \Pi)\,.
\]
\end{lemma}

\begin{proof}
Let $C \in \mathcal{B}(\mathbb{R}^d) \otimes 
\mathcal{B}(\mathbb{R})$. By definition of 
$\nu_{\mathbf{Q},\mathcal{U}}$ as the law of 
$(\mathbf{Q}, U(\mathbf{Q}))$ with 
$\mathbf{Q} \sim \nu$,
\begin{equation}
\nu_{\mathbf{Q},\mathcal{U}}(C) 
= \mathbb{P}_\nu\!\left((\mathbf{Q}, U(\mathbf{Q})) 
   \in C\right) 
= \int_{\mathbb{R}^d} 
   \mathbf{1}\{(\mathbf{q}, U(\mathbf{q})) \in C\}\,
   \nu(\mathrm{d}\mathbf{q})\,.
\label{app_eq_1}
\end{equation}
Since $\nu \ll \Pi$, we have 
$\nu(\mathrm{d}\mathbf{q}) = 
\frac{\mathrm{d}\nu}{\mathrm{d}\Pi}(\mathbf{q})\,
\Pi(\mathrm{d}\mathbf{q})$, and so, substituting into \Eqref{app_eq_1},
\begin{equation}
\nu_{\mathbf{Q},\mathcal{U}}(C) 
= \int_{\mathbb{R}^d} 
\mathbf{1}\{(\mathbf{q}, U(\mathbf{q})) \in C\}\,
\frac{\mathrm{d}\nu}{\mathrm{d}\Pi}(\mathbf{q})\,
\Pi(\mathrm{d}\mathbf{q})\,.
\label{app_eq_2}
\end{equation}
For any measurable 
$\varphi:\mathbb{R}^d \times \mathbb{R} \to \mathbb{R}$, 
the definition of $\Pi_{\mathbf{Q},\mathcal{U}}$ gives
\[
\int_{\mathbb{R}^d \times \mathbb{R}} 
\varphi(\mathbf{q}, u)\,
\Pi_{\mathbf{Q},\mathcal{U}}
(\mathrm{d}\mathbf{q}, \mathrm{d}u)
= \int_{\mathbb{R}^d} 
\varphi(\mathbf{q}, U(\mathbf{q}))\,
\Pi(\mathrm{d}\mathbf{q})\,.
\]
Applying this with 
$\varphi(\mathbf{q}, u) = 
\mathbf{1}\{(\mathbf{q}, u) \in C\}\,
\frac{\mathrm{d}\nu}{\mathrm{d}\Pi}(\mathbf{q})$, 
we can rewrite \Eqref{app_eq_2} as follows:
\begin{align*}
\nu_{\mathbf{Q},\mathcal{U}}(C) 
&= \int_{\mathbb{R}^d} 
\mathbf{1}\{(\mathbf{q}, U(\mathbf{q})) \in C\}\,
\frac{\mathrm{d}\nu}{\mathrm{d}\Pi}(\mathbf{q})\,
\Pi(\mathrm{d}\mathbf{q}) \\
&= \int_{\mathbb{R}^d \times \mathbb{R}} 
\mathbf{1}\{(\mathbf{q}, u) \in C\}\,
\frac{\mathrm{d}\nu}{\mathrm{d}\Pi}(\mathbf{q})\,
\Pi_{\mathbf{Q},\mathcal{U}}
(\mathrm{d}\mathbf{q}, \mathrm{d}u) \\
&= \int_C 
\frac{\mathrm{d}\nu}{\mathrm{d}\Pi}(\mathbf{q})\,
\Pi_{\mathbf{Q},\mathcal{U}}
(\mathrm{d}\mathbf{q}, \mathrm{d}u)\,,
\end{align*}
allowing us to conclude, by the definition of the 
Radon--Nikodym derivative, that
\[
\frac{\mathrm{d}\nu_{\mathbf{Q},\mathcal{U}}}
{\mathrm{d}\Pi_{\mathbf{Q},\mathcal{U}}}
(\mathbf{q}, u) 
= \frac{\mathrm{d}\nu}{\mathrm{d}\Pi}(\mathbf{q})\,.
\]
This also establishes 
$\nu_{\mathbf{Q},\mathcal{U}} \ll 
\Pi_{\mathbf{Q},\mathcal{U}}$, since whenever 
$\Pi_{\mathbf{Q},\mathcal{U}}(C) = 0$ the integral 
above vanishes and so 
$\nu_{\mathbf{Q},\mathcal{U}}(C) = 0$.

Now computing the KL divergence:
\begin{align*}
\mathrm{KL}(\nu_{\mathbf{Q},\mathcal{U}} \| 
\Pi_{\mathbf{Q},\mathcal{U}})
&= \int_{\mathbb{R}^d \times \mathbb{R}} 
\log\!\left(
\frac{\mathrm{d}\nu_{\mathbf{Q},\mathcal{U}}}
{\mathrm{d}\Pi_{\mathbf{Q},\mathcal{U}}}
(\mathbf{q}, u)
\right)
\nu_{\mathbf{Q},\mathcal{U}}
(\mathrm{d}\mathbf{q}, \mathrm{d}u) \\
&= \int_{\mathbb{R}^d \times \mathbb{R}} 
\log\!\left(
\frac{\mathrm{d}\nu}{\mathrm{d}\Pi}(\mathbf{q})
\right)
\nu_{\mathbf{Q},\mathcal{U}}
(\mathrm{d}\mathbf{q}, \mathrm{d}u) \\
&= \int_{\mathbb{R}} 
\left(\int_{\mathbb{R}^d} 
\log\!\left(
\frac{\mathrm{d}\nu}{\mathrm{d}\Pi}(\mathbf{q})
\right)
\nu_{\mathbf{Q} \mid \mathcal{U}=u}
(\mathrm{d}\mathbf{q})
\right)
\nu_{\mathcal{U}}(\mathrm{d}u) \\
&= \int_{\mathbb{R}^d} 
\log\!\left(
\frac{\mathrm{d}\nu}{\mathrm{d}\Pi}(\mathbf{q})
\right)
\left(\int_{\mathbb{R}} 
\nu_{\mathbf{Q} \mid \mathcal{U}=u}
(\mathrm{d}\mathbf{q})\,
\nu_{\mathcal{U}}(\mathrm{d}u)
\right) \\
&= \int_{\mathbb{R}^d} 
\log\!\left(
\frac{\mathrm{d}\nu}{\mathrm{d}\Pi}(\mathbf{q})
\right)
\nu(\mathrm{d}\mathbf{q}) \\
&= \mathrm{KL}(\nu \| \Pi)\,.
\end{align*}
\end{proof}

\newpage
\begin{lemma}[Chain rule for KL divergence]
\label{lem:chain_rule}
Let $\nu_{\mathbf{Q},\mathcal{U}}$ and 
$\Pi_{\mathbf{Q},\mathcal{U}}$ be probability measures 
on $\mathbb{R}^d \times \mathbb{R}$ with 
$\nu_{\mathbf{Q},\mathcal{U}} \ll 
\Pi_{\mathbf{Q},\mathcal{U}}$. Let 
$\nu_{\mathcal{U}}$ and $\Pi_{\mathcal{U}}$ denote the 
marginals on $\mathbb{R}$, and let 
$\nu_{\mathbf{Q} \mid \mathcal{U}=u}$ and 
$\Pi_{\mathbf{Q} \mid \mathcal{U}=u}$ denote regular 
conditional distributions. Then
\[
\mathrm{KL}(\nu_{\mathbf{Q},\mathcal{U}} \| 
\Pi_{\mathbf{Q},\mathcal{U}})
= \mathrm{KL}(\nu_{\mathcal{U}} \| \Pi_{\mathcal{U}})
+ \int_{\mathbb{R}} 
\mathrm{KL}\!\left(
\nu_{\mathbf{Q} \mid \mathcal{U}=u} \| 
\Pi_{\mathbf{Q} \mid \mathcal{U}=u}
\right)
\nu_{\mathcal{U}}(\mathrm{d}u)\,.
\]
\end{lemma}

\begin{proof}
By definition,
\begin{equation}
\mathrm{KL}(\nu_{\mathbf{Q},\mathcal{U}} \| 
\Pi_{\mathbf{Q},\mathcal{U}})
= \int_{\mathbb{R}^d \times \mathbb{R}} 
\log\!\left(
\frac{\mathrm{d}\nu_{\mathbf{Q},\mathcal{U}}}
{\mathrm{d}\Pi_{\mathbf{Q},\mathcal{U}}}
(\mathbf{q}, u)
\right)
\nu_{\mathbf{Q},\mathcal{U}}
(\mathrm{d}\mathbf{q}, \mathrm{d}u)\,.
\label{app_eq_3}
\end{equation}
Factorising the Radon--Nikodym derivative,
\[
\frac{\mathrm{d}\nu_{\mathbf{Q},\mathcal{U}}}
{\mathrm{d}\Pi_{\mathbf{Q},\mathcal{U}}}
(\mathbf{q}, u)
= \frac{\mathrm{d}\nu_{\mathcal{U}}}
{\mathrm{d}\Pi_{\mathcal{U}}}(u)
\cdot
\frac{\mathrm{d}\nu_{\mathbf{Q} \mid \mathcal{U}=u}}
{\mathrm{d}\Pi_{\mathbf{Q} \mid \mathcal{U}=u}}
(\mathbf{q})\,,
\]
we see that the integral in \Eqref{app_eq_3} splits into two terms
\begin{align*}
\mathrm{KL}(\nu_{\mathbf{Q},\mathcal{U}} \| 
\Pi_{\mathbf{Q},\mathcal{U}}) &=\int_{\mathbb{R}^d \times \mathbb{R}} 
\log\!\left(
\frac{\mathrm{d}\nu_{\mathcal{U}}}
{\mathrm{d}\Pi_{\mathcal{U}}}(u)
\right)
\nu_{\mathbf{Q},\mathcal{U}}
(\mathrm{d}\mathbf{q}, \mathrm{d}u) \\
&\qquad+\;
\int_{\mathbb{R}^d \times \mathbb{R}} 
\log\!\left(
\frac{\mathrm{d}\nu_{\mathbf{Q} \mid \mathcal{U}=u}}
{\mathrm{d}\Pi_{\mathbf{Q} \mid \mathcal{U}=u}}
(\mathbf{q})
\right)
\nu_{\mathbf{Q},\mathcal{U}}
(\mathrm{d}\mathbf{q}, \mathrm{d}u)\,.\\[-0.2cm]
\end{align*}
Consider the first term. Noting that 
$\nu_{\mathbf{Q},\mathcal{U}}
(\mathrm{d}\mathbf{q}, \mathrm{d}u) 
= \nu_{\mathbf{Q} \mid \mathcal{U}=u}
(\mathrm{d}\mathbf{q})\,
\nu_{\mathcal{U}}(\mathrm{d}u)$,
it follows that \vspace{0.1cm}
\begin{align*}
\int_{\mathbb{R}^d \times \mathbb{R}} 
\log\!\left(
\frac{\mathrm{d}\nu_{\mathcal{U}}}
{\mathrm{d}\Pi_{\mathcal{U}}}(u)
\right)
\nu_{\mathbf{Q},\mathcal{U}}
(\mathrm{d}\mathbf{q}, \mathrm{d}u) &= \int_{\mathbb{R}} 
\left(\int_{\mathbb{R}^d} 
\log\!\left(
\frac{\mathrm{d}\nu_{\mathcal{U}}}
{\mathrm{d}\Pi_{\mathcal{U}}}(u)
\right)
\nu_{\mathbf{Q} \mid \mathcal{U}=u}
(\mathrm{d}\mathbf{q})\right)
\nu_{\mathcal{U}}(\mathrm{d}u) \\
&= \int_{\mathbb{R}} 
\log\!\left(
\frac{\mathrm{d}\nu_{\mathcal{U}}}
{\mathrm{d}\Pi_{\mathcal{U}}}(u)
\right)
\underbrace{\left(\int_{\mathbb{R}^d} 
\nu_{\mathbf{Q} \mid \mathcal{U}=u}
(\mathrm{d}\mathbf{q})\right)}_{=\,1}
\nu_{\mathcal{U}}(\mathrm{d}u) \\
&= \int_{\mathbb{R}} 
\log\!\left(
\frac{\mathrm{d}\nu_{\mathcal{U}}}
{\mathrm{d}\Pi_{\mathcal{U}}}(u)
\right)
\nu_{\mathcal{U}}(\mathrm{d}u) \\
&= \mathrm{KL}(\nu_{\mathcal{U}} \| 
\Pi_{\mathcal{U}})\,.
\end{align*}
Turning to the second term, \vspace{0.1cm}
\begin{align*}
\int_{\mathbb{R}^d \times \mathbb{R}} 
\log\!\left(
\frac{\mathrm{d}\nu_{\mathbf{Q} \mid \mathcal{U}=u}}
{\mathrm{d}\Pi_{\mathbf{Q} \mid \mathcal{U}=u}}
(\mathbf{q})
\right)
\nu_{\mathbf{Q},\mathcal{U}}
(\mathrm{d}\mathbf{q}, \mathrm{d}u) 
&= \int_{\mathbb{R}} 
\left(\int_{\mathbb{R}^d} 
\log\!\left(
\frac{\mathrm{d}\nu_{\mathbf{Q} \mid \mathcal{U}=u}}
{\mathrm{d}\Pi_{\mathbf{Q} \mid \mathcal{U}=u}}
(\mathbf{q})
\right)
\nu_{\mathbf{Q} \mid \mathcal{U}=u}
(\mathrm{d}\mathbf{q})\right)
\nu_{\mathcal{U}}(\mathrm{d}u) \\
&= \int_{\mathbb{R}} 
\mathrm{KL}\!\left(
\nu_{\mathbf{Q} \mid \mathcal{U}=u} \| 
\Pi_{\mathbf{Q} \mid \mathcal{U}=u}
\right)
\nu_{\mathcal{U}}(\mathrm{d}u)\,.
\end{align*}
Combining the two terms gives the result.
\end{proof}

\newpage

\begin{lemma}[$p$-norm integration formula]
\label{lem:pnorm}
Let $g : [0,\infty) \to \mathbb{R}$ be measurable such 
that the integrals below exist. Then
\[
\int_{\mathbb{R}^d} 
g\bigl(\|\mathbf{w}\|_p^p\bigr)\,\mathrm{d}\mathbf{w}
= C_{d,p}
\int_0^\infty g(s)\,s^{d/p - 1}\,\mathrm{d}s\,,
\]
where
\[
C_{d,p} = \frac{2^d\,\Gamma(1+1/p)^d}{\Gamma(d/p)}\,.
\]
\end{lemma}
\begin{proof}
Define
\[
f(\mathbf{w}) := \|\mathbf{w}\|_p^p 
= \sum_{i=1}^d |w_i|^p\,.
\]
This map assigns to each point 
$\mathbf{w} \in \mathbb{R}^d$ a scalar value in 
$[0,\infty)$. Hence it partitions $\mathbb{R}^d$ into 
the level sets
\[
f^{-1}(s) = \{\mathbf{w} \in \mathbb{R}^d : 
\|\mathbf{w}\|_p^p = s\}\,,
\]
that is, the sets of points with the same 
$\ell_p$-norm (up to the $p$-th power). Applying the 
coarea formula to the function $g(f(\mathbf{w}))$, we 
obtain
\[
\int_{\mathbb{R}^d} 
g(f(\mathbf{w}))\,\mathrm{d}\mathbf{w}
= \int_0^\infty
\left(
\int_{f^{-1}(s)}
\frac{g(f(\mathbf{w}))}
{\|\nabla f(\mathbf{w})\|_2}\,
\sigma_s(\mathrm{d}\mathbf{w})
\right)\mathrm{d}s\,.
\]
On the level set $f^{-1}(s)$ we have $f(\mathbf{w}) = s$, 
and therefore $g(f(\mathbf{w})) = g(s)$, which is 
constant with respect to $\mathbf{w}$. Hence it factors 
out of the inner integral:
\[
\int_{\mathbb{R}^d} 
g(f(\mathbf{w}))\,\mathrm{d}\mathbf{w}
= \int_0^\infty g(s)
\left(
\int_{f^{-1}(s)}
\frac{1}{\|\nabla f(\mathbf{w})\|_2}\,
\sigma_s(\mathrm{d}\mathbf{w})
\right)\mathrm{d}s\,.
\]
Define
\[
A(s) := \int_{f^{-1}(s)}
\frac{1}{\|\nabla f(\mathbf{w})\|_2}\,
\sigma_s(\mathrm{d}\mathbf{w})\,.
\]
Thus
\begin{equation}
\int_{\mathbb{R}^d} 
g(f(\mathbf{w}))\,\mathrm{d}\mathbf{w}
= \int_0^\infty g(s)\,A(s)\,\mathrm{d}s\,. \label{app_eq_6}
\end{equation}
To determine $A(s)$, consider the sublevel sets
\[
E_s := \{\mathbf{w} \in \mathbb{R}^d : 
f(\mathbf{w}) \leq s\}
= \{\mathbf{w} : \|\mathbf{w}\|_p \leq s^{1/p}\}\,,
\]
so $E_s$ is simply the $\ell_p$-ball of radius $s^{1/p}$. 
We again apply the coarea formula, now to the indicator 
function $\mathbf{1}_{\{f(\mathbf{w}) \leq s\}}$. This 
gives
\[
\int_{\mathbb{R}^d} 
\mathbf{1}_{\{f(\mathbf{w}) \leq s\}}\,
\mathrm{d}\mathbf{w}
= \int_0^\infty
\left(
\int_{f^{-1}(t)}
\frac{\mathbf{1}_{\{f(\mathbf{w}) \leq s\}}}
{\|\nabla f(\mathbf{w})\|_2}\,
\sigma_t(\mathrm{d}\mathbf{w})
\right)\mathrm{d}t\,.
\]
The left-hand side is just the volume of $E_s$. Using the 
standard formula for the volume of $\ell_p$-balls, we 
obtain
\[
\mathrm{vol}(E_s) 
= \frac{2^d\,\Gamma(1+1/p)^d}{\Gamma(1+d/p)}\,
s^{d/p}\,.
\]
Also, on the level set $f^{-1}(t)$ we have 
$f(\mathbf{w}) = t$, and therefore the indicator becomes 
$\mathbf{1}_{\{t \leq s\}}$. Thus
\begin{align*}
\frac{2^d\,\Gamma(1+1/p)^d}{\Gamma(1+d/p)}\,s^{d/p}
&= \int_0^\infty \mathbf{1}_{\{t \leq s\}}
\left(
\int_{f^{-1}(t)}
\frac{1}{\|\nabla f(\mathbf{w})\|_2}\,
\sigma_t(\mathrm{d}\mathbf{w})
\right)\mathrm{d}t \\
&= \int_0^s
\left(
\int_{f^{-1}(t)}
\frac{1}{\|\nabla f(\mathbf{w})\|_2}\,
\sigma_t(\mathrm{d}\mathbf{w})
\right)\mathrm{d}t \\
&= \int_0^s A(t)\,\mathrm{d}t\,.
\end{align*}
Differentiating with respect to $s$ yields
\[
A(s) = \frac{\mathrm{d}}{\mathrm{d}s}
\left[
\frac{2^d\,\Gamma(1+1/p)^d}{\Gamma(1+d/p)}\,s^{d/p}
\right]
= \frac{2^d\,\Gamma(1+1/p)^d}{\Gamma(d/p)}\,
s^{d/p-1}\,.
\]
Substituting this into \Eqref{app_eq_6}, we 
obtain
\[
\int_{\mathbb{R}^d} 
g(f(\mathbf{w}))\,\mathrm{d}\mathbf{w}
= \int_0^\infty g(s)\,A(s)\,\mathrm{d}s
= \frac{2^d\,\Gamma(1+1/p)^d}{\Gamma(d/p)}
\int_0^\infty g(s)\,s^{d/p-1}\,\mathrm{d}s\,.
\]
Recalling that $f(\mathbf{w}) = \|\mathbf{w}\|_p^p$, 
this is precisely
\[
\int_{\mathbb{R}^d} 
g\bigl(\|\mathbf{w}\|_p^p\bigr)\,\mathrm{d}\mathbf{w}
= C_{d,p}\int_0^\infty g(s)\,s^{d/p-1}\,\mathrm{d}s\,,
\]
where
\[
C_{d,p} = \frac{2^d\,\Gamma(1+1/p)^d}{\Gamma(d/p)}\,.
\]
\end{proof}

\subsection{Proof of Theorem \ref{thm:kl}} 
\label{kl_thm_proof}
\klenergydecomp*

\begin{proof}
Theorem~\ref{thm:kl} follows straightforwardly from Lemmas \ref{lem:augment} and \ref{lem:chain_rule}:
\[
\mathrm{KL}(\nu \| \Pi) 
\;\overset{\text{Lem.~\ref{lem:augment}}}{=}\;
\mathrm{KL}(\nu_{\mathbf{Q},\mathcal{U}} \| 
\Pi_{\mathbf{Q},\mathcal{U}})
\;\overset{\text{Lem.~\ref{lem:chain_rule}}}{=}\;
\mathrm{KL}(\nu_{\mathcal{U}} \| \Pi_{\mathcal{U}})
+ \int_{\mathbb{R}} 
\mathrm{KL}\!\left(
\nu_{\mathbf{Q} \mid \mathcal{U}=u} \| 
\Pi_{\mathbf{Q} \mid \mathcal{U}=u}
\right)
\nu_{\mathcal{U}}(\mathrm{d}u)\,. 
\] 
\end{proof}

\subsection{Proof of Theorem \ref{coarea}}
\label{coarea_thm_proof}

\coareathm*

\begin{proof}
 
We proceed in two steps.

{\color{black}\textbf{Note:} Since $U$ is locally Lipschitz, Rademacher's theorem guarantees that its gradient exists almost everywhere. Combined with the assumption that the critical set has Lebesgue measure zero, this allows us to exclude points where the gradient vanishes or is undefined when applying the coarea formula, without losing any probability mass.}

\noindent\textbf{Step 1: Identifying the potential energy 
density.}
Let $h:\mathbb{R} \to \mathbb{R}$ be a bounded and 
measurable test function. Applying the coarea formula to 
the function
\[
\mathbf{q} \mapsto h(U(\mathbf{q}))\,\pi(\mathbf{q})
\]
gives
\begin{align*}
\mathbb{E}_{\Pi}[h(\mathcal{U})]
&= \int_{\mathbb{R}^d} 
h(U(\mathbf{q}))\,\pi(\mathbf{q})\,
\mathrm{d}\mathbf{q} \\
&= \int_{\mathbb{R}}
\left(
\int_{\mathcal{L}_u}
h(U(\mathbf{q}))\,
\frac{\pi(\mathbf{q})}
{\|\nabla U(\mathbf{q})\|_2}\,
\sigma_u(\mathrm{d}\mathbf{q})
\right)\mathrm{d}u\,.
\end{align*}
On the level set $\mathcal{L}_u$, we have 
$U(\mathbf{q}) = u$, so $h(U(\mathbf{q})) = h(u)$ is 
constant with respect to $\mathbf{q}$. Hence
\begin{align*}
\mathbb{E}_{\Pi}[h(\mathcal{U})]
&= \int_{\mathbb{R}}
h(u)
\left(
\int_{\mathcal{L}_u}
\frac{\pi(\mathbf{q})}
{\|\nabla U(\mathbf{q})\|_2}\,
\sigma_u(\mathrm{d}\mathbf{q})
\right)\mathrm{d}u \\
&= \int_{\mathbb{R}} 
h(u)\,\pi_{\mathcal{U}}(u)\,\mathrm{d}u\,,
\end{align*}
where
\[
\pi_{\mathcal{U}}(u) := 
\int_{\mathcal{L}_u}
\frac{\pi(\mathbf{q})}
{\|\nabla U(\mathbf{q})\|_2}\,
\sigma_u(\mathrm{d}\mathbf{q})\,.
\]
Therefore $\pi_{\mathcal{U}}$ is the density 
(Radon--Nikodym derivative) of $\Pi_{\mathcal{U}}$ with 
respect to Lebesgue measure.

Moreover, since 
$\pi(\mathbf{q}) = Z^{-1}e^{-U(\mathbf{q})}$, we have 
$\pi(\mathbf{q}) = Z^{-1}e^{-u}$ on $\mathcal{L}_u$, 
and thus
\[
\pi_{\mathcal{U}}(u) = Z^{-1}e^{-u}
\int_{\mathcal{L}_u}
\frac{1}{\|\nabla U(\mathbf{q})\|_2}\,
\sigma_u(\mathrm{d}\mathbf{q})\,.
\]

\noindent\textbf{Step 2: Identifying the conditional 
distribution on each level set.}
Let $\phi:\mathbb{R}^d \to \mathbb{R}$ and
$h:\mathbb{R}\to\mathbb{R}$ be bounded and 
measurable test functions. From Theorem \ref{distintegration}, 
we know that for some conditional law 
$\Pi_{\mathbf{Q} \mid \mathcal{U}=u}$,
\begin{equation}
\mathbb{E}_{\Pi}[h(\mathcal{U})\phi(\mathbf{Q})]
= \int_{\mathbb{R}}
h(u)
\left[
\int_{\mathcal{L}_u}
\phi(\mathbf{q})\,
\Pi_{\mathbf{Q} \mid \mathcal{U}=u}
(\mathrm{d}\mathbf{q})
\right]
\pi_{\mathcal{U}}(u)\,\mathrm{d}u\,.
\label{app_eq_5}
\end{equation}
Applying the coarea formula to the function
\[
\mathbf{q} \mapsto 
h(U(\mathbf{q}))\,\phi(\mathbf{q})\,\pi(\mathbf{q})
\]
yields
\begin{align*}
\mathbb{E}_{\Pi}[h(\mathcal{U})\phi(\mathbf{Q})]
&= \int_{\mathbb{R}^d} 
h(U(\mathbf{q}))\,\phi(\mathbf{q})\,\pi(\mathbf{q})\,
\mathrm{d}\mathbf{q} \\
&= \int_{\mathbb{R}}
h(u)
\left[
\int_{\mathcal{L}_u}
\phi(\mathbf{q})\,
\frac{\pi(\mathbf{q})}
{\|\nabla U(\mathbf{q})\|_2}\,
\sigma_u(\mathrm{d}\mathbf{q})
\right]\mathrm{d}u\,.
\end{align*}
Since on $\mathcal{L}_u$ we have 
$\pi(\mathbf{q}) = Z^{-1}e^{-u}$, this becomes
\begin{equation}
\mathbb{E}_{\Pi}[h(\mathcal{U})\phi(\mathbf{Q})]
= \int_{\mathbb{R}}
h(u)\,Z^{-1}e^{-u}
\left[
\int_{\mathcal{L}_u}
\phi(\mathbf{q})\,
\frac{1}{\|\nabla U(\mathbf{q})\|_2}\,
\sigma_u(\mathrm{d}\mathbf{q})
\right]\mathrm{d}u\,.
\label{app_eq_4}
\end{equation}
Step~1 showed that
\[
\pi_{\mathcal{U}}(u) = Z^{-1}e^{-u}
\int_{\mathcal{L}_u}
\frac{1}{\|\nabla U(\mathbf{q})\|_2}\,
\sigma_u(\mathrm{d}\mathbf{q})\,,
\]
allowing us to rewrite, whenever \(0<\pi_{\mathcal U}(u)<\infty\) (so that the integral is positive and finite):
\[
Z^{-1}e^{-u} = 
\frac{\pi_{\mathcal{U}}(u)}
{\displaystyle\int_{\mathcal{L}_u}
\|\nabla U(\mathbf{q})\|_2^{-1}\,
\sigma_u(\mathrm{d}\mathbf{q})}\,.
\]

Substituting this into \Eqref{app_eq_4}:
\[
\mathbb{E}_{\Pi}[h(\mathcal{U})\phi(\mathbf{Q})]
= \int_{\mathbb{R}}
h(u)\,\pi_{\mathcal{U}}(u)
\left[
\frac{\displaystyle\int_{\mathcal{L}_u}
\phi(\mathbf{q})\,
\|\nabla U(\mathbf{q})\|_2^{-1}\,
\sigma_u(\mathrm{d}\mathbf{q})}
{\displaystyle\int_{\mathcal{L}_u}
\|\nabla U(\mathbf{q})\|_2^{-1}\,
\sigma_u(\mathrm{d}\mathbf{q})}
\right]\mathrm{d}u\,,
\]
where the integrand is taken to be zero
whenever $\pi_{\mathcal{U}}(u)\notin(0,\infty)$,
which does not affect the integral since these energies have zero probability of occurring.

Comparing with \Eqref{app_eq_5}, and since the identity
holds for all bounded measurable $h$ and $\phi$, we may take the conditional law to be
\[
\Pi_{\mathbf{Q} \mid \mathcal{U}=u}
(\mathrm{d}\mathbf{q})
= \frac{\|\nabla U(\mathbf{q})\|_2^{-1}\,
\sigma_u(\mathrm{d}\mathbf{q})}
{\displaystyle\int_{\mathcal{L}_u}
\|\nabla U(\mathbf{q})\|_2^{-1}\,
\sigma_u(\mathrm{d}\mathbf{q})}\,
\]
at every $u$ satisfying
$0<\pi_{\mathcal{U}}(u)<\infty$.

\end{proof}
\newpage
\subsection{Proof of Theorem \ref{thm:radial}}
\label{radial_proof_1}

\radialpemarginal*

\begin{proof}

We begin by stating the multivariate change of variables 
formula. If $\mathbf{Y} = g(\mathbf{X})$, where 
$g:\mathbb{R}^d \to \mathbb{R}^d$ is a bijective 
differentiable map, then
\begin{equation}
f_{\mathbf{Y}}(\mathbf{y}) 
= f_{\mathbf{X}}(\mathbf{x})\, 
\left|\det\!\left(
\frac{\partial \mathbf{x}}{\partial \mathbf{y}}
\right)\right|
\label{eq:cov}
\end{equation}
with $\mathbf{x} = g^{-1}(\mathbf{y})$.

Now introduce the change of variables
\[
\mathbf{Z} = \mathbf{A}(\mathbf{Q} - \boldsymbol{\mu})\,.
\]
$\mathbf{Q}$ has density $\pi$, so \Eqref{eq:cov} gives
\[
\pi_{\mathbf{Z}}(\mathbf{z}) 
= \pi(\boldsymbol{\mu} + \mathbf{A}^{-1}\mathbf{z})\,
\bigl|\det(\mathbf{A}^{-1})\bigr|\,.
\]

Since
\[
S(\boldsymbol{\mu} + \mathbf{A}^{-1}\mathbf{z}) 
= \|\mathbf{A}(\boldsymbol{\mu} 
+ \mathbf{A}^{-1}\mathbf{z} - \boldsymbol{\mu})\|_{p,\mathbf{c}}^{p} 
= \|\mathbf{z}\|_{p,\mathbf{c}}^{p}\,,
\]
it follows that
\[
\pi(\boldsymbol{\mu} + \mathbf{A}^{-1}\mathbf{z}) 
\propto \exp\bigl(-\psi(\|\mathbf{z}\|_{p,\mathbf{c}}^{p})\bigr)
\]
and absorbing $\bigl|\det(\mathbf{A}^{-1})\bigr|$ into 
the normalisation constant,
\[
\pi_{\mathbf{Z}}(\mathbf{z}) 
\propto \exp\bigl(-\psi(\|\mathbf{z}\|_{p,\mathbf{c}}^{p})\bigr)\,.
\]
Next, define
\[
W_i = c_i^{1/p}\,Z_i, \qquad i = 1, \ldots, d,
\]
or equivalently
\[
\mathbf{W} = \mathbf{D}\mathbf{Z}, \qquad
\mathbf{D} = \operatorname{diag}(c_1^{1/p}, \ldots, c_d^{1/p})\,.
\]
Then
\[
\mathbf{Z} = \mathbf{D}^{-1}\mathbf{W}, \qquad
\mathbf{D}^{-1} 
= \operatorname{diag}(c_1^{-1/p}, \ldots, c_d^{-1/p}),
\]
and so
\[
\left|\det\!\left(
\frac{\partial \mathbf{z}}{\partial \mathbf{w}}
\right)\right| 
= \left|\det(\mathbf{D}^{-1})\right| 
= \prod_{i=1}^d c_i^{-1/p}\,,
\]
since $c_i^{-1/p} > 0$ for all $i$.

Applying \Eqref{eq:cov} again,
\[
\pi_{\mathbf{W}}(\mathbf{w}) 
= \pi_{\mathbf{Z}}(\mathbf{D}^{-1}\mathbf{w})\,
\left|\det(\mathbf{D}^{-1})\right|\,.
\]

Now
\[
\|\mathbf{D}^{-1}\mathbf{w}\|_{p,\mathbf{c}}^{p} 
= \sum_{i=1}^d c_i\,|c_i^{-1/p} w_i|^p 
= \sum_{i=1}^d c_i\,c_i^{-1}|w_i|^p 
= \sum_{i=1}^d |w_i|^p 
= \|\mathbf{w}\|_p^p\,,
\]
where we used $|c_i^{-1/p}|^p = c_i^{-1}$, which holds 
since $c_i > 0$. Hence
\[
\pi_{\mathbf{Z}}(\mathbf{D}^{-1}\mathbf{w}) 
\propto \exp\bigl(-\psi(\|\mathbf{w}\|_p^p)\bigr)\,,
\]
and
\[
\pi_{\mathbf{W}}(\mathbf{w}) 
\propto \exp\bigl(-\psi(\|\mathbf{w}\|_p^p)\bigr)\,
\prod_{i=1}^d c_i^{-1/p} 
\propto \exp\bigl(-\psi(\|\mathbf{w}\|_p^p)\bigr)\,.
\]

Combining the two transformations above,
\[
R \coloneqq S(\mathbf{Q}) 
= \|\mathbf{Z}\|_{p,\mathbf{c}}^p 
= \|\mathbf{W}\|_p^p\,.
\]
We now compute the cumulative distribution function of $R$. 
By definition,
\begin{align*}
\mathbb{P}(R \leq r)
&= \mathbb{P}(\|\mathbf{W}\|_p^p \leq r) \\
&= \mathbb{P}\!\left(\mathbf{W} \in 
   \{\mathbf{w} \in \mathbb{R}^d : 
   \|\mathbf{w}\|_p^p \leq r\}\right) \\
&= \int_{\{\|\mathbf{w}\|_p^p \leq r\}} 
   \pi_{\mathbf{W}}(\mathbf{w})\,
   \mathrm{d}\mathbf{w} \\
&= \frac{\displaystyle\int_{\mathbb{R}^d}
   \mathbf{1}_{\{\|\mathbf{w}\|_p^p \leq r\}}
   \exp\bigl(-\psi(\|\mathbf{w}\|_p^p)\bigr)\,
   \mathrm{d}\mathbf{w}}
   {\displaystyle\int_{\mathbb{R}^d}
   \exp\bigl(-\psi(\|\mathbf{w}\|_p^p)\bigr)\,
   \mathrm{d}\mathbf{w}}\,
\end{align*}

For the numerator, Lemma~\ref{lem:pnorm} gives
\begin{align*}
\int_{\mathbb{R}^d}
\mathbf{1}_{\{\|\mathbf{w}\|_p^p \leq r\}}
\exp\bigl(-\psi(\|\mathbf{w}\|_p^p)\bigr)\,
\mathrm{d}\mathbf{w}
&= C_{d,p}\int_0^\infty 
   \mathbf{1}_{\{\alpha \leq r\}}\,
   e^{-\psi(\alpha)}\,\alpha^{d/p-1}\,
   \mathrm{d}\alpha \\
&= C_{d,p}\int_0^r 
   e^{-\psi(\alpha)}\,\alpha^{d/p-1}\,
   \mathrm{d}\alpha\,.
\end{align*}
For the denominator, Lemma~\ref{lem:pnorm} gives
\[
\int_{\mathbb{R}^d}
\exp\bigl(-\psi(\|\mathbf{w}\|_p^p)\bigr)\,
\mathrm{d}\mathbf{w}
= C_{d,p}\int_0^\infty 
  e^{-\psi(\alpha)}\,\alpha^{d/p-1}\,
  \mathrm{d}\alpha\,.
\]
Substituting these into the above fraction, we obtain
\[
\mathbb{P}(R \leq r)
= \frac{\displaystyle\int_0^r 
  e^{-\psi(\alpha)}\,\alpha^{d/p-1}\,
  \mathrm{d}\alpha}
  {\displaystyle\int_0^\infty 
  e^{-\psi(\alpha)}\,\alpha^{d/p-1}\,
  \mathrm{d}\alpha}\,,
\qquad r \geq 0\,.
\]
Differentiating with respect to $r$ yields the density 
of $R$:
\[
\pi_R(r)
= \frac{e^{-\psi(r)}\,r^{d/p-1}}
  {\displaystyle\int_0^\infty 
  e^{-\psi(\alpha)}\,\alpha^{d/p-1}\,
  \mathrm{d}\alpha}\,,
\qquad r \geq 0\,.
\]

Finally, observe that
\[
\mathcal{U} \coloneqq U(\mathbf{Q}) = \psi(R)\,.
\]
Since $\psi$ is strictly increasing, it is invertible on 
$[0,\infty)$, with inverse
\[
\psi^{-1} : \psi([0,\infty)) \to [0,\infty)\,.
\]
By the one-dimensional change-of-variables formula,
\[
\pi_{\mathcal{U}}(u) 
= \pi_R(\psi^{-1}(u))\,
\left|\frac{\mathrm{d}}{\mathrm{d}u}
\psi^{-1}(u)\right|\,.
\]
Since $\psi \in C^1$ and $\psi'(r) > 0$ for all 
$r \geq 0$, the inverse function theorem implies that 
$\psi^{-1}$ is $C^1$ on $\psi([0,\infty))$, with
\[
\frac{\mathrm{d}}{\mathrm{d}u}\psi^{-1}(u) 
= \frac{1}{\psi'(\psi^{-1}(u))}\,.
\]
Also because $\psi'(r) > 0$, we have
\[
\left|\frac{\mathrm{d}}{\mathrm{d}u}\psi^{-1}(u)\right| 
= \frac{\mathrm{d}}{\mathrm{d}u}\psi^{-1}(u) 
= \frac{1}{\psi'(\psi^{-1}(u))}\,.
\]
Therefore,
\[
\pi_{\mathcal{U}}(u) 
= \frac{e^{-\psi(\psi^{-1}(u))}\,
  (\psi^{-1}(u))^{d/p-1}}
  {\psi'(\psi^{-1}(u))\displaystyle\int_0^\infty 
  e^{-\psi(\alpha)}\,\alpha^{d/p-1}\,
  \mathrm{d}\alpha}\,.
\]
Using $\psi(\psi^{-1}(u)) = u$, this simplifies to
\[
\pi_{\mathcal{U}}(u) 
= \frac{e^{-u}\,(\psi^{-1}(u))^{d/p-1}}
  {\psi'(\psi^{-1}(u))\displaystyle\int_0^\infty 
  e^{-\psi(\alpha)}\,\alpha^{d/p-1}\,
  \mathrm{d}\alpha}\,,
\qquad u \in \psi([0,\infty))\,.
\]
This completes the proof.
\end{proof}

\subsection{Proof of Theorem \ref{thm:microcanonical_radial}}
\label{radial_proof_2}

\radialmicrocanonical*
\begin{proof}
For the class of distributions considered, the potential 
energy is
\[
U(\mathbf{q}) = \psi(S(\mathbf{q})), \qquad
S(\mathbf{q}) = \sum_{i=1}^{d} c_i\,
\big|(\mathbf{A}(\mathbf{q} - \boldsymbol{\mu}))_i\big|^{p}\,.
\]
We introduce $\mathbf{y} = \mathbf{A}(\mathbf{q} 
- \boldsymbol{\mu})$ such that
\begin{equation}
U(\mathbf{y}) = \psi(S(\mathbf{y})), \qquad
S(\mathbf{y}) = \sum_{i=1}^d c_i |y_i|^p 
= \|\mathbf{y}\|_{p,\mathbf{c}}^p\,,
\label{eq:U_y}
\end{equation}
and we work with the corresponding level set in 
$\mathbf{y}$-space, 
$\mathcal{L}_u^{(\mathbf{y})} = \{\mathbf{y} : 
U(\mathbf{y}) = u\}$, with 
$\mathcal{L}_u^{(\mathbf{y})} = \mathbf{A}\big(
\mathcal{L}_u^{(\mathbf{q})} - \boldsymbol{\mu}\big)$.

From \Eqref{eq:U_y}, the gradient of $U$ with respect 
to $\mathbf{y}$ is
\[
\nabla_{\mathbf{y}} U(\mathbf{y}) 
= \psi'(S(\mathbf{y}))\,
\nabla_{\mathbf{y}} S(\mathbf{y})\,.
\]
If we note that
\[
\frac{\partial S(\mathbf{y})}{\partial y_j} 
= c_j\,p\,|y_j|^{p-1}\,\mathrm{sgn}(y_j)\,,
\]
it follows that
\[
\nabla_{\mathbf{y}} S(\mathbf{y}) 
= \left[c_i\,p\,|y_i|^{p-1}\,
\mathrm{sgn}(y_i)\right]_{i=1}^d
\]
and
\[
\nabla_{\mathbf{y}} U(\mathbf{y}) 
= \psi'(S(\mathbf{y}))\,p\,
\left[c_i\,|y_i|^{p-1}\,
\mathrm{sgn}(y_i)\right]_{i=1}^d\,.
\]
We are interested in the $\ell_2$ norm of the gradient, 
which evaluates to
\[
\|\nabla_{\mathbf{y}} U(\mathbf{y})\|_2 
= \psi'(S(\mathbf{y}))\,p\,
\left(\sum_{i=1}^d c_i^2\,
|y_i|^{2p-2}\right)^{1/2}\,.
\]
We want the conditional distribution on 
$\mathcal{L}_u^{(\mathbf{y})}$ to satisfy
\begin{align}
\Pi_{\mathbf{Q} \mid \mathcal{U}=u}
(\mathrm{d}\mathbf{y}) 
&\propto \frac{\sigma_u(\mathrm{d}\mathbf{y})}
{\|\nabla_{\mathbf{y}} U(\mathbf{y})\|_2} \notag \\
&= \frac{\sigma_u(\mathrm{d}\mathbf{y})}
{\psi'(S(\mathbf{y}))\,p\,
\left(\sum_{i=1}^d c_i^2\,
|y_i|^{2p-2}\right)^{1/2}} \notag \\
&\propto \frac{\sigma_u(\mathrm{d}\mathbf{y})}
{\left(\sum_{i=1}^d c_i^2\,
|y_i|^{2p-2}\right)^{1/2}}\,,
\label{eq:micro_density}
\end{align}
where the last step holds because, on 
$\mathcal{L}_u^{(\mathbf{y})}$, $U(\mathbf{y}) = u$ and 
hence, from \Eqref{eq:U_y}, $S(\mathbf{y})$ is also 
constant:
\[
S(\mathbf{y}) = \psi^{-1}(u) \eqqcolon T\,,
\]
so that $\psi'(S(\mathbf{y})) = \psi'(T)$ is constant 
and can be absorbed into the proportionality constant, 
along with $p$.

It follows from \Eqref{eq:micro_density} that the conditional density,
with respect to surface measure \(\sigma_u\), is
\[
\pi_{\mathbf Q\mid \mathcal U=u}(\mathbf y)
\propto
\left(\sum_{i=1}^d c_i^2 |y_i|^{2p-2}\right)^{-1/2}.
\]
Now, we parameterise $\mathcal{L}_u^{(\mathbf{y})}$ in 
terms of relative coordinate contributions and signs:
\begin{align*}
w_i &= \frac{c_i\,|y_i|^p}{T} \quad 
\left(w_i \geq 0,\; \sum_i w_i = 1\right)\,, \\
\varepsilon_i &\in \{\pm 1\}\,.
\end{align*}
Given $w_1, \ldots, w_d$ and signs 
$\varepsilon_1, \ldots, \varepsilon_d$, it is possible to 
reconstruct $y_i$ as:
\[
|y_i| = \left(\frac{T w_i}{c_i}\right)^{1/p}, \qquad
y_i = \varepsilon_i\,|y_i|\,.
\]

Let us first work only in the first orthant, 
$\mathcal{L}_u^{(\mathbf{y},1)}$, i.e., the part of 
$\mathcal{L}_u^{(\mathbf{y})}$ where all 
$\varepsilon_i = +1$. So, we have a mapping
\[
\eta: \Delta^{d-1} \to 
\mathcal{L}_u^{(\mathbf{y},1)}, \quad
y_i = \eta_i(\mathbf{w}) 
= \left(\frac{T w_i}{c_i}\right)^{1/p}\,.
\]

Typically, in a change of variables, we would expect the 
densities to be related via the determinant of the 
Jacobian, but in our case the Jacobian of the mapping is 
not square (so the determinant is not defined). 
Specifically, it has $d$ rows (because 
$\mathcal{L}_u^{(\mathbf{y},1)}$ is embedded in 
$\mathbb{R}^d$) and $(d-1)$ columns ($\mathbf{w}$ is 
constrained such that its elements sum to $1$, so it is 
intrinsically $(d-1)$-dimensional). Hence, we instead use
\[
\pi_{\mathbf{Q} \mid \mathcal{U}=u}
(\mathbf{y} \mid \mathbf{y} \geq \mathbf{0})
= \frac{\pi_{\mathbf{W}}(\mathbf{w})}
{\sqrt{\det\,\mathbf{J}_\eta^\top 
\mathbf{J}_\eta}}\,.
\]

Note that 
$[\mathbf{J}_\eta]_{ij} = \dfrac{\partial y_i}
{\partial w_j}$. For $j = 1, \ldots, d-1$,
\[
\frac{\partial y_i}{\partial w_j} = \begin{cases}
\dfrac{1}{p}\!\left(\dfrac{T}{c_j}\right)^{1/p} 
w_j^{1/p - 1}, & i = j, \\[1em]
-\dfrac{1}{p}\!\left(\dfrac{T}{c_d}\right)^{1/p} 
w_d^{1/p - 1}, & i = d, \\[1em]
0, & \text{otherwise.}
\end{cases}
\]
Note that the case $i = d$ is different because $w_d$ is 
defined as
\[
w_d = 1 - \sum_{i=1}^{d-1} w_i\,.
\]
So each column $j$ has only two nonzeros (row $j$ and 
row $d$). Because of the 2-nonzero structure, 
$\mathbf{J}_\eta^\top \mathbf{J}_\eta$ has the form
\[
\mathbf{J}_\eta^\top \mathbf{J}_\eta 
= \mathrm{diag}(k_1^2, \ldots, k_{d-1}^2) 
+ \mathbf{r}\mathbf{r}^\top\,,
\]
with
\[
k_j \coloneqq \frac{1}{p}\!
\left(\frac{T}{c_j}\right)^{1/p} w_j^{1/p - 1}, 
\qquad
r_j \coloneqq -\frac{1}{p}\!
\left(\frac{T}{c_d}\right)^{1/p} w_d^{1/p - 1}\,.
\]
From the matrix determinant lemma,
\[
\det(\mathbf{J}_\eta^\top \mathbf{J}_\eta) 
= \Bigg(\prod_{j=1}^{d-1} k_j^2\Bigg)
\left(1 + \sum_{j=1}^{d-1} 
\frac{r_j^2}{k_j^2}\right)\,.
\]
Simplifying,
\[
\frac{r_j^2}{k_j^2} 
= \frac{\left(\frac{T}{c_d}\right)^{2/p} 
w_d^{2(1/p - 1)}}
{\left(\frac{T}{c_j}\right)^{2/p} 
w_j^{2(1/p - 1)}} 
= \left(\frac{c_j}{c_d}\right)^{2/p}
\left(\frac{w_d}{w_j}\right)^{2(1/p - 1)}\,.
\]
and thus,
\[
1 + \sum_{j=1}^{d-1} \frac{r_j^2}{k_j^2} 
= \frac{\sum_{i=1}^d c_i^{2/p}\,w_i^{2 - 2/p}}
{c_d^{2/p}\,w_d^{2 - 2/p}}\,.
\]
With this result,
\[
\sqrt{\det(\mathbf{J}_\eta^\top \mathbf{J}_\eta)} 
= \Bigg(\prod_{j=1}^{d-1} k_j\Bigg)\,
\sqrt{\frac{\sum_{i=1}^d c_i^{2/p}\,
w_i^{2 - 2/p}}{c_d^{2/p}\,w_d^{2 - 2/p}}}\,.
\]
Furthermore, since
\[
\prod_{j=1}^{d-1} k_j 
= \left(\frac{1}{p}\right)^{d-1} 
T^{(d-1)/p}
\Bigg(\prod_{j=1}^{d-1} 
c_j^{-1/p}\Bigg)\,
\prod_{j=1}^{d-1} w_j^{1/p - 1}\,,
\]
we can write
\begin{align*}
\sqrt{\det(\mathbf{J}_\eta^\top 
\mathbf{J}_\eta)} 
&= \frac{1}{p^{d-1}}\,T^{(d-1)/p}
\Bigg(\prod_{i=1}^d c_i^{-1/p}\Bigg)
\Bigg(\prod_{i=1}^d w_i^{1/p - 1}\Bigg)
\left(\sum_{i=1}^d c_i^{2/p}\,
w_i^{2 - 2/p}\right)^{1/2} \\
&= C_2\,
\Bigg(\prod_{i=1}^d w_i^{1/p - 1}\Bigg)
\left(\sum_{i=1}^d c_i^{2/p}\,
w_i^{2 - 2/p}\right)^{1/2}\,.
\end{align*}
So,
\[
\pi_{\mathbf{Q} \mid \mathcal{U}=u}
(\mathbf{y} \mid \mathbf{y} \geq \mathbf{0}) 
\propto \frac{\pi_{\mathbf{W}}(\mathbf{w})}
{\Bigg(\prod_{i=1}^d w_i^{1/p - 1}\Bigg)
\left(\sum_{i=1}^d c_i^{2/p}\,
w_i^{2 - 2/p}\right)^{1/2}}\,.
\]
If we want this to equal the conditional density on 
$\mathcal{L}_u^{(\mathbf{y},1)}$,
\[
\pi_{\mathbf{Q} \mid \mathcal{U}=u}
(\mathbf{y} \mid \mathbf{y} \geq \mathbf{0}) 
\propto \frac{1}{\left(\sum_{i=1}^d c_i^2\,
|y_i|^{2p-2}\right)^{1/2}}\,,
\]
which under our parameterisation is
\[
\pi_{\mathbf{Q} \mid \mathcal{U}=u}
(\mathbf{y} \mid \mathbf{y} \geq \mathbf{0}) 
\propto \frac{1}{\left(\sum_{i=1}^d c_i^{2/p}\,
w_i^{2 - 2/p}\,T^{2 - 2/p}\right)^{1/2}} 
\propto \frac{1}{\left(\sum_{i=1}^d c_i^{2/p}\,
w_i^{2 - 2/p}\right)^{1/2}}\,,
\]
then we clearly require that
\[
\pi_{\mathbf{W}}(\mathbf{w}) \propto 
\prod_{i=1}^d w_i^{1/p - 1}
\]
which is the Dirichlet density with parameters 
$\left(\frac{1}{p}, \ldots, \frac{1}{p}\right)$ on the 
simplex
\[
\Delta^{d-1} = \left\{w_i \geq 0,\; 
\sum_i w_i = 1\right\}\,.
\]
So, the idea is that if we \vspace{-0.1cm}
\begin{enumerate}
    \item draw 
          $\mathbf{w} \sim \mathrm{Dir}\!\left(
          \frac{1}{p}, \ldots, \frac{1}{p}\right)$, and \vspace{-0.4cm}
    \item compute $\mathbf{y}$ using 
          $y_i = \eta_i(\mathbf{w}) 
          = \left(\frac{T w_i}{c_i}\right)^{1/p}$ for 
          all $i = 1, \ldots, d$, \vspace{-0.3cm}
\end{enumerate}
then $\mathbf{y}$ is sampled according to the correct 
conditional distribution on 
$\mathcal{L}_u^{(\mathbf{y},1)}$.

Now, we want to extend to the entirety of 
$\mathcal{L}_u^{(\mathbf{y})}$. For this, we need to 
introduce our signs $\varepsilon_i$. 
$\mathcal{L}_u^{(\mathbf{y})}$ is the union of all 
sign-flipped copies of 
$\mathcal{L}_u^{(\mathbf{y},1)}$, i.e.,
\[
\mathcal{L}_u^{(\mathbf{y})} = 
\bigcup_{\boldsymbol{\varepsilon} \in \{\pm 1\}^d}
R_{\boldsymbol{\varepsilon}}\!\left(
\mathcal{L}_u^{(\mathbf{y},1)}\right), \qquad
R_{\boldsymbol{\varepsilon}}(\mathbf{v}) 
= \boldsymbol{\varepsilon} \cdot \mathbf{v}\,.
\]
It is possible to verify that
\[
S(R_{\boldsymbol{\varepsilon}}\,\mathbf{y}) 
= S(\mathbf{y}) \;\implies\;
U(R_{\boldsymbol{\varepsilon}}\,\mathbf{y}) 
= U(\mathbf{y}) \;\implies\;
\|\nabla_{\mathbf{y}} 
U(R_{\boldsymbol{\varepsilon}}\,\mathbf{y})\|_2 
= \|\nabla_{\mathbf{y}} U(\mathbf{y})\|_2\,.
\]
So the conditional distribution 
$\Pi_{\mathbf{Q} \mid \mathcal{U}=u}$ on 
$\mathcal{L}_u^{(\mathbf{y})}$ is sign-invariant -- it 
assigns the same density to every orthant. Hence, if we 
draw a uniform sign vector (that is, independent 
Rademacher signs $\varepsilon_i \in \{\pm 1\}$ with 
probability $0.5$), this spreads mass evenly over the 
$2^d$ orthants, matching the sign-invariant target.

In summary, if we \vspace{-0.25cm}
\begin{enumerate}
    \item draw 
          $\mathbf{w} \sim \mathrm{Dir}\!\left(
          \frac{1}{p}, \ldots, \frac{1}{p}\right)$, \vspace{-0.2cm}
    \item compute, for $i = 1, \ldots, d$, \vspace{-0.2cm}
          \[
          y_i = \varepsilon_i
          \left(\frac{T w_i}{c_i}\right)^{1/p}\,,
          \]
          where 
          $\mathbb{P}(\varepsilon_i = +1) 
          = \mathbb{P}(\varepsilon_i = -1) = \frac{1}{2}$,
    \item assemble these $y_i$ into a vector $\mathbf{y}$, \vspace{-0.1cm}
\end{enumerate}
then we obtain a sample from 
$\Pi_{\mathbf{Q} \mid \mathcal{U}=u}$ on the energy 
surface $\mathcal{L}_u^{(\mathbf{y})} = \{\mathbf{y} : 
U(\mathbf{y}) = u\}$. 

Mapping back via 
$\mathbf{q} = \boldsymbol{\mu} 
+ \mathbf{A}^{-1}\mathbf{y}$ sends 
$\mathcal{L}_u^{(\mathbf{y})}$ to 
$\mathcal{L}_u^{(\mathbf{q})}$ and preserves the 
conditional distribution, so the resulting $\mathbf{q}$ 
is distributed according to 
$\Pi_{\mathbf{Q} \mid \mathcal{U}=u}$ on 
$\mathcal{L}_u^{(\mathbf{q})}$.

This completes the proof.
\end{proof}
\newpage
\subsection{An overview of MBAR \cite{shirts2008}}
\label{mbar0}
Consider a family of distributions $\{P_k\}_{k=1}^K$, each 
with density 
\[
p_k(\mathbf{x}) = \frac{q_k(\mathbf{x})}{c_k}\,,
\]
where 
$$c_k = \int q_k(\mathbf x)\, \mathrm d\mathbf x$$
is the normalising constant. 

Suppose we have samples from each distribution:
$$\mathbf x_{k1}, \ldots, \mathbf x_{kN_{k}} \sim P_k$$
and we pool all of these together into one long list $\{\mathbf x_n\}_{n=1}^N$ where $N = \sum_k N_k$.

The pooled ensemble corresponds to the finite-sample mixture distribution
\(\mathcal M_N\), with density
\begin{equation}m_N(\mathbf x) = \frac{1}{N} \sum_{k=1}^K N_k p_k(\mathbf x) = \frac{1}{N} \sum_{k=1}^K N_k \frac{q_k(\mathbf x)}{c_k}\,.\label{mix} \end{equation}

Often, we want to estimate expectations with respect to a particular distribution. For an observable $A(\mathbf x)$, the expectation with respect to $P_i$ is:
$$\mathbb E_{P_{i}}[A(\mathbf X)] = \int A(\mathbf x) p_i(\mathbf x) \,\mathrm d\mathbf x = \int A(\mathbf x) \frac{q_i(\mathbf x)}{c_i}\mathrm d\mathbf x\,.$$

Naively, we can estimate this using samples only from $P_i$. However, we can instead rewrite the expectation using importance sampling with $m_N(\mathbf x)$ as the proposal:
$$\mathbb E_{P_{i}}[A(\mathbf X)] = \frac{1}{c_i} \int A(\mathbf x) \frac{q_i(\mathbf x)}{m_N(\mathbf x)} m_N(\mathbf x) \,\mathrm d \mathbf x = \frac{1}{c_i} \mathbb E_{\mathcal{M}_{N}}\left[A(\mathbf X) \frac{q_i(\mathbf X)}{m_N(\mathbf X)}\right]\,,$$
provided $m_N(\mathbf x) > 0$ wherever $p_i(\mathbf x) > 0$ (i.e., the support of $p_i(\mathbf x)$ is contained within the support of $m_N(\mathbf x)$).

Why do this? Because it is more statistically efficient. Samples from other distributions may cover regions important under \(P_i\) better than the samples drawn directly from \(P_i\), especially when the latter suffer from finite-sample noise or poor exploration. By pooling all samples and reweighting them appropriately, we can therefore borrow information from any sample lying in a region relevant to \(P_i\), leading to a more stable, lower-variance estimate.\footnote{In the large-sample limit, MBAR is unbiased and also has the lowest variance amongst all known reweighting estimators.}

The Monte Carlo approximation to this integral is:
\begin{equation}\mathbb E_{P_{i}}[A(\mathbf X)] = \frac{1}{c_i}\mathbb E_{\mathcal{M}_{N}}\left[A(\mathbf X) \frac{q_i(\mathbf X)}{m_N(\mathbf X)}\right] \approx \frac{1}{N} \sum_{n=1}^N  \frac{ A(\mathbf x_n) q_i(\mathbf x_n)}{c_i \,m_N(\mathbf x_n) }\,.\label{mc} \end{equation}
Since, from \Eqref{mix},
$$m_N(\mathbf x_n) = \frac{1}{N} \sum_{k=1}^K N_k \frac{q_k(\mathbf x_n)}{c_k}\,,$$
we can substitute this into \Eqref{mc} to give:
\begin{equation}\mathbb E_{P_{i}}[A(\mathbf X)] \approx \sum_{n=1}^N \frac{c_i^{-1} q_i(\mathbf x_n)}{\sum_{k=1}^K N_k c_k^{-1} q_k(\mathbf x_n)} A(\mathbf x_n)\,.\label{main}\end{equation}
If we define the weights
\begin{equation}W_{i,n} = \frac{c_i^{-1} q_i(\mathbf x_n)}{\sum_{k=1}^K N_k c_k^{-1} q_k(\mathbf x_n)} \,,\label{weights}\end{equation}
then
$$\mathbb E_{P_{i}}[A(\mathbf X)] \approx \sum_{n=1}^N W_{i,n} A(\mathbf x_n)\,. $$

Note that the $c_i$ are unknown. So, we need equations for them. 

Take $A(\mathbf x) = 1$. From \Eqref{main},
$$\mathbb E_{P_{i}}[1] = 1 \approx  \sum_{n=1}^N \frac{c_i^{-1} q_i(\mathbf x_n)}{\sum_{k=1}^K N_k c_k^{-1} q_k(\mathbf x_n)}  \,.$$
Multiplying both sides by $c_i$:
$$c_i \approx  \sum_{n=1}^N \frac{q_i(\mathbf x_n)}{\sum_{k=1}^K N_k c_k^{-1} q_k(\mathbf x_n)}  \,.$$
This motivates the estimators $\hat{c}_i$ of the normalising constants:
$$\hat{c}_i = \sum_{n=1}^N \frac{q_i(\mathbf x_n)}{\sum_{k=1}^K N_k \hat{c}_k^{-1} q_k(\mathbf x_n)}  \,.$$
These are the MBAR \textit{self-consistency equations}. 

Note that they only determine the \(\hat c_i\) up to a common multiplicative constant. Indeed, if \((\hat c_1,\dots,\hat c_K)\) is a solution, then for any \(\alpha>0\), the rescaled vector \((\alpha \hat c_1,\dots,\alpha \hat c_K)\) is also a solution, since
\begin{align*}
\sum_{n=1}^N
\frac{q_i(\mathbf x_n)}
{\sum_{k=1}^K N_k (\alpha \hat c_k)^{-1} q_k(\mathbf x_n)}
&=
\sum_{n=1}^N
\frac{q_i(\mathbf x_n)}
{\alpha^{-1}\sum_{k=1}^K N_k \hat c_k^{-1} q_k(\mathbf x_n)}\\
&=
\alpha
\sum_{n=1}^N
\frac{q_i(\mathbf x_n)}
{\sum_{k=1}^K N_k \hat c_k^{-1} q_k(\mathbf x_n)}\\
&=
\alpha \hat c_i.
\end{align*}
Hence \((\alpha \hat c_1,\dots,\alpha \hat c_K)\) satisfies the same equations, so only ratios such as \(\hat c_i/\hat c_j\) (relative normalising constants) are identifiable -- the absolute scale is not. In practice, we fix a gauge, e.g., $\hat{c}_1 = 1$. 

It is common to work in terms of \textit{free energies}, which are defined as:
$$f_i = -\ln c_i\,.$$
Then, the self-consistency equations become:
\begin{equation}e^{-\hat f_i} = \sum_{n=1}^N \frac{q_i(\mathbf x_n)}{\sum_{k=1}^K N_k e^{\hat f_k} q_k(\mathbf x_n)} \implies \hat f_i = -\ln \left(  \sum_{n=1}^N \frac{q_i(\mathbf x_n)}{\sum_{k=1}^K N_k e^{\hat f_k} q_k(\mathbf x_n)}\right)\,. \label{free}\end{equation}

Rather than applying fixed-point iteration directly (which can be quite slow to converge), we solve these equations by minimising an equivalent objective whose first-order condition recovers the MBAR self-consistency equations.

Consider the following convex objective in the free energies:
\[
\Phi(\mathbf f)
=
\sum_{n=1}^N
\log\!\left(
\sum_{k=1}^K N_k e^{f_k} q_k(\mathbf x_n)
\right)
-
\sum_{k=1}^K N_k f_k.
\]
Differentiate with respect to \(f_i\):
\[
\frac{\partial \Phi}{\partial f_i}
=
\sum_{n=1}^N
\frac{N_i e^{f_i} q_i(\mathbf x_n)}
{\sum_{k=1}^K N_k e^{f_k} q_k(\mathbf x_n)}
-
N_i.
\]
Setting this derivative to zero at the minimiser $\hat{\mathbf f}$ gives
\[
\sum_{n=1}^N
\frac{e^{\hat f_i} q_i(\mathbf x_n)}
{\sum_{k=1}^K N_k e^{\hat f_k} q_k(\mathbf x_n)}
=
1.
\]

Multiplying both sides by \(e^{-\hat f_i}\) recovers \Eqref{free}:
\[
e^{-\hat f_i}
=
\sum_{n=1}^N
\frac{q_i(\mathbf x_n)}
{\sum_{k=1}^K N_k e^{\hat f_k} q_k(\mathbf x_n)}.
\]

Note that the objective \(\Phi(\mathbf f)\) is invariant under adding a constant to all components of \(\mathbf f\). Specifically, if
\[
\mathbf f = (f_1, \dots, f_K),
\]
and we define
\[
\mathbf f' = (f_1 + \beta, \dots, f_K + \beta),
\]
then
\[
\Phi(\mathbf f') = \Phi(\mathbf f)
\quad \text{for all } \beta \in \mathbb{R}.
\]

Thus, the minimiser is not unique: \(\hat{\mathbf f}\) is determined only up to an additive constant. Equivalently, only free-energy differences such as \(\hat f_i - \hat f_j\) are identifiable.

To obtain a unique solution, we fix a gauge, for example by setting \(\hat f_1 = 0\), and optimise over the remaining \(K-1\) variables.

Once we have obtained the free energy estimates (after fixing a gauge), we can compute the corresponding MBAR weights from \Eqref{weights}:
\[
\hat W_{i,n}
=
\frac{\hat c_i^{-1} q_i(\mathbf x_n)}
{\sum_{k=1}^K N_k \hat c_k^{-1} q_k(\mathbf x_n)}
=
\frac{e^{\hat f_i} q_i(\mathbf x_n)}
{\sum_{k=1}^K N_k e^{\hat f_k} q_k(\mathbf x_n)}.
\]
\subsection{Umbrella sampling and MBAR for approximation of the PE marginal}
\label{mbar1}
Let $\mathbf{Q} \sim \Pi$, and define the potential energy 
random variable $\mathcal{U} \coloneqq U(\mathbf{Q})$. The 
primary object of interest is the distribution of $\mathcal{U}$, 
i.e.\ the pushforward probability measure
\[
\Pi_{\mathcal{U}}(A) 
= \mathbb{P}(\mathcal{U} \in A) 
= \mathbb{E}_{\Pi}\!\left[
  \mathbf{1}\{\mathcal{U} \in A\}\right] 
= \mathbb{E}_{\Pi}\!\left[
  \delta_{\mathcal{U}}(A)\right]
\]
for measurable sets 
$A \subseteq \mathbb{R}$.\footnote{$\delta_x$ denotes 
the Dirac measure at $x$. This is the probability measure 
concentrated entirely at the single point $x$: for any 
measurable $A \subseteq \mathbb{R}$,
\[
\delta_x(A) = \begin{cases}
1, & x \in A, \\
0, & x \notin A.
\end{cases}
\]
Hence $\delta_{\mathcal{U}}(A) 
= \mathbf{1}\{\mathcal{U} \in A\}$.}

Equivalently,
\begin{equation}
\Pi_{\mathcal{U}}(\mathrm{d}u) 
= \mathbb{E}_{\Pi}\!\left[
  \delta_{\mathcal{U}}(\mathrm{d}u)\right].
\label{dirac}
\end{equation}
If $\Pi_{\mathcal{U}}$ is absolutely continuous with 
respect to Lebesgue measure, then it admits a density 
$\pi_{\mathcal{U}}$ such that
\[
\Pi_{\mathcal{U}}(\mathrm{d}u) 
= \pi_{\mathcal{U}}(u)\,\mathrm{d}u\,.
\]

Thus, our goal is to estimate the law 
$\Pi_{\mathcal{U}}$ via its expectation representation, 
and also the density $\pi_{\mathcal{U}}$ (when it 
exists). This requires samples from $\Pi$ that provide 
good coverage across the full range of potential 
energies. However, ordinary sampling usually fails to 
provide this, especially for difficult targets: certain 
energy regions (e.g.\ the tails) are rarely visited.

This is where \textit{umbrella sampling} 
\citep{torrie1977} becomes useful. The idea is to 
introduce a family of biased distributions, each 
constructed to concentrate sampling effort within a 
different region or \emph{window} of the potential energy 
range. By collecting samples from each of these windows 
and pooling them, we obtain an ensemble that achieves 
good coverage in energy. Expectations with respect to 
$\Pi$ can then be estimated from this combined dataset 
using MBAR.

A standard choice of bias function is a harmonic form. 
Specifically, for $k = 1, \ldots, K$, define
\[
b_k(u) = \frac{\alpha}{2}\,(u - c_k)^2\,,
\]
where $c_k$ is the centre of the $k$-th window and 
$\alpha > 0$ is a stiffness parameter controlling the 
width of the window. This bias attains its minimum at 
$u = c_k$.

We then define the $k$-th biased distribution $\Pi_k$ 
with density
\[
\pi_k(\mathbf{q}) 
= \frac{\exp(-U_k(\mathbf{q}))}{Z_k}\,, \qquad
U_k(\mathbf{q}) = U(\mathbf{q}) 
+ b_k(U(\mathbf{q}))\,.
\]
The unbiased target can be incorporated as the \(k=0\) distribution, with \(\Pi_0=\Pi\) and
\[
\pi_0(\mathbf{q}) = \pi(\mathbf{q}) 
= \frac{\exp(-U(\mathbf{q}))}{Z}\,.
\]
If we run gradient-based MCMC targeting $\Pi_k$, 
\[
\nabla U_k(\mathbf{q}) 
= \nabla\big(U(\mathbf{q}) 
+ b_k(U(\mathbf{q}))\big) 
= \bigl(1 + b_k'(U(\mathbf{q}))\bigr)\,
\nabla U(\mathbf{q})\,,
\]
so we need only evaluations of $U(\mathbf{q})$ and 
$\nabla U(\mathbf{q})$, with the bias entering as a 
simple scalar reweighting of the gradient.

Suppose now that, for each $k$, we 
draw $N_k$ samples from $\Pi_k$ and pool them into a 
single collection 
$\smash{\{\mathbf{q}_n\}_{n=1}^N}$, where 
$N = \smash{\sum_{k=1}^K} N_k$. We do not require samples from 
the unbiased target ($k = 0$), and so we set $N_0 = 0$.

For each $i \in \{0, 1, \ldots, K\}$, the MBAR 
self-consistency equations estimate the normalising 
constant of $\Pi_i$ as
\[
\widehat{Z}_i 
= \sum_{n=1}^N 
\frac{\exp(-U_i(\mathbf{q}_n))}
{\sum_{k=0}^K N_k\,\widehat{Z}_k^{-1}\,
\exp(-U_k(\mathbf{q}_n))}\,.
\]

Once these estimates have been obtained, the MBAR 
weights are given by
\[
\widehat{W}_{i,n} 
= \frac{\widehat{Z}_i^{-1}\,
\exp(-U_i(\mathbf{q}_n))}
{\sum_{k=0}^K N_k\,\widehat{Z}_k^{-1}\,
\exp(-U_k(\mathbf{q}_n))}\,,
\]
and it follows that for any measurable 
$A \subseteq \mathbb{R}$,
\begin{align*}
\Pi_{\mathcal{U}}(A) 
= \mathbb{E}_{\Pi}\!\left[
  \mathbf{1}\{\mathcal{U} \in A\}\right]
&\approx \sum_{n=1}^N \widehat{W}_{0,n}\,
\mathbf{1}\{U(\mathbf{q}_n) \in A\} \\
&= \sum_{n=1}^N \widehat{W}_{0,n}\,
\delta_{U(\mathbf{q}_n)}(A)\,.
\end{align*}
Equivalently,
\begin{equation}
\Pi_{\mathcal{U}}(\mathrm{d}u) \approx 
\widehat{\Pi}_{\mathcal{U},N}(\mathrm{d}u) 
:= \sum_{n=1}^N \widehat{W}_{0,n}\,
\delta_{U(\mathbf{q}_n)}(\mathrm{d}u)\,.
\label{discrete}
\end{equation}

\textbf{Note:} In umbrella sampling, it is important to 
choose the windows so that they jointly cover the range 
of potential energies, with sufficient overlap between 
adjacent windows. The reasoning is as follows:
\begin{enumerate}
    \item Joint coverage ensures that the mixture 
          $m_N(\mathbf{q})$ (induced by the pooled samples) has support wherever 
          $\pi(\mathbf{q})$ is non-zero.
    \item Overlap between neighbouring windows ensures 
          that $m_N(\mathbf{q})$ is non-negligible in 
          regions where $\pi(\mathbf{q})$ is significant. 
          As a result, for any sample $\mathbf{q}_n$, 
          the quantity
          \[
          \sum_{k=0}^K N_k\,\widehat{Z}_k^{-1}\,
          \exp(-U_k(\mathbf{q}_n))
          \]
          receives contributions from multiple windows 
          rather than being dominated by a single one. 
          This stabilises the MBAR weights, whose 
          denominator is given by this term.
\end{enumerate}

Our approximation in \Eqref{discrete} is a discrete 
(atomic) probability measure that places mass 
$\widehat{W}_{0,n}$ at the points $U(\mathbf{q}_n)$ 
for $n = 1, \ldots, N$. Sampling from it is therefore 
straightforward: draw an index 
$n \in \{1, \ldots, N\}$ with probability 
$\smash{\widehat{W}_{0,n}}$, and then return 
$U(\mathbf{q}_n)$.

However, since $\widehat{\Pi}_{\mathcal{U},N}$ is a discrete measure, it is 
not absolutely continuous with respect to Lebesgue 
measure, and does not admit a density. The true 
law $\Pi_{\mathcal{U}}$ may, however, be absolutely 
continuous, in which case a density 
$\pi_{\mathcal{U}}$ exists. An estimate of this density 
can be obtained by smoothing the discrete measure.
\begin{itemize}
    \item \textbf{Kernel smoothing.} Start from 
          \Eqref{discrete}:
\[
\widehat{\Pi}_{\mathcal{U},N} 
= \sum_{n=1}^N \widehat{W}_{0,n}\,
\delta_{U(\mathbf{q}_n)}\,.
\]

Let $K : \mathbb{R} \to [0,\infty)$ be a kernel 
satisfying
\[
\int_{\mathbb{R}} K(t)\,\mathrm{d}t = 1\,,
\]
and define the bandwidth-scaled kernel
\[
K_h(u) := \frac{1}{h}\,K\!\left(\frac{u}{h}\right), 
\qquad h > 0\,.
\]

Then $K_h$ is again a probability density:
\[
K_h \geq 0, \qquad
\int_{\mathbb{R}} K_h(u)\,\mathrm{d}u = 1\,.
\]

We create a kernel-smoothed measure by convolving 
$\widehat{\Pi}_{\mathcal{U},N}$ with $K_h$. For measurable 
$A \subseteq \mathbb{R}$, set
\[
\widehat{\Pi}_{\mathcal{U},N}^{\,(h)}(A) 
:= \int_A \int_{\mathbb{R}} K_h(u - v)\,
\widehat{\Pi}_{\mathcal{U},N}(\mathrm{d}v)\,\mathrm{d}u\,.
\]

Because $\widehat{\Pi}_{\mathcal{U},N}$ is atomic, this 
becomes
\[
\widehat{\Pi}_{\mathcal{U},N}^{\,(h)}(A) 
= \int_A \sum_{n=1}^N \widehat{W}_{0,n}\,
K_h(u - U(\mathbf{q}_n))\,\mathrm{d}u\,.
\]
Hence
\[
\widehat{\Pi}_{\mathcal{U},N}^{\,(h)}(A) 
= \int_A 
\hat{\pi}_{\mathcal{U},N}^{\,(h)}(u)\,\mathrm{d}u\,,
\]
where
\[
\hat{\pi}_{\mathcal{U},N}^{\,(h)}(u) 
:= \sum_{n=1}^N \widehat{W}_{0,n}\,
K_h(u - U(\mathbf{q}_n))\,.
\]

Thus, $\widehat{\Pi}_{\mathcal{U},N}^{\,(h)}$ is absolutely 
continuous with respect to Lebesgue measure, with 
density (Radon--Nikodym derivative) 
$\hat{\pi}_{\mathcal{U},N}^{\,(h)}$, which is a kernel 
density estimate of $\pi_{\mathcal{U}}$.

    \item \textbf{Histogram smoothing.} Again, start 
          from \Eqref{discrete}:
\[
\widehat{\Pi}_{\mathcal{U},N} 
= \sum_{n=1}^N \widehat{W}_{0,n}\,
\delta_{U(\mathbf{q}_n)}\,.
\]
Let $\{B_j\}_{j=1}^J$ be a partition of the full 
potential energy range into bins, where each bin has 
finite non-zero width
\[
\Delta u_j := \lambda(B_j) > 0\,,
\]
with $\lambda(\cdot)$ denoting the Lebesgue measure.

We first compute the mass assigned by 
$\widehat{\Pi}_{\mathcal{U},N}$ to each bin:
\[
\widehat{\Pi}_{\mathcal{U},N}(B_j) 
= \sum_{n=1}^N \widehat{W}_{0,n}\,
\mathbf{1}\{U(\mathbf{q}_n) \in B_j\}\,.
\]
We then construct a smoothed measure by redistributing 
this mass uniformly over each bin. For measurable 
$A \subseteq \mathbb{R}$, set
\[
\widehat{\Pi}_{\mathcal{U},N}^{\,\mathrm{hist}}(A) 
:= \sum_{j=1}^J 
\widehat{\Pi}_{\mathcal{U},N}(B_j)\,
\frac{\lambda(A \cap B_j)}{\Delta u_j}\,.
\]
Equivalently,\footnote{Note that
\[
\int_A \mathbf{1}\{u \in B_j\}\,\mathrm{d}u 
= \lambda(A \cap B_j)\,.
\]
This is the basic fact that integrating an indicator 
function over a set yields the measure of the region on 
which the indicator is equal to $1$.}
\[
\widehat{\Pi}_{\mathcal{U},N}^{\,\mathrm{hist}}(A) 
= \sum_{j=1}^J \int_A 
\frac{\widehat{\Pi}_{\mathcal{U},N}(B_j)}{\Delta u_j}\,
\mathbf{1}\{u \in B_j\}\,\mathrm{d}u\,.
\]

Hence
\[
\widehat{\Pi}_{\mathcal{U},N}^{\,\mathrm{hist}}(A) 
= \int_A 
\hat{\pi}_{\mathcal{U},N}^{\,\mathrm{hist}}(u)\,
\mathrm{d}u\,,
\]
where
\[
\hat{\pi}_{\mathcal{U},N}^{\,\mathrm{hist}}(u) 
:= \sum_{j=1}^J 
\frac{\widehat{\Pi}_{\mathcal{U},N}(B_j)}{\Delta u_j}\,
\mathbf{1}\{u \in B_j\}\,.
\]
So, $\widehat{\Pi}_{\mathcal{U},N}^{\,\mathrm{hist}}$ is 
absolutely continuous with respect to Lebesgue measure, 
and the density 
$\hat{\pi}_{\mathcal{U},N}^{\,\mathrm{hist}}$ provides a 
histogram-based approximation to $\pi_{\mathcal{U}}$ 
(when it exists).
\end{itemize}

\subsection{Proof of Theorem \ref{thm:mbar_consistency}}
\label{consistencyproof}
\mbarconsistency*

\begin{proof}
Assume the following:

\begin{enumerate}
\item Sample-size proportions for the sampled windows converge:
\[
\frac{N_k}{N} \to \rho_k,
\qquad
\rho_k > 0,
\qquad
\sum_{k=1}^K \rho_k = 1,
\qquad k=1,\ldots,K.
\]
\item
The samples in each window satisfy a law of large numbers: the standard SLLN if drawn i.i.d., or its Markovian analogue -- the ergodic theorem \cite{tierney1994} -- if generated by MCMC.
\item The umbrella windows cover the entire energy range and have sufficient overlap. 

\item MBAR estimates of normalising constant ratios (equivalently, free energy differences) are consistent \cite{vardi1985,gill1988,kong2003,shirts2008}.

\end{enumerate}
We need to show that for every bounded continuous function $g$
\[
\int g(u)\,\widehat{\Pi}_{\mathcal U,N}(\mathrm du)
=
\sum_{n=1}^N \widehat W_{0,n}\,g(U(\mathbf q_n))
\xrightarrow{\;p\;}
\int g(u)\,\Pi_\mathcal{U}(\mathrm du).
\]
\newpage
By definition of the pushforward,
\begin{equation}
\int g(u)\,\Pi_{\mathcal U}(\mathrm du)
=
\int g(U(\mathbf q))\,\pi(\mathbf q)\,\mathrm d\mathbf q
\label{eq:pushforward_test_function}
\end{equation}

\subsection*{Step 1: Pretend the true normalising constant ratios are known}
Define the finite-sample mixture density over the sampled umbrella windows by
\[
m_N(\mathbf q)
=
\sum_{k=1}^K \frac{N_k}{N}\,\pi_k(\mathbf q),
\qquad
\pi_k(\mathbf{q}) 
= \frac{\exp(-U_k(\mathbf{q}))}{Z_k}.
\]
We treat the target as the \(k=0\) state, with
\[
U_0(\mathbf q)=U(\mathbf q),
\qquad
\pi_0(\mathbf q)
=
\frac{\exp(-U_0(\mathbf q))}{Z_0}.
\]
If the actual normalising constant ratios were known, the true weight for
estimating the expectation in \Eqref{eq:pushforward_test_function} would be
\[
W^\star_{0,n}
=
\frac{Z_0^{-1}\exp(-U_0(\mathbf q_n))}
{\sum_{k=1}^K N_k Z_k^{-1}\exp(-U_k(\mathbf q_n))}
=
\frac{1}{N}\,
\frac{\pi_0(\mathbf q_n)}{m_N(\mathbf q_n)}.
\]

\subsection*{Step 2: Prove convergence with the true weights}
Consider
\[
S_N^\star
:=
\sum_{n=1}^N W^\star_{0,n}\,g(U(\mathbf q_n)).
\]
Decomposing the pooled sum into contributions from each umbrella window, we obtain
\begin{equation}
S_N^\star
=
\sum_{k=1}^K
\frac{N_k}{N}\,
\frac{1}{N_k}
\sum_{r=1}^{N_k}
\frac{\pi_0(\mathbf q_{k,r})}{m_N(\mathbf q_{k,r})}
\,
g(U(\mathbf q_{k,r})).
\label{blah}
\end{equation}
The denominator in \Eqref{blah} is controlled by Assumption 3: \(m_N(\mathbf q)>0\) wherever \(\pi_0(\mathbf q)>0\).

Since $N_k/N \to \rho_k$ (Assumption 1), we have
\[
m_N(\mathbf q)
\to
m_\rho(\mathbf q)
:=
\sum_{k=1}^K \rho_k \pi_k(\mathbf q).
\]
By the law of large numbers within each umbrella window (Assumption 2),\[
\frac{1}{N_k}
\sum_{r=1}^{N_k}
\frac{\pi_0(\mathbf q_{k,r})}{m_N(\mathbf q_{k,r})}
\,
g(U(\mathbf q_{k,r}))
\xrightarrow{\;p\;}
\mathbb E_{\Pi_k}
\!\left[
\frac{\pi_0(\mathbf Q)}{m_\rho(\mathbf Q)}
g(U(\mathbf Q))
\right].
\]
Therefore, substituting into \Eqref{blah}
\[
S_N^\star
\xrightarrow{\;p\;}
\sum_{k=1}^K
\rho_k
\,
\mathbb E_{\Pi_k}
\!\left[
\frac{\pi_0(\mathbf Q)}{m_\rho(\mathbf Q)}
g(U(\mathbf Q))
\right].
\]

Expanding the right-hand side
\begin{align*}
\sum_{k=1}^K
\rho_k
\,
\mathbb E_{\Pi_k}
\!\left[
\frac{\pi_0(\mathbf Q)}{m_\rho(\mathbf Q)}
g(U(\mathbf Q))
\right] &=
\sum_{k=1}^K
\rho_k
\int
\frac{\pi_0(\mathbf q)}{m_\rho(\mathbf q)}
\,
g(U(\mathbf q))
\,
\pi_k(\mathbf q)
\,\mathrm d\mathbf q\\
&= 
\int
\frac{\pi_0(\mathbf q)}{m_\rho(\mathbf q)}
\,
g(U(\mathbf q)) \underbrace{
\left[\,
\sum_{k=1}^K
\rho_k \pi_k(\mathbf q)
\right]}_{m_\rho(\mathbf q)}
\mathrm d\mathbf q \\
&= \int
g(U(\mathbf q))
\,
\pi_0(\mathbf q)
\,\mathrm d \mathbf q \\
&= \int
g(u)\,\Pi_{\mathcal{U}}(\mathrm du).
\end{align*}
Thus, 
\[
\sum_{n=1}^N
W^\star_{0,n}
g(U(\mathbf q_n))
\xrightarrow{\;p\;}
\int
g(u)\,\Pi_{\mathcal{U}}(\mathrm du).
\]
\subsection*{Step 3: Replace true weights by MBAR-estimated weights}
The MBAR-estimated weights are
\[
\widehat W_{0,n}
=
\frac{\widehat Z_0^{-1}\exp(-U_0(\mathbf q_n))}
{\sum_{k=1}^K N_k \widehat Z_k^{-1}\exp(-U_k(\mathbf q_n))} 
=
\frac{\exp(-U_0(\mathbf q_n))}
{\sum_{k=1}^K N_k (\widehat Z_0/\widehat Z_k)\exp(-U_k(\mathbf q_n))}.
\]
By Assumption 4, MBAR consistently estimates the normalising constant
ratios, so
\[
\frac{\widehat Z_0}{\widehat Z_k}
\xrightarrow{\;p\;}
\frac{Z_0}{Z_k},
\qquad k=1,\ldots,K.
\]
Therefore,
\[
\sum_{n=1}^N
\bigl(
\widehat W_{0,n}
-
W^\star_{0,n}
\bigr)
g(U(\mathbf q_n))
\xrightarrow{\;p\;}
0.
\]
Combining this with Step 2 gives
\[
\sum_{n=1}^N
\widehat W_{0,n}
g(U(\mathbf q_n))
\xrightarrow{\;p\;}
\int
g(u)\,\Pi_{\mathcal{U}}(\mathrm du).
\]

Hence, 
\[
\widehat{\Pi}_{\mathcal{U},N}
\Rightarrow
\Pi_\mathcal{U}.
\]
\end{proof}

\newpage

\section{Experimental details and additional results}
\subsection{One-shot sampling for radial targets}
\label{radial_examples}
We consider distributions with densities of the form $\pi(\mathbf{q}) \propto \exp(-\psi(S(\mathbf{q})))$, where
\[
S(\mathbf{q}) := \sum_{i=1}^{d} c_i\,
|(\mathbf{A}(\mathbf{q} - \boldsymbol{\mu}))_i|^p\,,
\]
with $\mathbf{A} \in \mathbb{R}^{d \times d}$ invertible, $c_i > 0$, 
$p \geq 1$, and 
$\int_0^\infty e^{-\psi(r)}\,r^{d/p - 1}\,\mathrm{d}r < \infty$.
\subsubsection{Examples}
\textbf{Gaussian.} A \(d\)-dimensional Gaussian has density
\[
\pi(\mathbf q)
\propto
\exp\left\{
-\frac12 S(\mathbf q)
\right\},
\]
where
\(
S(\mathbf q)
=
(\mathbf q-\boldsymbol\mu)^\top
\boldsymbol\Sigma^{-1}
(\mathbf q-\boldsymbol\mu).
\)
This matches our radial form with
\[
p=2,\qquad c_i=1,\qquad
\mathbf A^\top \mathbf A=\boldsymbol\Sigma^{-1},
\qquad
\psi(\,\boldsymbol \cdot\,)=\frac{\,\boldsymbol \cdot\,}{2}\,,
\]
and Theorem~\ref{thm:radial} gives
\[
R:=S(\mathbf Q)\sim\mathrm{Gamma}\left(\frac d2,2\right),
\qquad
\mathcal U=\psi(R)=\frac R2
\sim
\mathrm{Gamma}\left(\frac d2,1\right).
\]
Here and below, we use the shape-scale parametrisation of the Gamma
distribution.\footnote{That is, \(\mathrm{Gamma}(\alpha,\theta)\) has
density proportional to \(x^{\alpha-1}\exp(-x/\theta)\) on \(x>0\).}

\textbf{Student's t.} A $d$-dimensional Student's \(t\)-distribution with degrees of freedom \(\nu\), location \(\boldsymbol{\mu}\), and scale matrix \(\boldsymbol{\Sigma}\) has density
\[
\pi(\mathbf q)
\propto
\exp\!\left\{
-\frac{\nu + d}{2}
\log\!\left(1 + \frac{S(\mathbf q)}{\nu}\right)
\right\}\,
\]
where
\(
S(\mathbf q)
=
(\mathbf q-\boldsymbol\mu)^\top
\boldsymbol\Sigma^{-1}
(\mathbf q-\boldsymbol\mu).
\)
This matches our radial form with
\[
p = 2,
\qquad
c_i = 1,
\qquad
\mathbf A^\top \mathbf A = \boldsymbol{\Sigma}^{-1},
\qquad
\psi(\,\boldsymbol \cdot\,) = \frac{\nu + d}{2}\log\!\left(1 + \frac{\,\boldsymbol \cdot\,}{\nu}\right)\,,
\]
and Theorem~\ref{thm:radial} gives
\[
R:=S(\mathbf Q),
\qquad
\frac{R}{\nu}
\sim
\mathrm{BetaPrime}\left(\frac d2,\frac \nu2\right),
\qquad
\mathcal U=\psi(R)
=
\frac{\nu+d}{2}
\log\!\left(1+\frac{R}{\nu}\right).
\]

Note that a $d$-dimensional Cauchy distribution is the
Student's \(t\)-distribution with
\(
\nu=1.
\)

\textbf{Pearson type VII.} A \(d\)-dimensional Pearson type VII distribution has density
\[
\pi(\mathbf q)
\propto
\left(1+\frac{S(\mathbf q)}{m}\right)^{-\kappa},
\qquad m>0,\quad \kappa>\frac{d}{2},
\]
where
\(
S(\mathbf q)
=
(\mathbf q-\boldsymbol\mu)^\top
\mathbf V^{-1}
(\mathbf q-\boldsymbol\mu).
\)
This matches our radial form with
\[
p=2,
\qquad
c_i=1,
\qquad
\mathbf A^\top\mathbf A=\mathbf V^{-1},
\qquad
\psi(\,\boldsymbol \cdot\,)=\kappa\log\left(1+\frac{\,\boldsymbol \cdot\,}{m}\right)\,,
\]
and Theorem~\ref{thm:radial} gives
\[
R:=S(\mathbf Q),
\qquad
\frac{R}{m}
\sim
\mathrm{BetaPrime}\left(\frac{d}{2},\kappa-\frac{d}{2}\right),
\qquad
\mathcal U=\psi(R)=\kappa\log\left(1+\frac{R}{m}\right).
\]
The Student-\(t\) distribution with \(\nu\) degrees of freedom is recovered by taking
\[
\kappa=\frac{\nu+d}{2},
\qquad
m=\nu,
\qquad
\mathbf V=\boldsymbol\Sigma.
\]
\textbf{Symmetric Kotz-type.} A $d$-dimensional symmetric Kotz-type distribution has density
\[
\pi(\mathbf q)
\propto
S(\mathbf q)^{N-1}
\exp\!\left\{-\beta S(\mathbf q)^s\right\},
\qquad
\beta>0,\quad s>0,\quad 2N+d>2,
\]
where
\(
S(\mathbf q)
=
(\mathbf q-\boldsymbol\mu)^\top
\mathbf V^{-1}
(\mathbf q-\boldsymbol\mu).
\)
This matches our radial form with
\[
p=2,
\qquad
c_i=1,
\qquad
\mathbf A^\top\mathbf A=\mathbf V^{-1},
\qquad
\psi(\,\boldsymbol \cdot\,)=\beta (\,\boldsymbol \cdot\,)^s-(N-1)\log (\,\boldsymbol \cdot\,)\,,
\]
and Theorem~\ref{thm:radial} gives 
\[
R:=S(\mathbf Q), \qquad \beta R^s
\sim
\mathrm{Gamma}\!\left(\frac{N+d/2-1}{s},1\right).
\]
In contrast to the preceding examples, \(\psi\) is not generally
strictly increasing, so the PE marginal does not have a simple form.
 
\subsubsection{Illustrations}
\begin{figure}[!p]
    \centering
    \includegraphics[width=\linewidth]{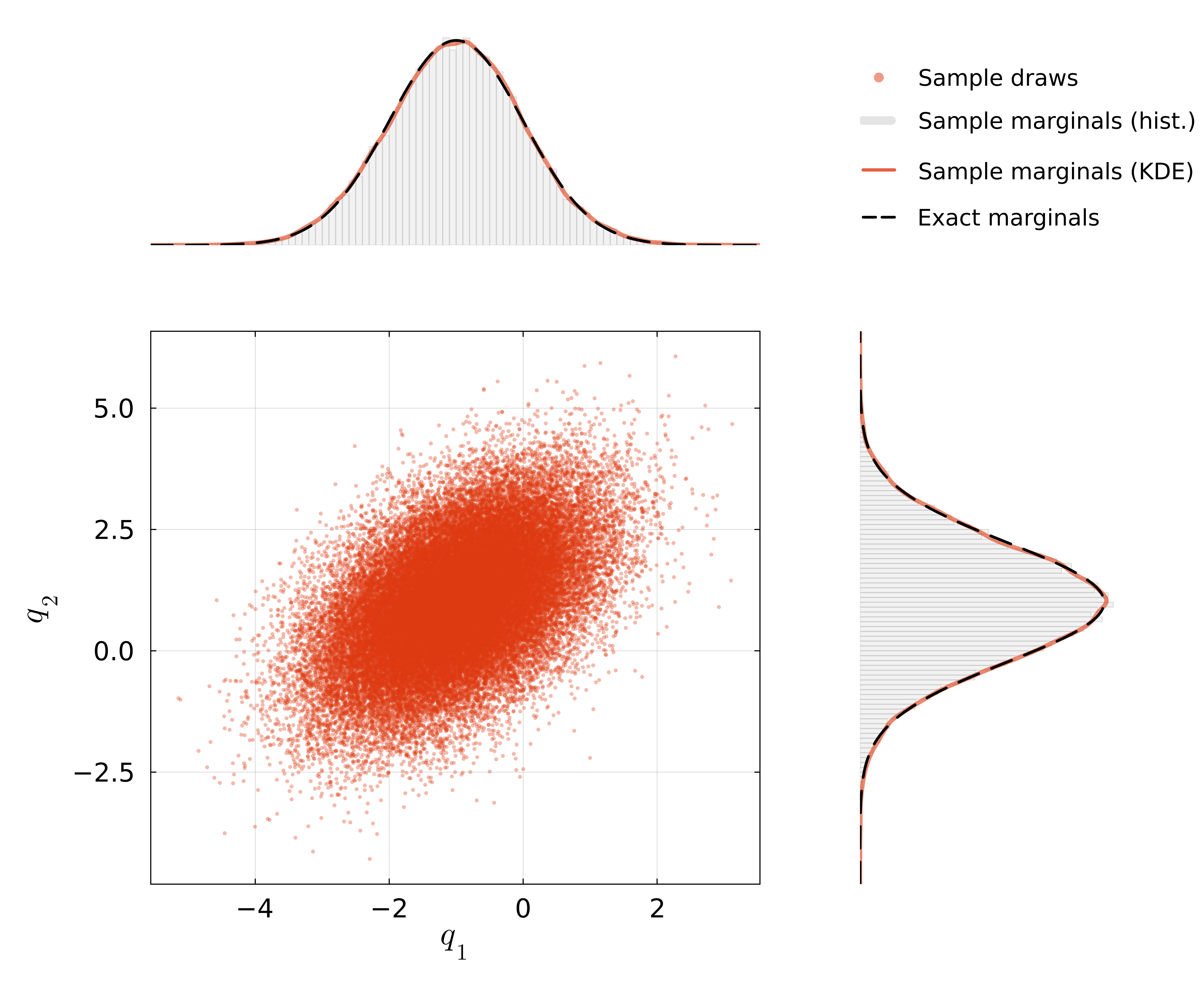}
   \caption{Exact sampling for a two-dimensional Gaussian target with mean
\(\boldsymbol\mu=(-1,1)^\top\) and covariance matrix
\(\boldsymbol\Sigma=\begin{psmallmatrix}1 & 0.6\\ 0.6 & 1.5\end{psmallmatrix}\).
The central panel shows exact samples, while the marginal panels compare sample
histograms and KDEs against the exact univariate marginals.}
    \label{fig:exact_gauss}
\end{figure}

\begin{figure}[!p]
    \centering
    \includegraphics[width=\linewidth]{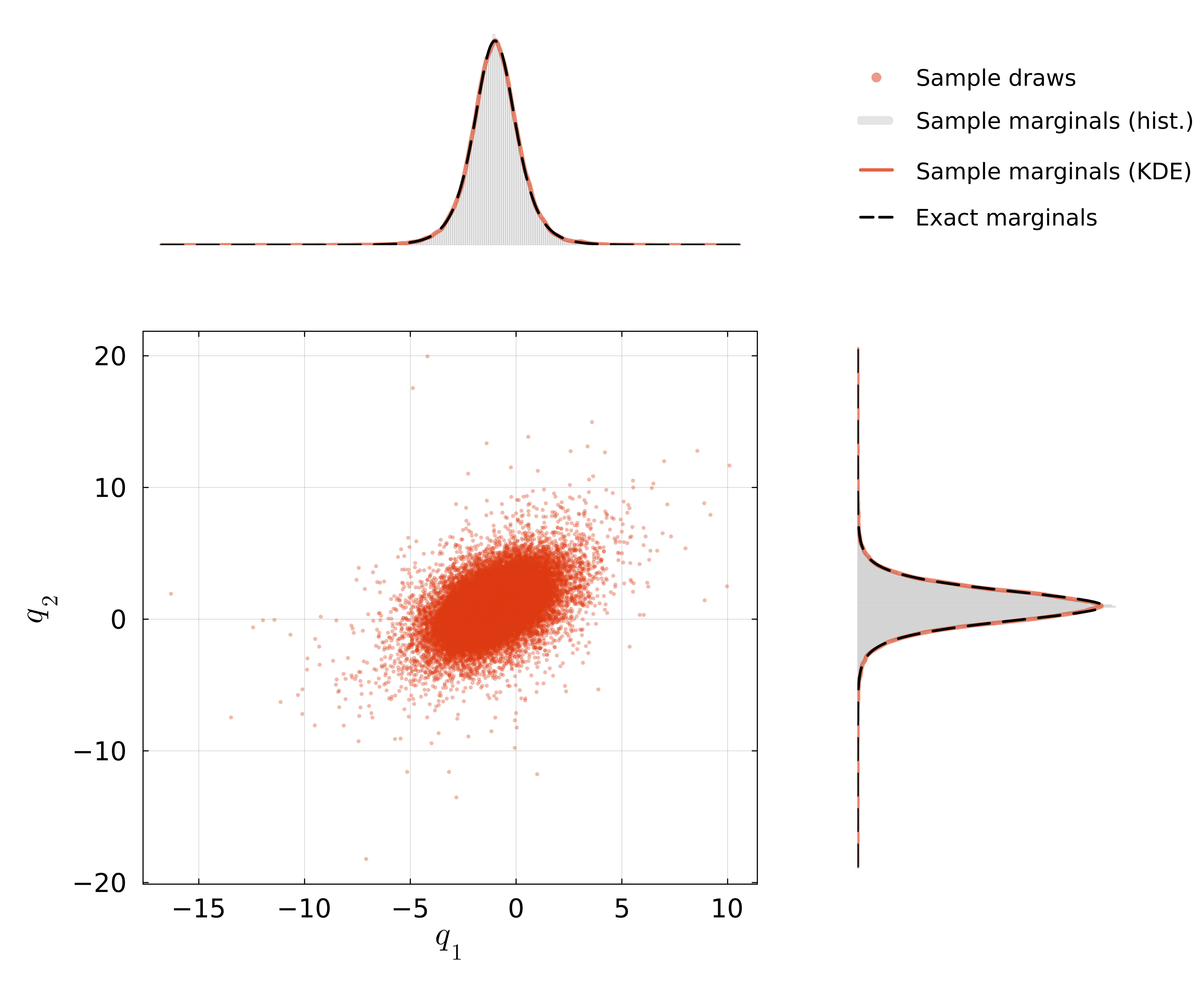}
    \caption{Exact sampling for a two-dimensional Student-\(t\) target with 
\(\nu=5\), location \(\boldsymbol\mu=(-1,1)^\top\), and scale matrix
\(\boldsymbol\Sigma=\begin{psmallmatrix}1 & 0.6\\ 0.6 & 1.5\end{psmallmatrix}\).
The central panel shows exact samples, while the marginal panels compare sample
histograms and KDEs against the exact univariate marginals.}
    \label{fig:exact_t}
\end{figure}

\begin{figure}[!p]
    \centering
    \includegraphics[width=\linewidth]{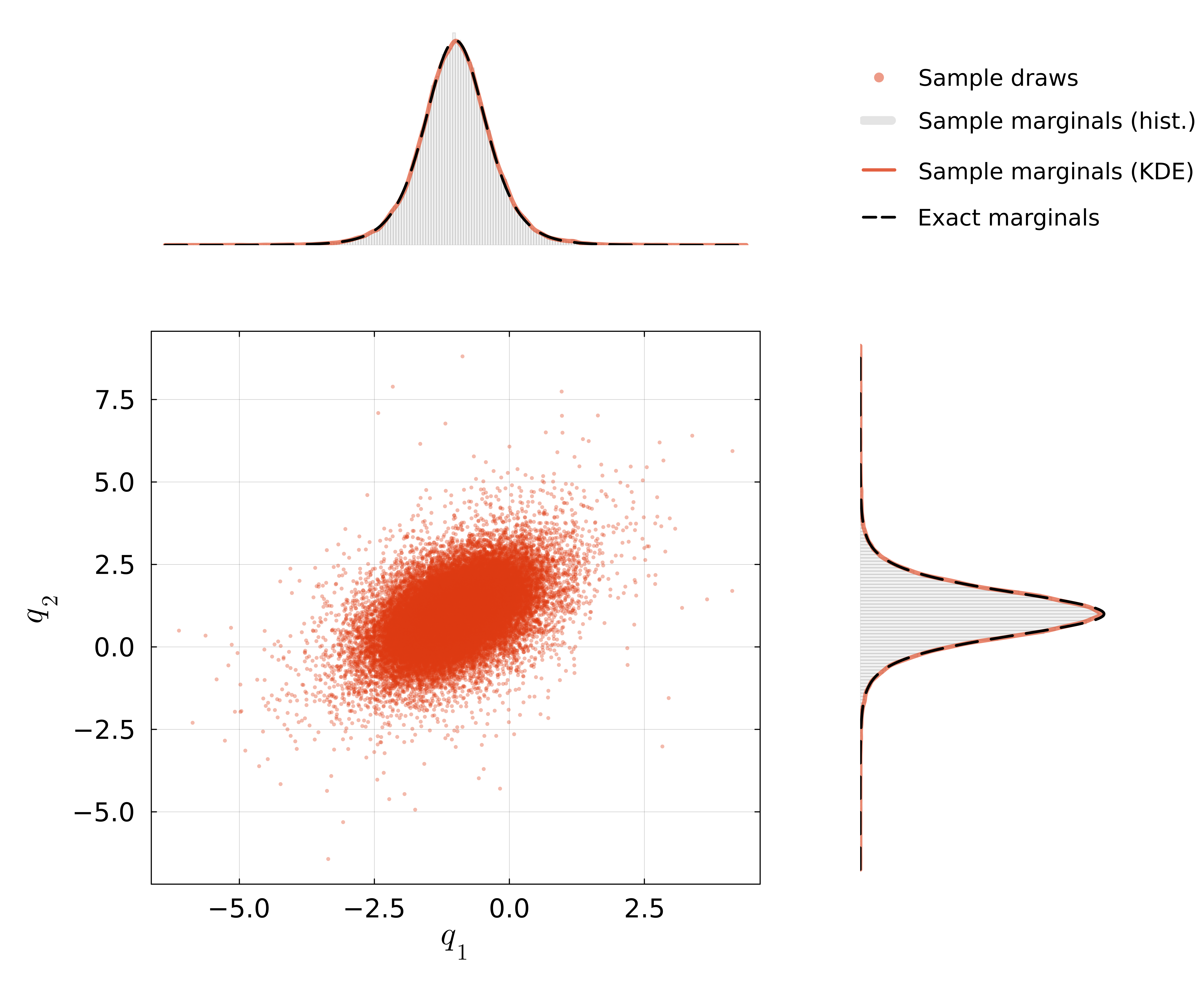}
    \caption{Exact  sampling for a two-dimensional Pearson type VII target with
\(\kappa=4\), \(m=2\), location \(\boldsymbol\mu=(-1,1)^\top\), and
\(\mathbf V=\begin{psmallmatrix}1 & 0.6\\ 0.6 & 1.5\end{psmallmatrix}\).
The central panel shows exact samples, while the marginal panels compare sample
histograms and KDEs against the exact univariate marginals.}
    \label{fig:exact_pearson}
\end{figure}

\begin{figure}[!p]
    \centering
    \includegraphics[width=\linewidth]{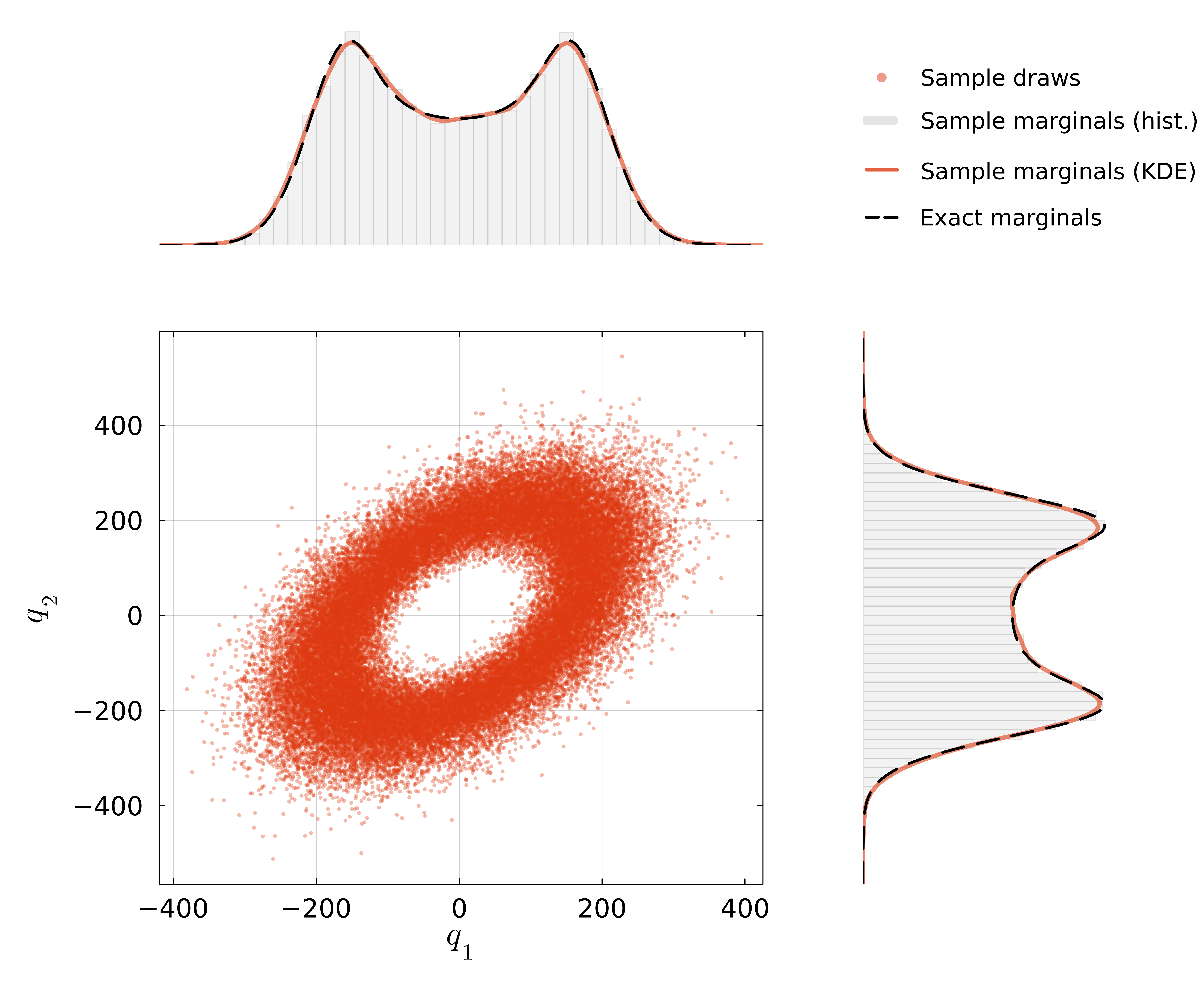}
    \caption{Exact sampling for a two-dimensional symmetric Kotz-type target with
\(\beta=0.1\), \(s=0.5\), \(N=10\), location
\(\boldsymbol\mu=(-1,1)^\top\), and
\(\mathbf V=\begin{psmallmatrix}1 & 0.6\\ 0.6 & 1.5\end{psmallmatrix}\).
The central panel shows exact samples, while the marginal panels compare sample
histograms and KDEs against the exact univariate marginals.}
    \label{fig:exact_kotz}
\end{figure}

Figures~\ref{fig:exact_gauss}--\ref{fig:exact_kotz} visualise samples generated from the above distributions using the exact scheme outlined in Section \ref{subsec:radial}.
\clearpage

\clearpage

\clearpage

\clearpage

\clearpage

\subsection{CHMC \cite{brubaker2012}}
\label{app:chmc}
CHMC extends HMC to sample from a distribution supported on a manifold
\(\mathcal M=\{\mathbf q:c(\mathbf q)=0\}\). In our setting, the constraint
is scalar: \(c(\mathbf q)=U(\mathbf q)-\hat u_i\).

A key feature of CHMC is the distinction between two Hamiltonians. The
acceptance Hamiltonian
\[
H(\mathbf q,\mathbf p)=K(\mathbf p)+\log\|\nabla U(\mathbf q)\|_2+\mathrm{const.}
\]
is based on the true target on the manifold,
\(\Pi_{\mathbf Q\mid\mathcal U=\hat u_i}\), and is used to compute the
Metropolis--Hastings acceptance probability. The guidance Hamiltonian
\(H'(\mathbf q,\mathbf p)\) is used to generate trajectories with a
constrained integrator and may use a simpler surrogate
potential. This separation allows us to reduce the computational cost of
trajectory simulation while still targeting
\(\Pi_{\mathbf Q\mid\mathcal U=\hat u_i}\) exactly, since correctness is
ensured by the acceptance step evaluated under \(H\).

Each CHMC iteration proceeds as follows:
\begin{enumerate}
  \item Sample a momentum \(\mathbf p_0\) tangent to \(\mathcal L_{\hat u_i}\)
  at the current position \(\mathbf q_0\). Tangency is essential, since any
  normal component would immediately drive the trajectory off the manifold.
  \item Integrate \(H'\) for \(L\) steps of size \(\varepsilon\),
  enforcing \(U(\mathbf q)=\hat u_i\) at every step. This produces a
  proposal \((\mathbf q_L,\mathbf p_L)\).
  \item Accept \(\mathbf q_L\) with probability
  \(\min\bigl(1,\exp\{H(\mathbf q_0,\mathbf p_0)-H(\mathbf q_L,\mathbf p_L)\}\bigr)\);
  otherwise retain \(\mathbf q_0\).
\end{enumerate}

\noindent\textbf{CHMC assumptions and convergence.} For each PE level on which CHMC is applied, we assume the following:
\begin{itemize}
    \item \(\mathcal L_{\hat u_i}\) is a smooth, connected hypersurface, with \(\nabla U(\mathbf q)\neq\mathbf 0\) for every \(\mathbf q\in\mathcal L_{\hat u_i}\).
    
    \item The conditional target is smooth and
    strictly positive.
    
    \item The mass matrix is positive definite.
    
    \item The guidance Hamiltonian is sufficiently
    smooth.
    
    \item The integrator is symmetric, symplectic,
    and consistent.
    
    \item The integrator always selects the appropriate solution of its constraint equation, enabling moves between nearby points throughout the level set (see Theorem 3 in \cite{brubaker2012} for a more precise characterisation).\end{itemize}

\textbf{Note:} These are expected to hold for the majority of targets within our present scope. Disconnected level sets are a limitation of CHMC but arise most prominently in multimodal settings, which we do not consider here.

Under these conditions, Brubaker et al. \cite{brubaker2012} establish detailed balance (which ensures stationarity of the target distribution), irreducibility  and aperiodicity. Together, these imply convergence to the target conditional distribution from almost every initial state.

\textbf{RATTLE integration and numerical reliability.} Following Brubaker et al., we choose RATTLE \cite{andersen1983} as our constrained integrator (and ensure that its numerical implementation is reversible). 

Each RATTLE step involves solving an implicit constraint equation. Under the conditions listed above, and assuming additionally that \(U\) is continuously differentiable (\(C^1\)) in a neighbourhood of the level set, the implicit function theorem guarantees that a sufficiently small RATTLE step admits a locally unique solution to this equation. Larger steps may cause the numerical solve to fail.


When this happens, we reject the entire trajectory and retain the current state -- a self-transition. Such rejections do not disturb detailed balance or aperiodicity. However, if they systematically prevent access to some region of the level set, irreducibility, and hence the convergence guarantee, could be compromised. In our experiments, numerical failure rates were kept very low through our choice of step size, and we observed no evidence of exploration being impeded.

\textbf{Computational efficiency.}
The computational overhead of CHMC can be reduced in several
ways:
\begin{itemize}
    \item The distinction between guidance and acceptance
Hamiltonians allows us to set \(H'(\mathbf q,\mathbf p)=K(\mathbf p)\),
corresponding to a zero guidance potential. This avoids the Hessian
evaluations that would otherwise be required to differentiate the
acceptance potential \(\log\|\nabla U(\mathbf q)\|_2\) during trajectory
simulation.
\item  Because our constraint is scalar, the RATTLE Lagrange
multiplier can be computed using one-dimensional root-finding methods, such
as Brent's method, Ridders' method, or the secant method, without requiring
gradients of the constraint equation with respect to the multiplier.
\item Gradient evaluations can be cached and reused across the RATTLE
updates. 
\end{itemize}
Consequently, the number of target-gradient evaluations per RATTLE
step can be comparable to that of an unconstrained leapfrog step (although this does not necessarily translate into comparable wall-clock performance).

\subsection{Descriptions of benchmark distributions}
\label{target_descriptions}
\subsubsection{Synthetic targets}
\textbf{Neal's funnel}. The $d$-dimensional funnel \cite{neal2003} couples a global scale variable $\nu$ to $d-1$ local variables 
whose conditional variance varies exponentially:
\begin{align*}
\nu &\sim \mathcal{N}(0, \sigma_\nu^2), \\
x_i \mid \nu &\sim \mathcal{N}(0, e^\nu), \qquad i = 1, \ldots, d-1,
\end{align*}
where $\sigma_\nu = 3$, giving a total dimension of $d$.
We consider $d = 10$ and $d = 100$.

\medskip
 
\textbf{Rosenbrock.} 
The $d$-dimensional Rosenbrock \cite{rosenbrock1960} density chains consecutive variables through a quadratic nonlinearity:
\[
\pi(\boldsymbol{\theta}) \propto \exp\!\left\{
-\frac{1}{2}\sum_{i=1}^{d-1}
\left[
\frac{(\theta_{i+1} - \theta_i^2)^2}{Q}
+ \frac{(\theta_i - \mu)^2}{\sigma^2}
\right]
\right\},
\]
with $\mu = 1$, $\sigma = 1$, $Q = 0.01$, and $d = 36$.
 
\subsubsection{\texttt{posteriordb} \cite{magnusson2025} targets}
\textbf{Eight schools.} 
The classic hierarchical model of \cite{rubin1981} estimates the effect 
of coaching programmes on test scores across $J = 8$ schools. 
Each school $j$ has an observed treatment effect $y_j$ with known 
standard error $\sigma_j$. In the centred parameterisation:
\begin{align*}
\mu &\sim \mathcal{N}(0, 5^2), \\
\tau &\sim \mathcal{C}^+(0, 5), \\
\theta_j \mid \mu,\tau &\sim \mathcal{N}(\mu, \tau^2), \qquad j = 1, \ldots, J, \\
y_j \mid \theta_j  &\sim \mathcal{N}(\theta_j, \sigma_j^2), \qquad j = 1, \ldots, J,
\end{align*}
where $\mu$ is the overall mean, $\tau$ the between-school standard 
deviation, and $\theta_j$ the school-level effects, giving a total 
dimension of $d = 10$. The centred parameterisation is known to 
induce a funnel-like geometry in the $(\log \tau, \theta_1, \ldots, \theta_8)$ 
subspace.

\medskip

\textbf{LSAT.}
An item-response model fit to Law School Admission Test (LSAT)
data \cite{bock1970}, containing binary responses from
$N=1000$ individuals to $J=5$ questions.
Each individual $i$ has a latent ability $a_i$, and each
question $j$ has a difficulty parameter $\alpha_j$.
The centred parameterisation is:
\begin{align*}
\alpha_j &\sim \mathcal{N}(0,100^2),
\qquad j=1,\ldots,J,\\
\beta &\sim \mathcal{N}^+(0,100^2),\\
a_i\mid\beta &\sim \mathcal{N}(0,\beta^2),
\qquad i=1,\ldots,N,\\
y_{ij}\mid a_i,\alpha_j
&\sim \mathrm{Bernoulli}
\left(\operatorname{logit}^{-1}(a_i-\alpha_j)\right),
\end{align*}
where $\beta$ controls the scale of the latent abilities.
The parameters are
$(a_1,\ldots,a_N,\alpha_1,\ldots,\alpha_J,\log\beta)$,
giving a total dimension of $d=1006$.

\medskip

\textbf{Butterfly multi-occupancy.}
A hierarchical multi-species occupancy model
\cite{dorazio2006} fitted to observations of
$n=28$ butterfly species at $J=20$ grassland sites
in south-central Sweden, with $K=18$ visits per site.
The model accounts for imperfect detection and
unobserved species using a supercommunity of size $S=50$.
For each potential species $i$, occupancy and detection
probabilities are
\[
\psi_i=\operatorname{logit}^{-1}(\alpha+u_i),
\qquad
p_i=\operatorname{logit}^{-1}(\beta+v_i),
\]
with hierarchical priors
\begin{align*}
\alpha,\beta &\sim \mathcal{C}(0,2.5),\\
\sigma_u,\sigma_v &\sim \mathcal{C}^+(0,2.5),\\
\frac{\rho+1}{2} &\sim \mathrm{Beta}(2,2),\\
\begin{pmatrix}u_i\\v_i\end{pmatrix}
&\sim \mathcal{N}_2\left(
\begin{pmatrix}0\\0\end{pmatrix},
\begin{pmatrix}
\sigma_u^2 & \rho\sigma_u\sigma_v\\
\rho\sigma_u\sigma_v & \sigma_v^2
\end{pmatrix}
\right),\\
\Omega &\sim \mathrm{Beta}(2,2).
\end{align*}
Here $\psi_i$ is the probability that species $i$ occupies a site,
$p_i$ its detection probability when present, and $\Omega$
the probability that a species belongs to the community.
The sampled parameters are
$(\alpha,\beta,\Omega,\rho,\sigma_u,\sigma_v,
\mathbf{u},\mathbf{v})$,
where $\mathbf{u},\mathbf{v}\in\mathbb{R}^{S}$,
giving a total dimension of $d=106$.

\medskip

\textbf{IRT 2PL.}
A hierarchical two-parameter logistic item-response
model \cite{birnbaum1968} fitted to binary responses
from $J=100$ individuals to $I=20$ questions.
Each individual $j$ has a latent ability $\theta_j$,
while each question $i$ has a positive discrimination
parameter $a_i$ and a difficulty parameter $b_i$.
The model is:
\begin{align*}
\sigma_\theta &\sim \mathcal{C}^+(0,2),\\
\theta_j\mid\sigma_\theta
&\sim \mathcal{N}(0,\sigma_\theta^2),
\qquad j=1,\ldots,J,\\
\sigma_a &\sim \mathcal{C}^+(0,2),\\
a_i\mid\sigma_a
&\sim \mathrm{LogNormal}(0,\sigma_a),
\qquad i=1,\ldots,I,\\
\mu_b &\sim \mathcal{N}(0,5^2),\\
\sigma_b &\sim \mathcal{C}^+(0,2),\\
b_i\mid\mu_b,\sigma_b
&\sim \mathcal{N}(\mu_b,\sigma_b^2),
\qquad i=1,\ldots,I,\\
y_{ij}\mid\theta_j,a_i,b_i
&\sim \mathrm{Bernoulli}
\left(
\operatorname{logit}^{-1}
\left(a_i(\theta_j-b_i)\right)
\right).
\end{align*}
The discrimination parameters control how sharply
response probabilities vary with ability, while the
difficulty parameters determine their location.
The sampled parameters are
$(\boldsymbol{\theta},\mathbf{a},\mathbf{b},
\sigma_\theta,\sigma_a,\mu_b,\sigma_b)$,
giving a total dimension of $d=144$.

\textbf{Lotka--Volterra.} A predator--prey model fit to Hudson's Bay Company pelt data
for Canadian lynx and snowshoe hare
\cite{hewitt1921,howard2009,carpenter2018}, with dynamics given by the ODE system:
\begin{align*}
\frac{\mathrm{d}u}{\mathrm{d}t} &= (\alpha - \beta v)\,u, \\
\frac{\mathrm{d}v}{\mathrm{d}t} &= (-\gamma + \delta u)\,v,
\end{align*}
where $u$ and $v$ denote prey and predator populations, respectively. 
The statistical model is:
\begin{align*}
\alpha, \gamma &\sim \mathcal{N}(1,\; 0.5^2), \\
\beta, \delta &\sim \mathcal{N}(0.05,\; 0.05^2), \\
z_{\mathrm{init},k} &\sim \mathrm{LogNormal}(\log 10,\; 1), 
\qquad k \in \{u, v\}, \\
\sigma_k &\sim \mathrm{LogNormal}(-1,\; 1), \\
y_{t,k} &\sim \mathrm{LogNormal}(\log z_{t,k},\; \sigma_k),
\end{align*}
where $z_{t,k}$ is the ODE solution at time $t$ for species $k$. 

The parameters are 
$(\alpha, \beta, \gamma, \delta, z_{\mathrm{init},u}, 
z_{\mathrm{init},v}, \sigma_u, \sigma_v)$, giving $d = 8$.

\medskip
\textbf{AR(K).} An autoregressive model of order $K$, fit to $T = 200$ synthetic observations. The observation at time $t$ is modelled as a linear function of the $K$ preceding values plus Gaussian noise:
\begin{align*}
y_t \mid \alpha, \boldsymbol{\beta}, \sigma
  &\sim \mathcal{N}\!\left(\alpha + \sum_{k=1}^{K} \beta_k\, y_{t-k},\;
    \sigma^2\right),
\end{align*}
with priors
\begin{align*}
\alpha        &\sim \mathcal{N}(0, 10^2), \\
\beta_k       &\sim \mathcal{N}(0, 10^2), \qquad k = 1, \ldots, K, \\
\sigma        &\sim \mathcal{C}^+(0, 2.5).
\end{align*}
The sampled parameters are $(\alpha, \beta_1, \ldots, \beta_K, \sigma)$. With $K=5$, this gives a total dimension of $d = 7$.

\medskip
\textbf{ARMA(1,1).}
A first-order autoregressive moving-average model fit to $T = 200$ synthetic
observations. One-step-ahead predictions $\nu_t$ and residuals
$\varepsilon_t$ are defined recursively by
\begin{align*}
\nu_t       &= \mu + \phi\, y_{t-1} + \theta\, \varepsilon_{t-1}, \\
\varepsilon_t &= y_t - \nu_t.
\end{align*}
In \texttt{posteriordb}, the recursion is initialised with
\(\nu_1 = \mu(1+\phi)\), corresponding to \(\varepsilon_0=0\), with
\[
  \varepsilon_t \sim \mathcal{N}(0,\sigma^2).
\]
The priors are
\begin{align*}
\mu             &\sim \mathcal{N}(0, 10^2), \\
\phi,\, \theta  &\sim \mathcal{N}(0, 2^2), \\
\sigma          &\sim \mathcal{C}^+(0, 2.5),
\end{align*}
where $\mu$ is the process mean, $\phi$ the autoregressive coefficient,
$\theta$ the moving-average coefficient, and $\sigma$ the noise scale.
The sampled parameters are $(\mu, \phi, \theta, \sigma)$, giving a total
dimension of $d = 4$.

\medskip 

\textbf{One-compartment pharmacokinetic model.} A single-compartment model \cite{gibaldi1982} with Michaelis--Menten elimination \cite{goody2011} and 
first-order absorption, fit to $N_t = 20$ simulated concentration 
measurements. The concentration $C(t)$ in the compartment evolves 
according to:
\[
\frac{\mathrm{d}C}{\mathrm{d}t} 
= \frac{D\, k_a}{V}\,e^{-k_a t} 
- \frac{V_m}{V}\,\frac{C}{K_m + C},
\]
where $D$ is the dose, $V$ the 
compartment volume, $k_a$ the absorption rate, $K_m$ the 
Michaelis--Menten constant, and $V_m$ the maximum elimination rate. 
The statistical model is:
\begin{align*}
k_a, K_m, V_m, \sigma &\sim \mathcal{C}^+(0, 1), \\
\hat{C}_t &\sim \mathrm{LogNormal}(\log C(t),\; \sigma), 
\qquad t = 1, \ldots, N_t,
\end{align*}
giving a total dimension of $d = 4$.

\medskip 

\textbf{SBLR (correlated).} A Bayesian linear regression model fit to $N = 100$ simulated observations with $D = 5$ predictors. The likelihood is
\begin{align*}
y_i \mid \boldsymbol{\beta}, \sigma &\sim \mathcal{N}(\mathbf{x}_i^\top \boldsymbol{\beta},\; \sigma^2),
\qquad i = 1, \ldots, N,
\end{align*}
with priors
\begin{align*}
\beta_d &\sim \mathcal{N}(0, 10^2), \qquad d = 1, \ldots, D, \\
\sigma  &\sim \mathcal{N}^+(0, 10^2).
\end{align*}
The design matrix $\mathbf{X} \in \mathbb{R}^{N \times D}$ has moderately
correlated columns, in contrast to the independent variant.
The sampled parameters are $(\boldsymbol{\beta}, \sigma)$, giving a total
dimension of $d = 6$.

\subsubsection{Other real-world inference problems}

\textbf{German credit (hierarchical Bayesian logistic regression).}
We consider two variants of the German credit dataset
\cite{hofmann1994,heng2019}: one with $p=24$ predictors,
and another with $p=300$ predictors, obtained by augmenting
the original 24 predictors with all $\binom{24}{2}=276$
pairwise interaction terms, following \cite{heng2019}.
In both cases, we use the first $n=100$ observations,
giving $\mathbf{X}\in\mathbb{R}^{n\times p}$.
Given data $\{(\mathbf{x}^i,y^i)\}_{i=1}^n$, where
$\mathbf{x}^i\in\mathbb{R}^p$ are the features and
$y^i\in\{0,1\}$ the binary responses, the statistical model is:
\begin{align*}
s^2 &\sim \mathcal{E}(\lambda),\\
a &\sim \mathcal{N}(0,s^2),\\
b_j &\sim \mathcal{N}(0,s^2),\qquad j=1,\ldots,p,\\
y^i\mid a,\mathbf{b}
&\sim\mathrm{Bernoulli}\!\left(
\sigma\!\left(a+\mathbf{b}^\top\mathbf{x}^i\right)
\right),\qquad i=1,\ldots,n,
\end{align*}
where $s^2\in\mathbb{R}^+$ is the variance,
$a\in\mathbb{R}$ the intercept, and
$\mathbf{b}\in\mathbb{R}^p$ the coefficients.
We set $\lambda=1$ for both variants. The sampler operates on unconstrained parameters $(\log s^2,a,b_1,\ldots,b_p)$,
giving total dimensions $d=26$ and $d=302$, respectively.

 \medskip

\textbf{Finnish pines (Log-Gaussian Cox point process)}.  Following \cite{moller1998}, we model the locations of 126 Scots pine
saplings in a natural forest in Finland using a discretised
Log-Gaussian Cox point process. The surveyed forest plot is divided into
an \(n_g \times n_g\) grid, giving \(n_g^2\) cells. For each cell
\(i=1,\ldots,n_g^2\), let \(y_i\in\mathbb N\) denote the observed number
of saplings in that cell. Conditional on a latent intensity
\(\Lambda_i\), the cell counts are assumed independent with
\[
y_i \mid \Lambda_i
\sim
\mathrm{Poisson}(a\Lambda_i),
\qquad
a=n_g^{-2},
\]
where \(a\) is the area of each cell. Writing
\(\Lambda_i=\exp(X_i)\), the latent log-intensity field is assigned a
Gaussian prior,
\[
\mathbf X=(X_1,\ldots,X_{n_g^2})^\top
\sim
\mathcal N(\mu\mathbf 1,\boldsymbol\Sigma),
\]
with exponential covariance
\[
\Sigma_{ij}
=
\sigma^2
\exp\!\left(
-\frac{\|c_i-c_j\|}{n_g b}
\right),
\]
where \(c_i,c_j\in\{1,\ldots,n_g\}^2\) are the grid coordinates of cells
\(i\) and \(j\). We use
\[
\sigma^2 = 1.91,
\qquad
b = \frac{1}{33},
\qquad
\mu = \log(126)-\frac{\sigma^2}{2}.
\]
In our experiments we take \(n_g=8\), giving a total dimension
\(d=n_g^2=64\).

\newpage
\subsection{Densities of reference PE marginals across targets}
\label{ref_pes}

\begin{figure}[!ht]
    \centering

    \targetplot{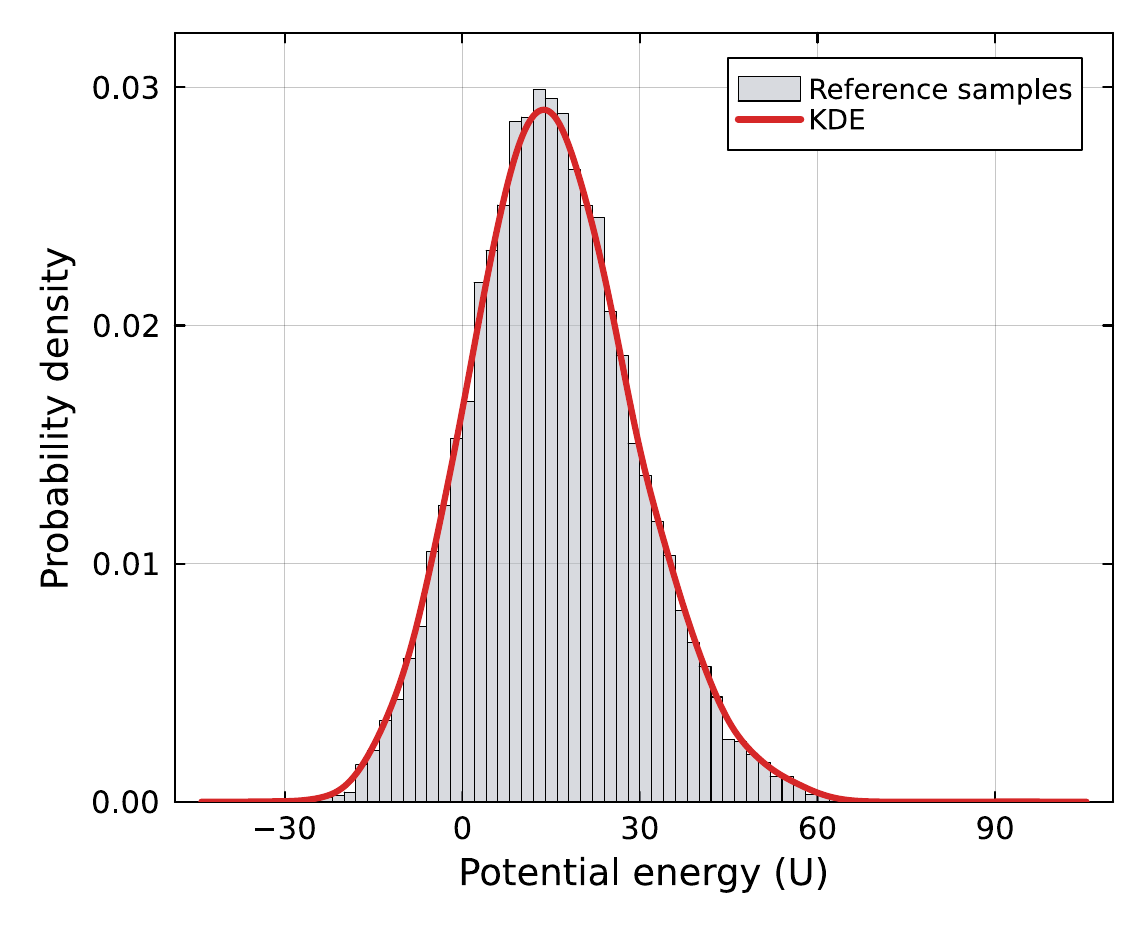}{10D Neal's funnel}
    \hfill
    \targetplot{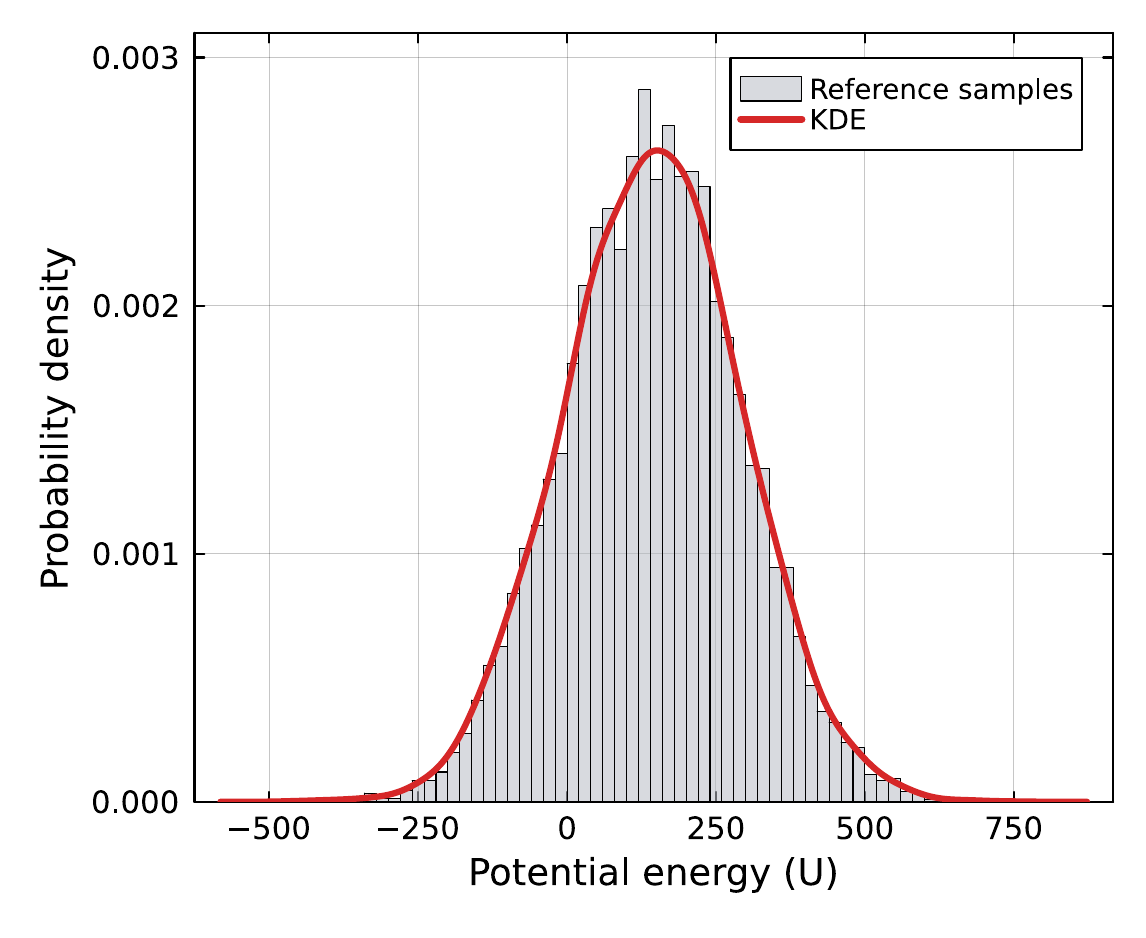}{100D Neal's funnel}
    \hfill
    \targetplot{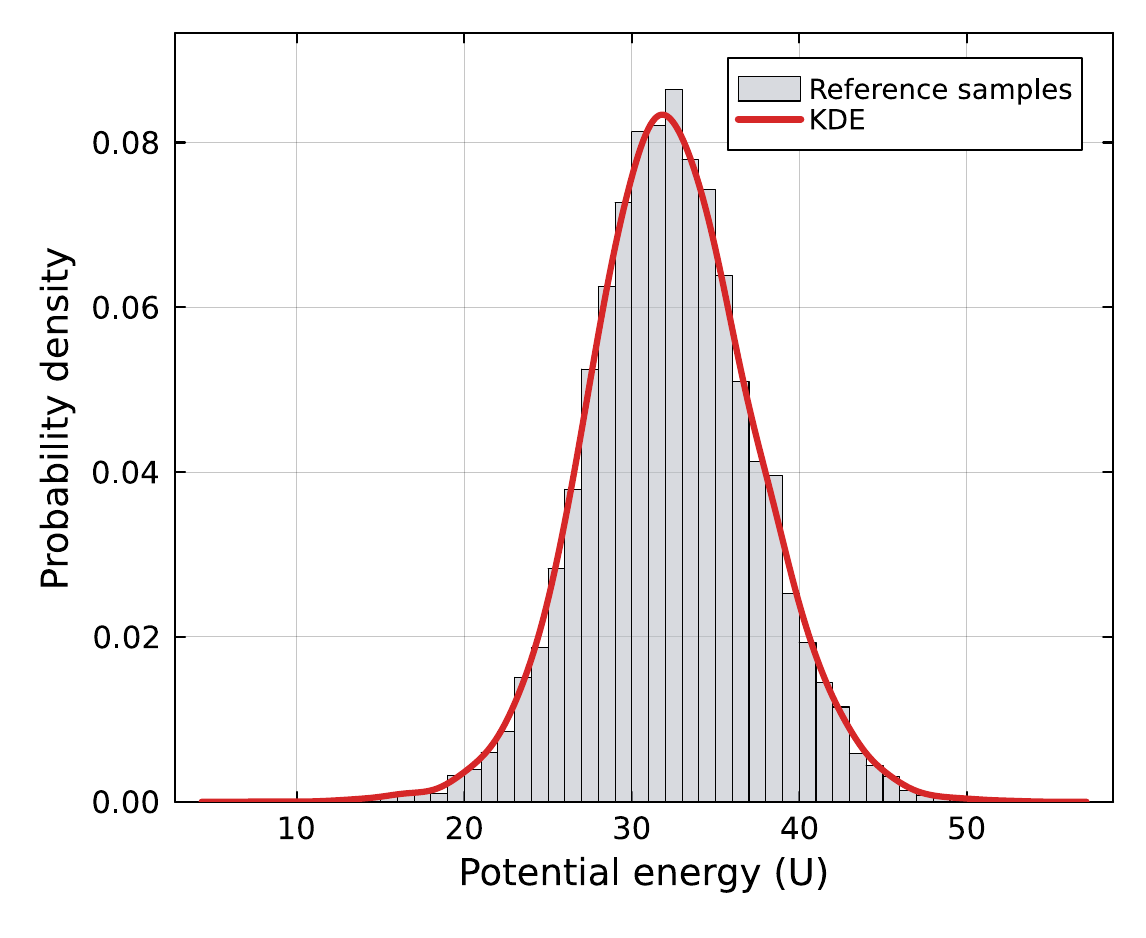}{Rosenbrock}

    \vspace{0.3cm}

    \targetplot{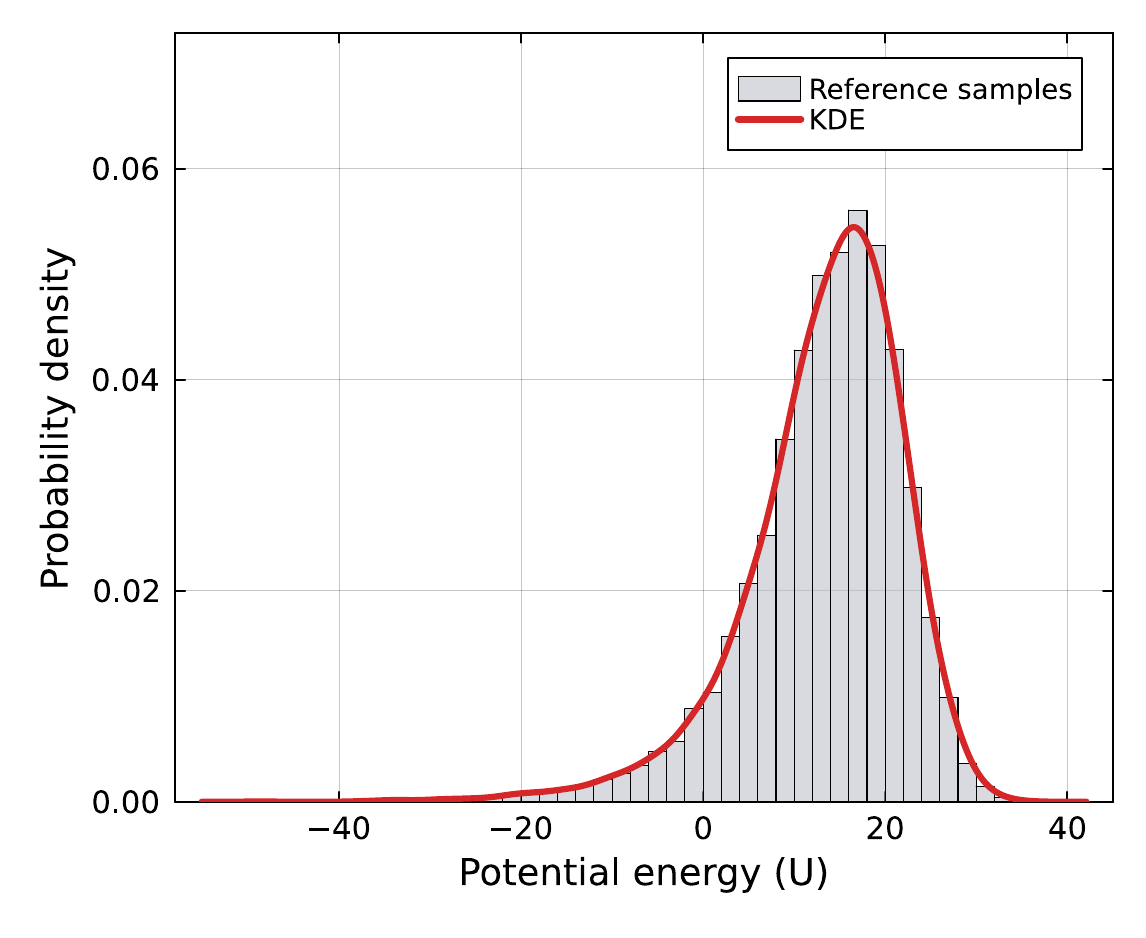}{Eight schools}
    \hfill
    \targetplot{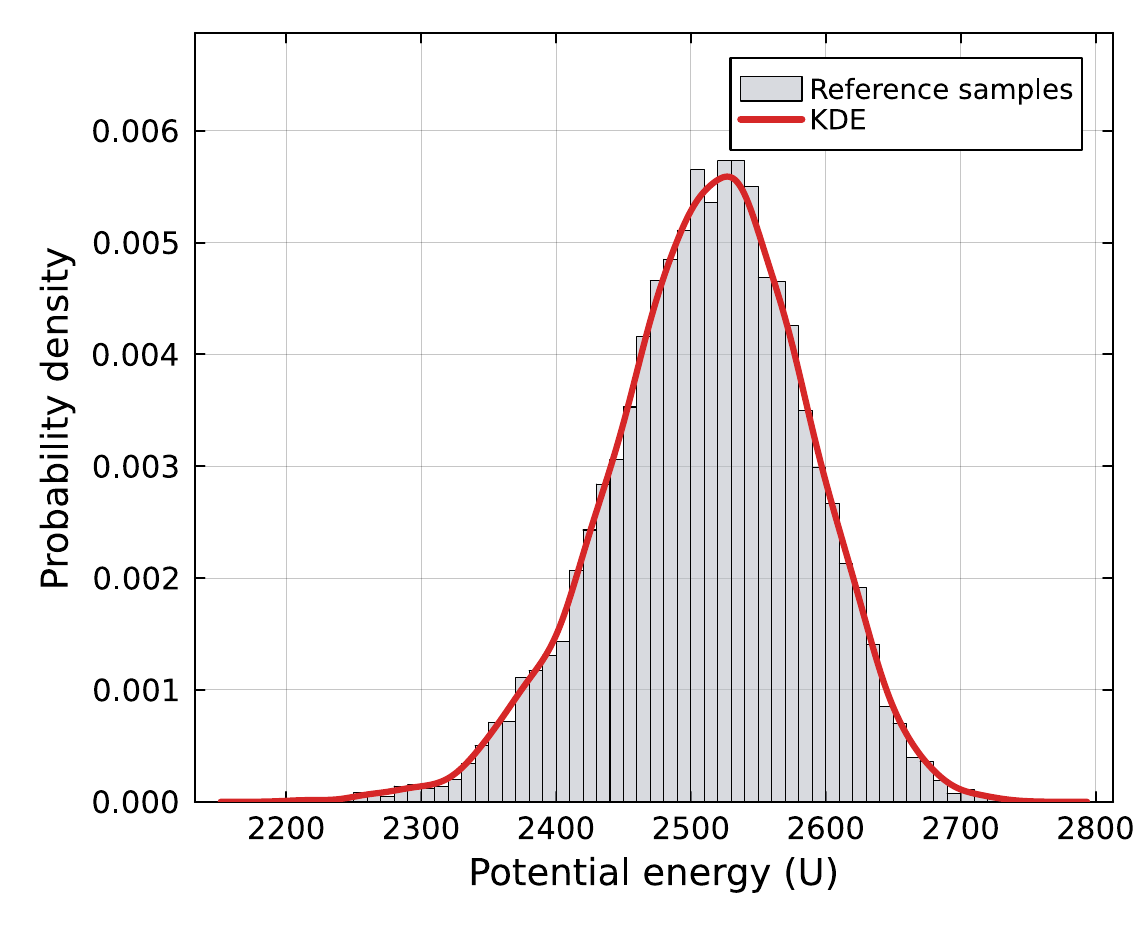}{LSAT}
    \hfill
    \targetplot{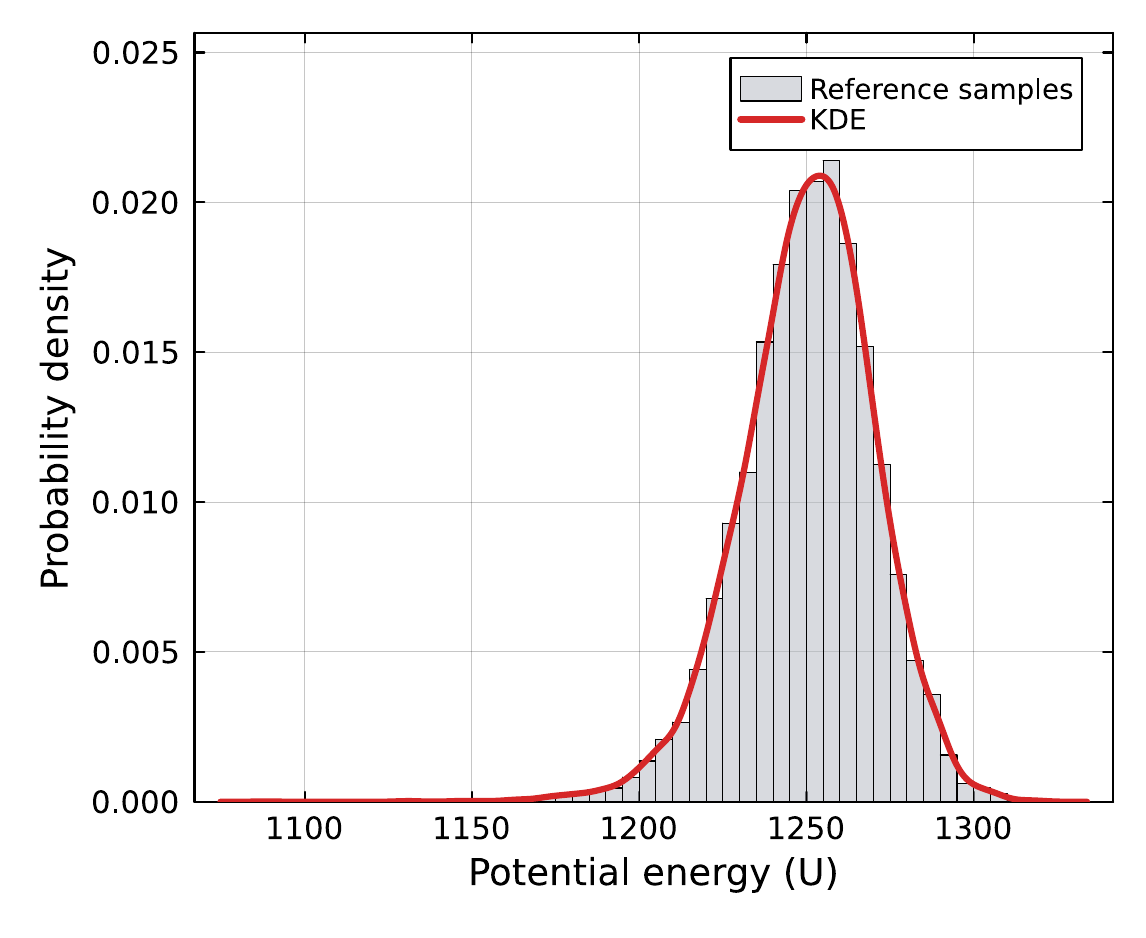}{Butterfly occupancy}

    \vspace{0.3cm}

    \targetplot{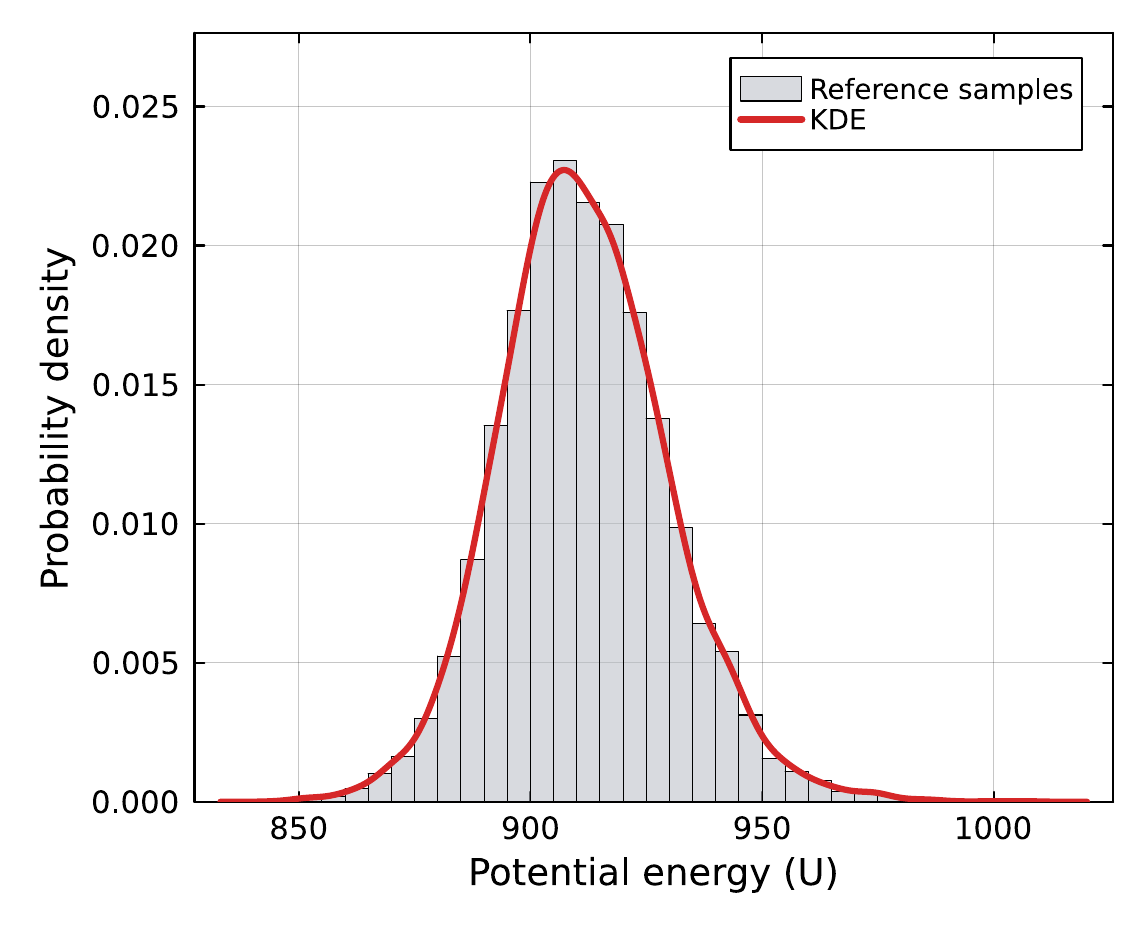}{2PL IRT}
    \hfill
    \targetplot{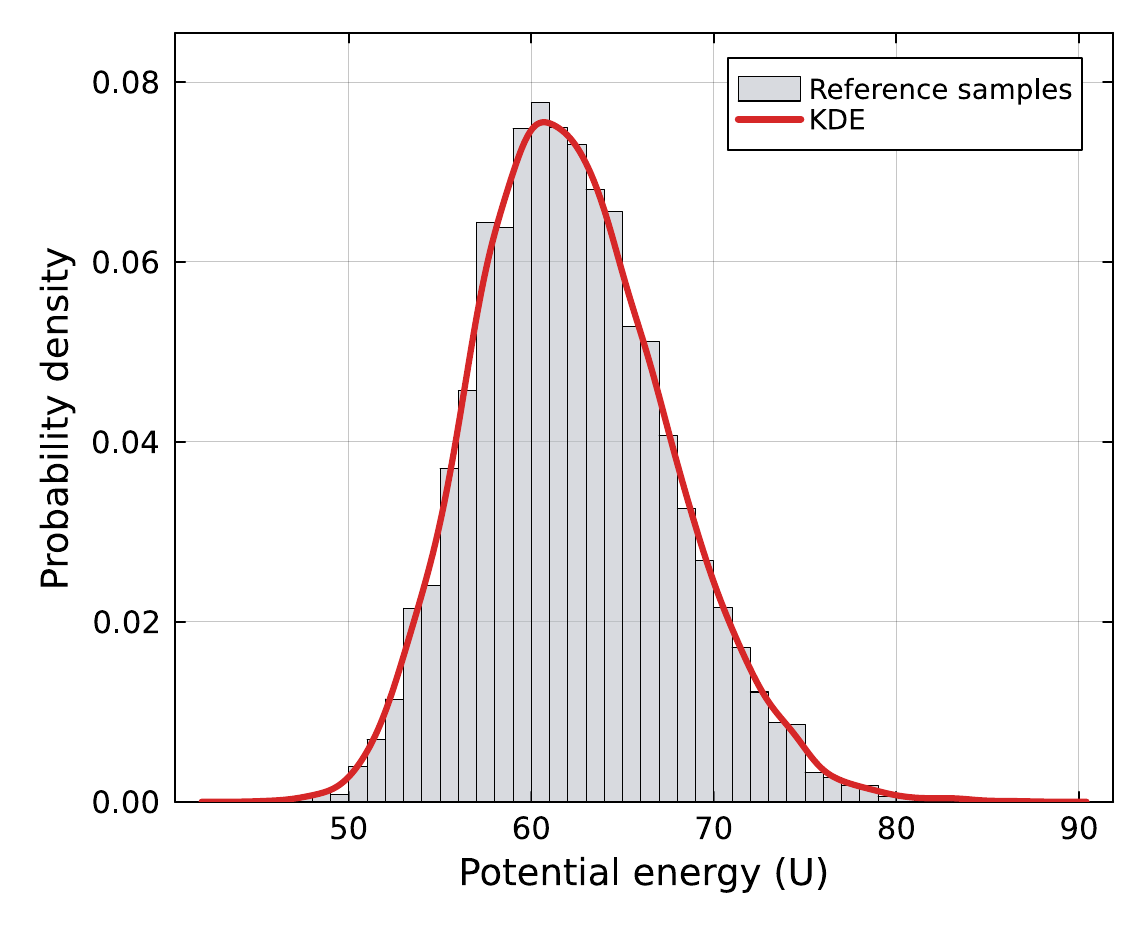}{German credit (26D)}
    \hfill
    \targetplot{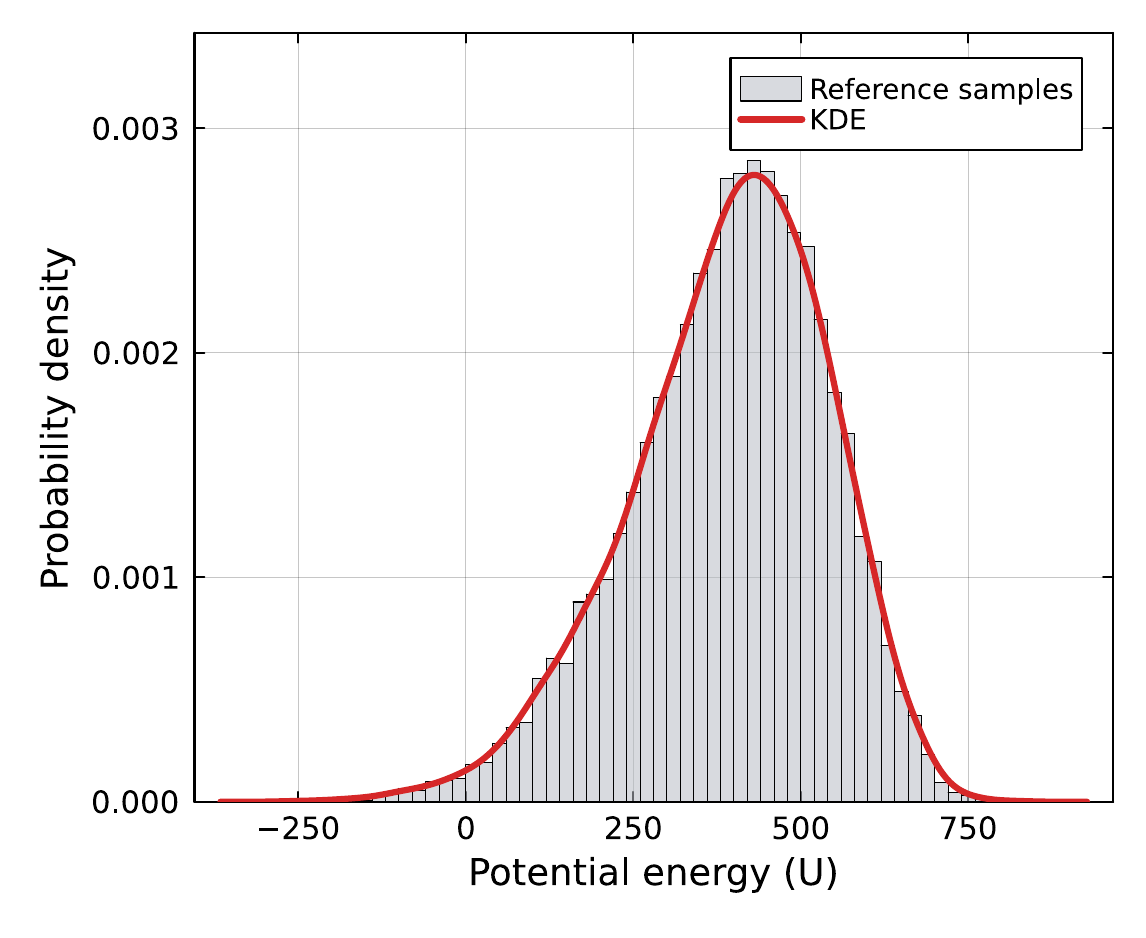}{German credit (302D)}

    \vspace{0.3cm}

    \targetplot{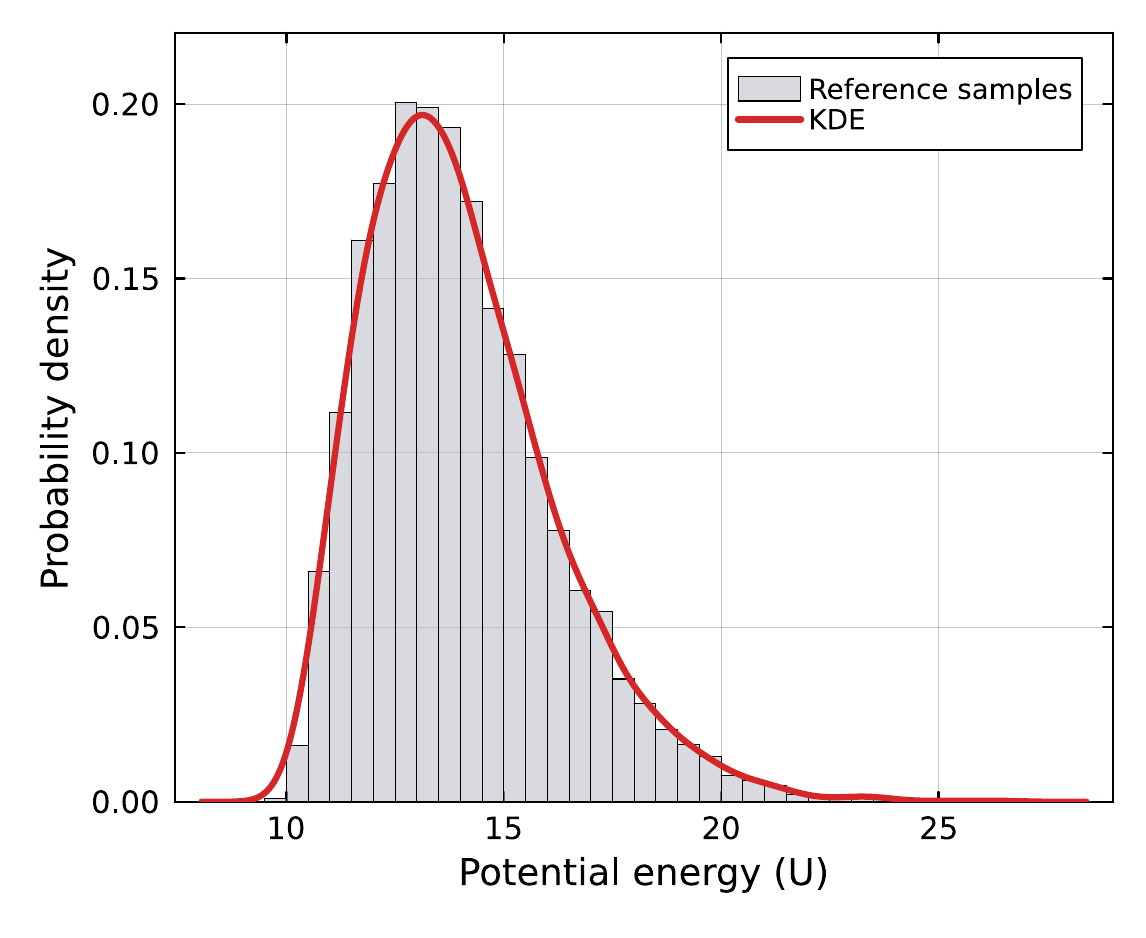}{Lotka--Volterra}
    \hfill
    \targetplot{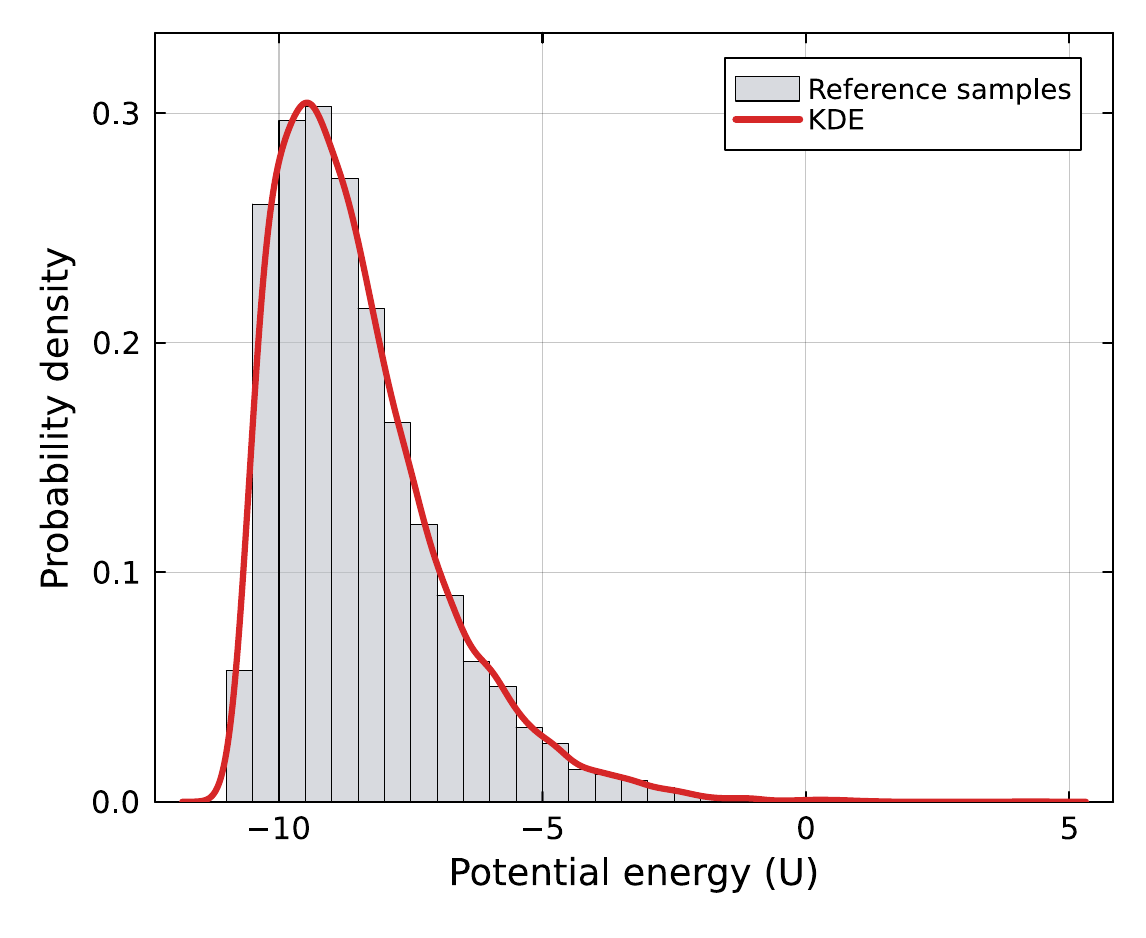}{One-compartment PK}
    \hfill
    \targetplot{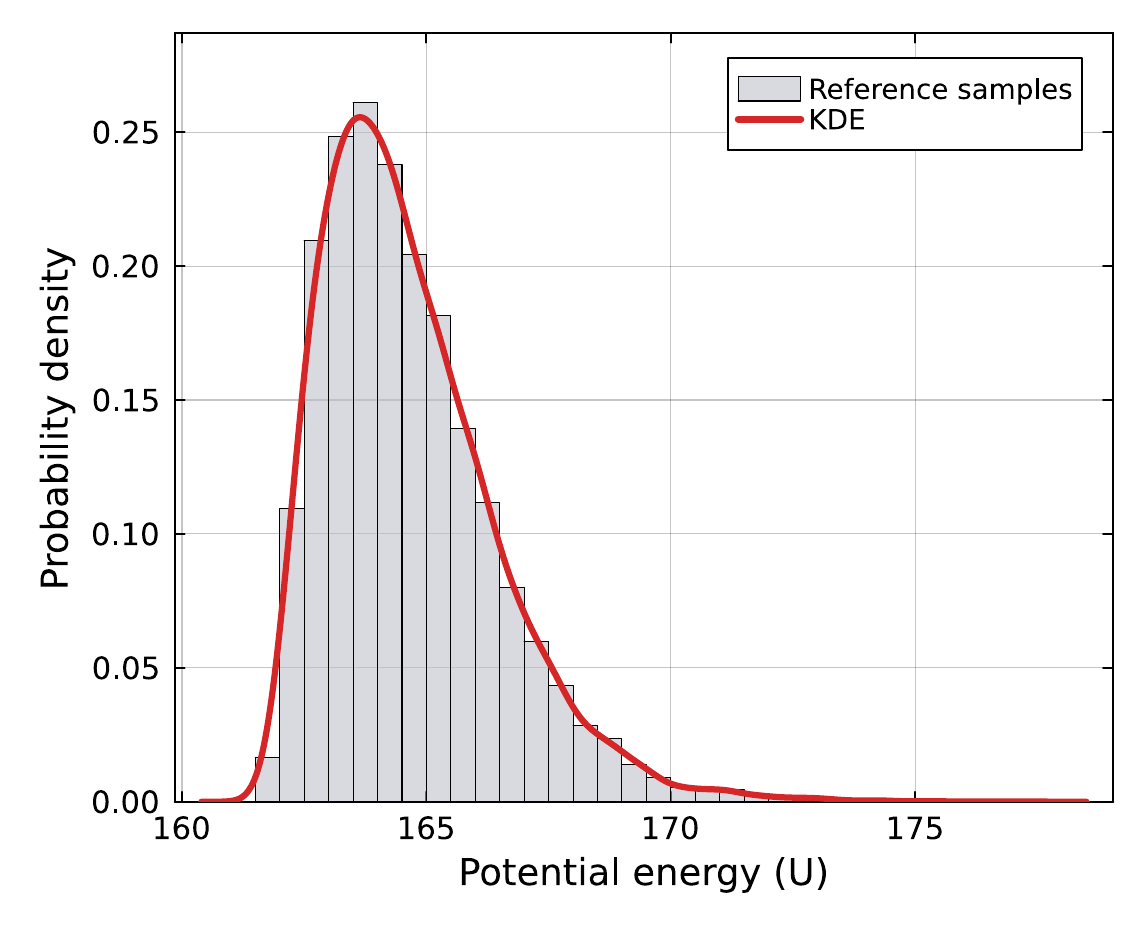}{SBLR (correlated)}

    \vspace{0.3cm}

    \targetplot{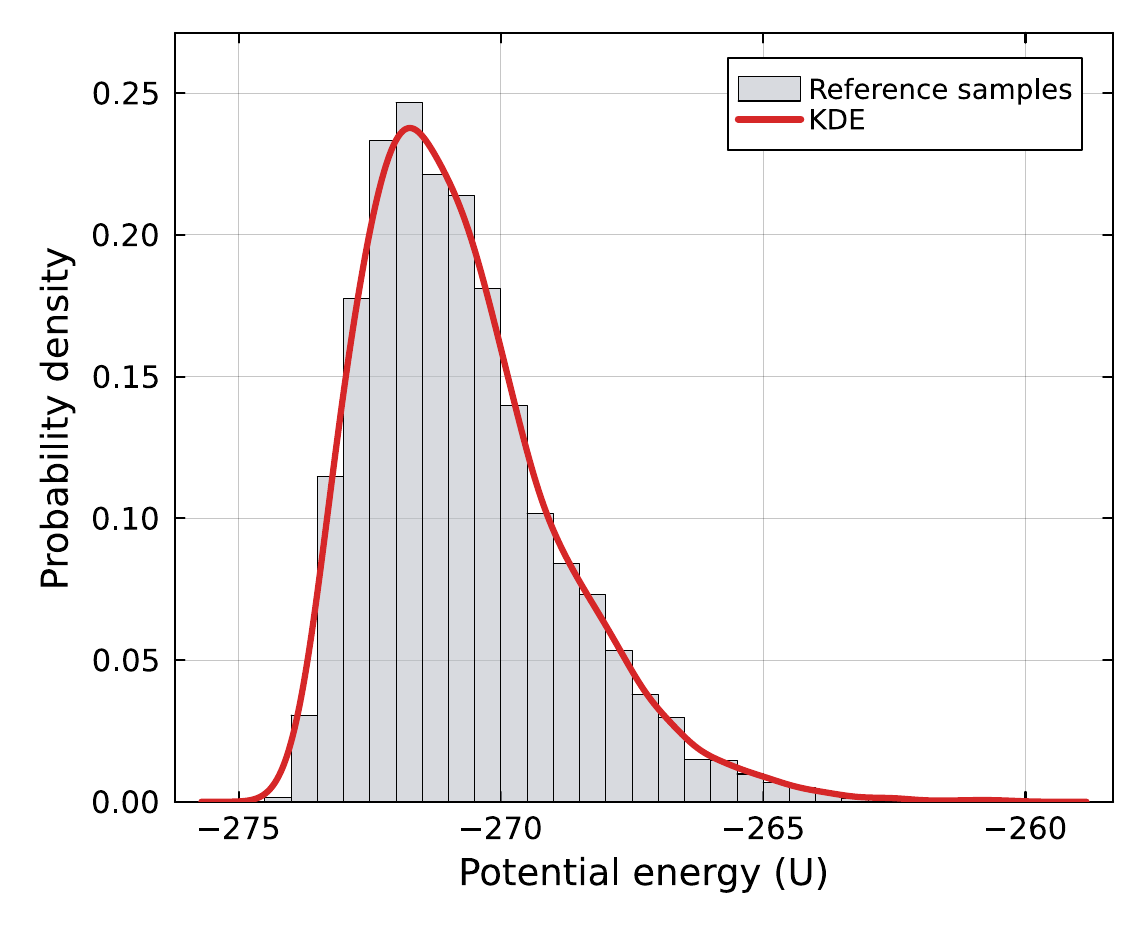}{AR(5)}
    \hfill
    \targetplot{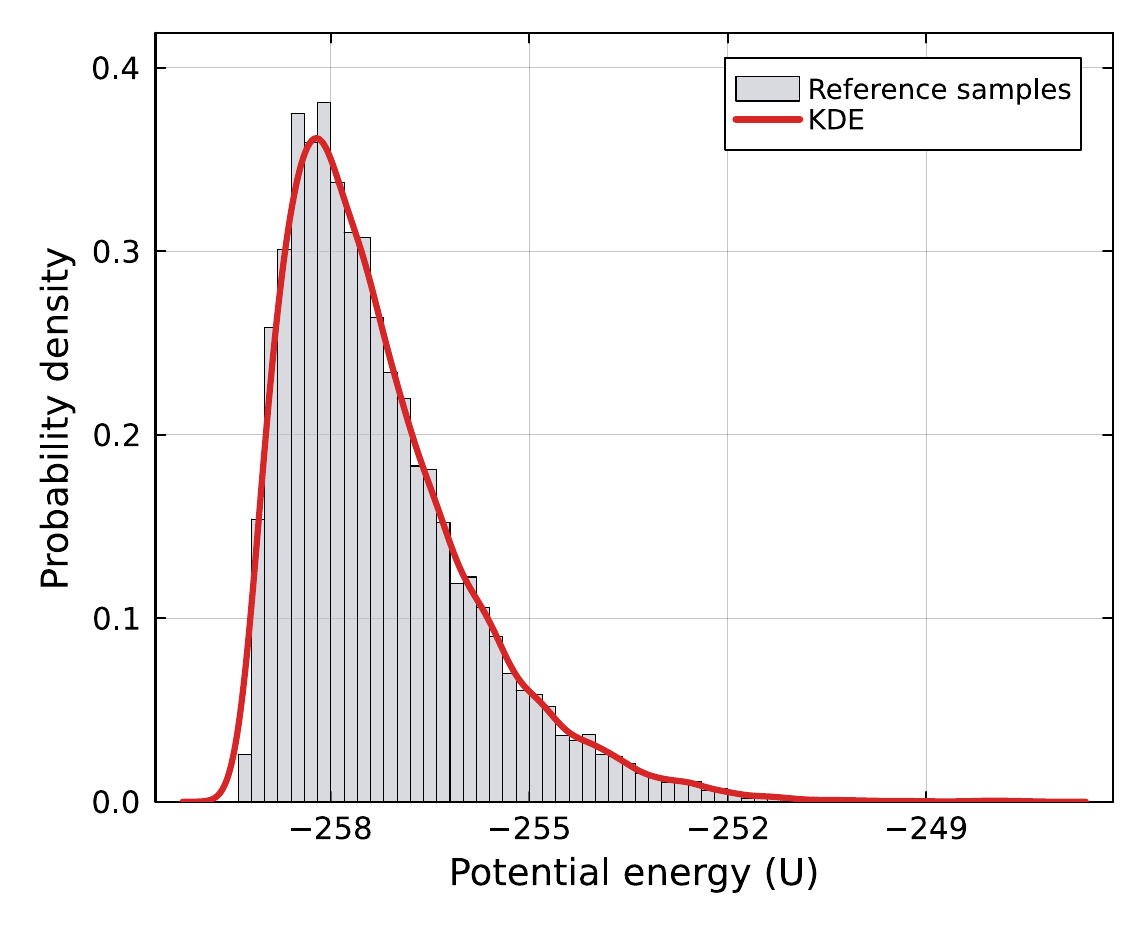}{ARMA(1,1)}
    \hfill
    \targetplot{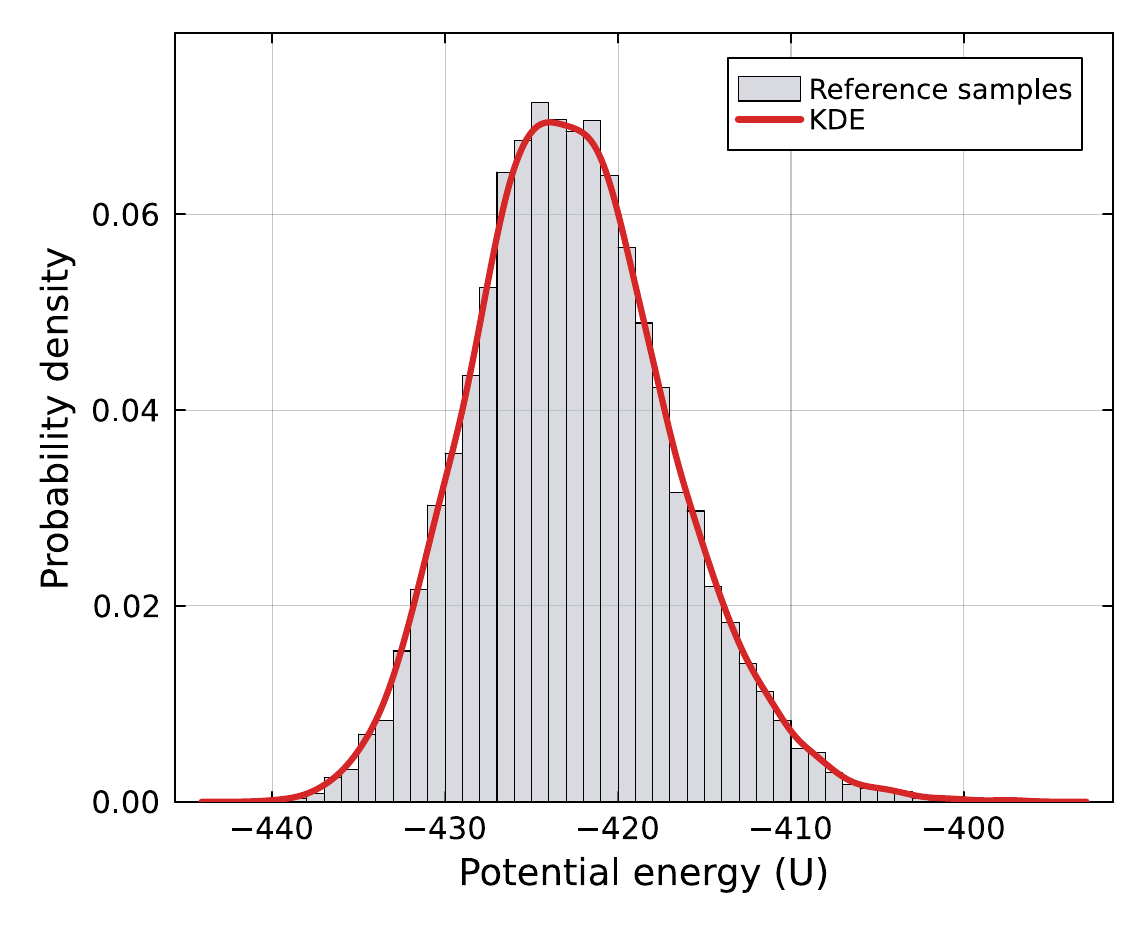}{Finnish pines}

    \caption{Across targets considered in our experiments, the density of $\Pi_{\mathcal{U}}$ typically takes a smooth, regular, Gamma- or chi-squared-like form.}
    \label{fig:reference-pe-grid}
\end{figure}

\newpage
\subsection{Implementation details}
\label{impl_details}
\textbf{Software.} All unconstrained sampling -- including the four baselines, umbrella sampling chains, and downstream HMC in CMC-HMC -- is implemented using \texttt{AdvancedHMC.jl} \cite{xu2020}. CHMC and MBAR are implemented separately in Julia.

\textbf{Global settings.} 
\begin{itemize}
    \item All methods use an identity mass matrix. Step sizes (and leapfrog  step counts) are fixed in advance by the procedure outlined in Section~\ref{methodology}.
    \item Each method is run as an
ensemble of $M = 1000$ chains, and at each evaluation checkpoint we collect one sample from each chain, yielding an ensemble of $1000$ samples.
\item All experiments are repeated over $10$ independent seeds. We
report the median and interquartile range (IQR) of each metric across
seeds.
\item For each target, we use $10{,}000$ reference draws (either exact or generated as described in Section~\ref{methodology}). These are divided into two pools. The first 5,000 draws form the evaluation set, against which convergence metrics for every method are computed, while the remaining 5,000 form the reference subsampling pool. To estimate the finite-sample reference floor, we perform 500 repeats, each sampling \(M=1{,}000\) draws without replacement from the subsampling pool and comparing them against the fixed evaluation set using the same metrics. The median discrepancy across repeats is plotted as a black dotted line, and the 95th percentile as a grey dotted line.
\item For the random projection distances, we use $R=200$ directions. 
\end{itemize}
\textbf{Baseline method settings.} We have four baselines: (a) static HMC with
$\smash{\mathrm{Unif}([-2,2]^d)}$ initialisation,
(b) static HMC with Pathfinder~\cite{zhang2022} initialisation,
(c) NUTS with $\smash{\mathrm{Unif}([-2,2]^d)}$ initialisation,
and (d) NUTS with Pathfinder initialisation.
All four use the same step size $\varepsilon$, while (a) and (b)
additionally share the same number of leapfrog steps $L$.
Table~\ref{tab:baseline_params} reports these values for each target.

For Pathfinder initialisation, we obtain $1{,}000$ draws in total
from $8$ independent Pathfinder runs, which are used to initialise
the chains in (b) and (d).
    
\begin{table}[!ht]
\centering
\caption{Baseline sampler settings. The table reports the step size \(\varepsilon\) and, for static HMC, the number of leapfrog steps \(L\) used for each target.} 
\label{tab:baseline_params}
\vspace{0.1cm}
\small
\begin{tabular}{lrcc}
\toprule
Target & $d$ & $\varepsilon$ & $L$ \\
\midrule
Neal's funnel           & 10   & $0.30$   & $15$  \\
Neal's funnel           & 100  & $0.15$   & $30$  \\
Rosenbrock              & 36   & $0.025$  & $15$  \\
Eight schools           & 10   & $0.20$   & $60$  \\
LSAT                    & 1006 & $0.025$  & $125$ \\
Butterfly occupancy     & 106  & $0.03$   & $120$ \\
2PL IRT                 & 144  & $0.025$  & $60$  \\
German credit           & 302  & $0.05$   & $60$  \\
German credit           & 26   & $0.12$   & $15$  \\
Lotka--Volterra         & 8    & $0.015$  & $30$  \\
One-compartment PK      & 4    & $0.08$   & $10$  \\
SBLR (correlated)       & 6    & $0.0004$ & $15$ \\
AR(5)                   & 7    & $0.01$   & $30$  \\
ARMA(1,1)               & 4    & $0.01$   & $10$  \\
Finnish pines           & 64   & $0.225$  & $15$  \\
\bottomrule
\end{tabular}
\vspace{0.5cm}
\end{table}
\textbf{Umbrella sampling settings.} 
We first estimate the relevant PE range using short pilot HMC runs:
$24$ chains, each with $100$ adaptation iterations and $100$
post-adaptation iterations. The cost is typically small relative to
the full umbrella sampling procedure. We use the resulting PE values,
optionally together with the MAP energy as a lower-bound diagnostic,
to define a coarse range and add a margin on either side.
Conservative overestimation of the range is well tolerated.

Within the resulting interval $[u_{\min},u_{\max}]$, we place
$K$ equally spaced window centres,
\[
c_k = u_{\min} + (k-1)\Delta c,
\qquad
\Delta c = \frac{u_{\max}-u_{\min}}{K-1}.
\]
We use harmonic biases of the form
\[
b_k(U) = \frac{(U-c_k)^2}{2\sigma_u^2},
\]
where all windows share the same nominal width
$\sigma_u=\alpha^{-1/2}$. We define the overlap ratio as
\[
\rho = \frac{\sigma_u}{\Delta c}.
\]
Thus, $\rho$ controls the overlap between neighbouring windows,
with larger values producing greater overlap. We use $\rho \approx 1.5$
by default, with values ranging approximately from $1.5$ to $2.0$
across targets. For PE marginals that are harder to estimate reliably,
such as those of funnel targets, we can increase $\rho$ to strengthen
overlap and/or increase $K$ to cover the energy range more finely.

The pilot samples are also used to initialise the umbrella ladder.
We first select an \textit{anchor} window whose centre is closest
to one of the pilot energies (breaking ties towards a central
window), initialise its chain from the corresponding pilot state,
and perform adaptation and sampling. Adaptation starts from the
$\varepsilon$ values in Table~\ref{tab:baseline_params}.
The final state and adapted step size are then propagated outward
to initialise neighbouring windows on the left and right. 

Table~\ref{tab:umbrella_params} reports the settings used for
each target.\footnote{For Neal's funnel (10D and 100D), Rosenbrock (36D),
German credit (302D), and SBLR (correlated), we additionally
employ replica exchange between neighbouring umbrella windows
to improve mixing. Exchanges are attempted every four umbrella
HMC iterations, alternating between odd- and even-indexed
neighbouring pairs.}

\begin{table}[!ht]
\centering
\caption{Umbrella sampling settings for each target. These are shared by both CMC variants.}
\label{tab:umbrella_params}
\footnotesize
\begin{tabular}{lccccccc}
\toprule
Target & $u_{\min}$ & $u_{\max}$ & $K$
& $\rho$ & $\sigma_u$ & $L_{\mathrm{umb}}$
& \makecell{Umbrella sampling iterations\\
(adaptation / post-adaptation)} \\
\midrule
Neal's funnel (10D)
  & $-40$ & $80$ & $24$ & $1.438$ & $7.500$ & $15$
  & $1{,}000$ / $11{,}500$ \\
Neal's funnel (100D)
  & $-500$ & $800$ & $37$ & $1.500$ & $54.167$ & $20$
  & $10{,}000$ / $90{,}000$ \\
Rosenbrock
  & $5$ & $75$ & $24$ & $1.438$ & $4.375$ & $10$
  & $1{,}000$ / $5{,}000$ \\
\midrule
Eight schools
  & $-40$ & $50$ & $35$ & $1.700$ & $4.500$ & $15$
  & $2{,}000$ / $8{,}000$ \\
LSAT 
  & $2200$ & $2750$ & $19$ & $1.500$ & $45.833$ & $50$
  & $2{,}000$ / $8{,}000$ \\
Butterfly occupancy
  & $1000$ & $1500$ & $13$ & $1.500$ & $62.500$ & $20$
  & $1{,}000$ / $4{,}000$ \\
2PL IRT
  & $800$ & $1100$ & $13$ & $1.500$ & $37.500$ & $20$
  & $1{,}000$ / $4{,}000$ \\
German credit (302D)
  & $-300$ & $900$ & $35$ & $1.700$ & $60.000$ & $60$
  & $1{,}000$ / $9{,}000$ \\
German credit (26D)
  & $20$ & $100$ & $19$ & $1.500$ & $6.667$ & $15$
  & $1{,}000$ / $4{,}000$ \\
Lotka--Volterra
  & $9.62$ & $40$ & $13$ & $1.500$ & $3.797$ & $15$
  & $500$ / $2{,}000$ \\
One-compartment PK
  & $-11$ & $10$ & $13$ & $1.500$ & $2.625$ & $10$
  & $500$ / $2{,}000$ \\
SBLR (correlated)
  & $160$ & $190$ & $19$ & $1.500$ & $2.500$ & $15$
  & $1{,}000$ / $9{,}000$ \\
\midrule
AR(5)
  & $-275$ & $-250$ & $10$ & $1.500$ & $4.167$ & $15$
  & $250$ / $1{,}000$ \\
ARMA(1,1)
  & $-260$ & $-240$ & $10$ & $1.500$ & $3.333$ & $15$
  & $250$ / $1{,}000$ \\
Finnish pines
  & $-450$ & $-360$ & $19$ & $1.500$ & $7.500$ & $15$
  & $1{,}000$ / $3{,}000$ \\
\bottomrule
\end{tabular}
\end{table}

Thus, although the overall energy range must reflect the target,
the window widths and adjacent overlaps follow a simple and nearly
uniform rule rather than requiring separate, problem-specific
tuning of every window.

\textbf{Other CMC settings.} After approximating the PE marginal, CMC-HMC runs static HMC chains with the same $\varepsilon$ and $L$ reported in Table~\ref{tab:baseline_params}. CMC-CHMC, however, requires separate settings, as the RATTLE integrator operates on constrained level sets. The constrained step size $\varepsilon_{\mathrm{c}}$ is typically smaller than
its unconstrained counterpart. 
Note that, in CMC-CHMC, we do not apply any final refinement with unconstrained HMC (though this is, of course, possible). \newpage

\subsection{Corner plot for Neal's funnel (100D)}
\label{cornerplot}
\begin{figure}[!ht]
    \centering
    \includegraphics[width=0.75\linewidth]{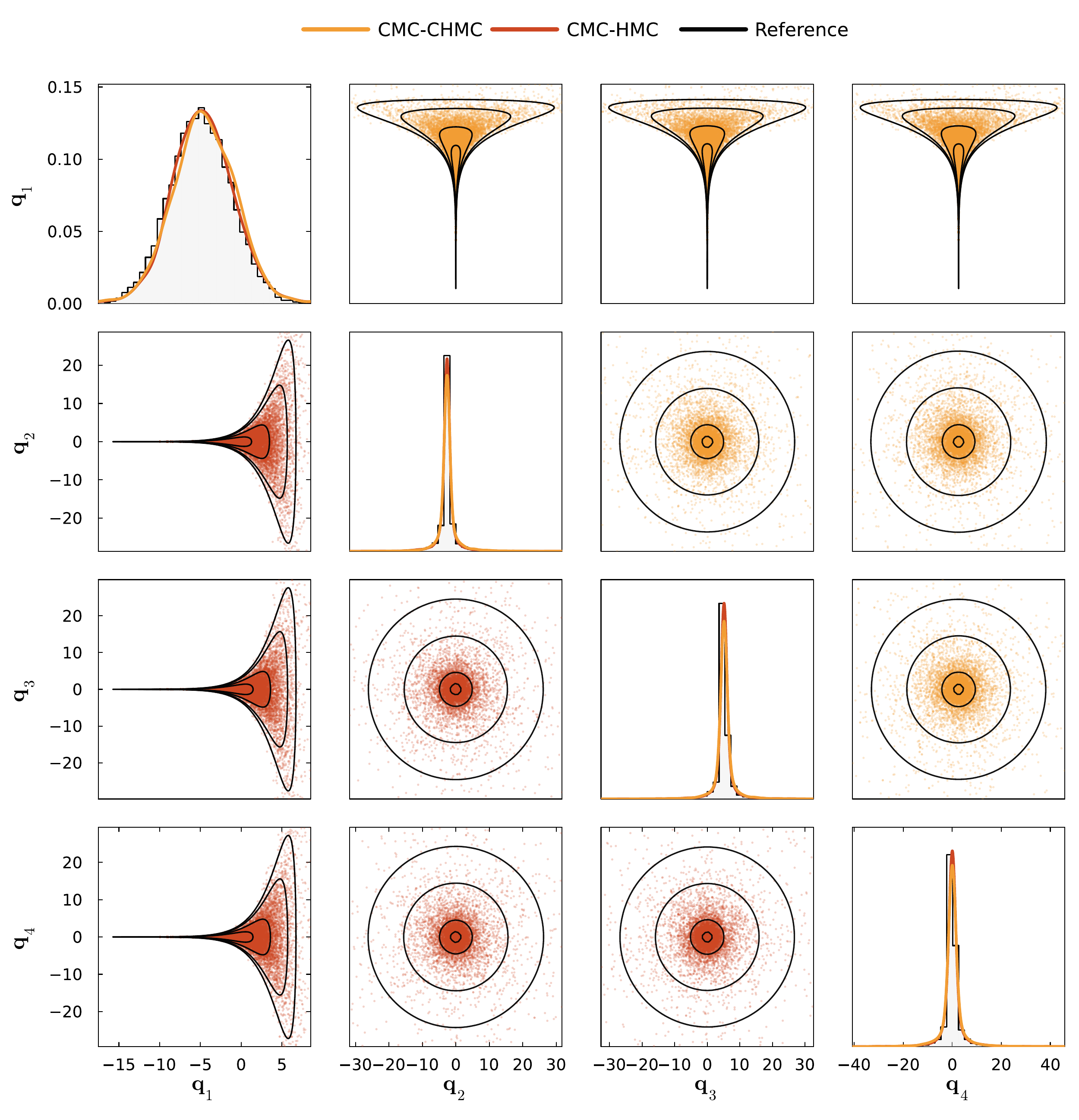}
    \caption{Corner plot for the first four coordinates of the 100-dimensional funnel. \(q_1\) is the funnel scale variable, while \(q_2,q_3,\) and \(q_4\) are conditionally Gaussian coordinates. Diagonal panels show univariate marginals, while off-diagonal panels compare pairwise joint structure. Black denotes the reference distribution; orange and red denote CMC-CHMC and CMC-HMC, respectively.}
    \label{fig:corner}
\end{figure}

\newpage

\subsection{Maximum KS and CDF-ISE across random projections}
\label{app:diagnostics}

\begin{table}[!ht]
\centering
\caption{First hitting time (millions of target-gradient evaluations) for random-projection diagnostics. Each entry is the earliest cumulative gradient-evaluation count at which both the maximum projected KS distance and maximum projected CDF-ISE fall below their respective 95th-percentile reference thresholds. Dashes indicate that these thresholds were not jointly reached over the range considered. `PF' = Pathfinder initialisation; `unif.' $= \mathrm{Unif}([-2,2]^d)$.}
\vspace{0.1cm}
\label{tab:proj_worst}
\small
\renewcommand{\arraystretch}{1.08}
\setlength{\tabcolsep}{4pt}

\begin{tabular}{
  l
  S[table-format=4.0]
  S[table-format=2.2]
  S[table-format=2.2]
  S[table-format=2.2]
  S[table-format=2.2]
  S[table-format=2.2]
  @{\hspace{2pt}}l
  S[table-format=2.2]
  @{\hspace{2pt}}l
}
\toprule
Target & {$d$}
  & {\makecell{HMC\\(unif.)}}
  & {\makecell{HMC\\(PF)}}
  & {\makecell{NUTS\\(unif.)}}
  & {\makecell{NUTS\\(PF)}}
  & \multicolumn{2}{c}{\makecell{CMC-CHMC\\total {\scriptsize (PE cost / post-PE)}}}
  & \multicolumn{2}{c}{\makecell{CMC-HMC\\total {\scriptsize (PE cost / post-PE)}}} \\
\midrule

\multirow{2}{*}{Neal's funnel}
  & 10 & {--} & {--} & {--} & 4.80
  & 4.69 & \pecost{4.62 / 0.07}
  & \bfseries 4.68 & \pecost{4.62 / 0.06} \\
  & 100 & {--} & {--} & {--} & {--}
  & \bfseries 74.69 & \pecost{74.69 / 0.00}
  & \bfseries 74.69 & \pecost{74.69 / 0.00} \\

Rosenbrock
  & 36 & 14.94 & {--} & 8.94 & 7.74
  & 4.46 & \pecost{1.53 / 2.93}
  & \bfseries 1.83 & \pecost{1.53 / 0.30} \\

Eight schools
  & 10 & {--} & 11.77 & {--} & 7.14
  & 5.79 & \pecost{5.53 / 0.26}
  & \bfseries 5.77 & \pecost{5.53 / 0.24} \\

LSAT
  & 1006 & {--} & {--} & {--} & {--}
  & \bfseries 10.07 & \pecost{10.07 / 0.00}
  & \bfseries 10.07 & \pecost{10.07 / 0.00} \\

Butterfly occupancy
  & 106 & 39.88 & 4.80 & 8.51 & 3.79
  & 2.79 & \pecost{1.87 / 0.91}
  & \bfseries 2.36 & \pecost{1.87 / 0.48} \\

2PL IRT
  & 144 & 45.47 & 5.29 & 17.52 & 3.73
  & \bfseries 1.58 & \pecost{1.58 / 0.00}
  & \bfseries 1.58 & \pecost{1.58 / 0.00} \\

\multirow{2}{*}{German credit}
  & 302 & 30.84 & {--} & 29.88 & {--}
  & \bfseries 21.34 & \pecost{21.34 / 0.00}
  & \bfseries 21.34 & \pecost{21.34 / 0.00} \\
  & 26 & 0.36 & 0.12 & 0.27 & \bfseries 0.09
  & 1.50 & \pecost{1.50 / 0.00}
  & 1.50 & \pecost{1.50 / 0.00} \\

Lotka--Volterra
  & 8 & {--} & 0.18 & {--} & \bfseries 0.07
  & 0.61 & \pecost{0.61 / 0.00}
  & 0.61 & \pecost{0.61 / 0.00} \\

One-compartment PK
  & 4 & {--} & 0.16 & {--} & \bfseries 0.04
  & 0.38 & \pecost{0.38 / 0.00}
  & 0.38 & \pecost{0.38 / 0.00} \\

SBLR (correlated)
  & 6 & {--} & 3.09 & {--} & \bfseries 0.37
  & 10.74 & \pecost{1.50 / 9.24}
  & 18.63 & \pecost{1.50 / 17.13} \\

AR(5)
  & 7 & {--} & \bfseries 0.06 & {--} & \bfseries 0.06
  & 0.33 & \pecost{0.33 / 0.00}
  & 0.33 & \pecost{0.33 / 0.00} \\

ARMA(1,1)
  & 4 & {--} & \bfseries 0.02 & {--} & 0.04
  & 1.23 & \pecost{0.24 / 0.99}
  & 0.26 & \pecost{0.24 / 0.02} \\

Finnish pines
  & 64 & 0.12 & \bfseries 0.06 & 0.09 & \bfseries 0.06
  & 1.21 & \pecost{1.21 / 0.00}
  & 1.21 & \pecost{1.21 / 0.00} \\

\bottomrule
\end{tabular}

\end{table}

\clearpage

\end{document}